\documentclass[10pt,twocolumn,letterpaper,amsthm]{article}

 \usepackage{cvpr}              

\usepackage{amsthm}
\usepackage[T1]{fontenc}
\usepackage{amsthm}
\usepackage{natbib}

\definecolor{cvprblue}{rgb}{0.21,0.49,0.74}
\usepackage[pagebackref,breaklinks,colorlinks,allcolors=cvprblue]{hyperref}

\def\confName{CVPR}
\def\confYear{2027}

\title{Neural Networks Trained with Gradient Descent Provably Learn Brittle Classifiers on Natural Image Datasets}

\author{%
  Eitan Rabinovich and Yair Weiss\\
  School of Computer Science and Engineering\\
  The Hebrew University of Jerusalem}

\begin{document}
\maketitle

%

\newtheorem{theorem}{Theorem}[section]
\newtheorem{proposition}[theorem]{Proposition}
\newtheorem{lemma}[theorem]{Lemma}
\newtheorem{corollary}[theorem]{Corollary}
\newtheorem{definition}[theorem]{Definition}
\newtheorem{assumption}[theorem]{Assumption}
\newtheorem{remark}[theorem]{Remark}

\begin{abstract}
  Why do modern architectures trained on natural image datasets learn
classifiers that are highly susceptible to small perturbations of
the input?  In this paper we show that the answer may rely on the
interaction between the dynamics of randomly initialized gradient
descent and the statistics of natural images. We leverage well-known
properties of natural images which imply
that natural image datasets approximately lie on a low dimensional linear
subspace of the input and we prove that for such training sets and for any architecture whose
first layer is linear, gradient-based learning starting from random
weights will learn a brittle classifier: for any input image, the output of the network can
be changed significantly by making a small perturbation which lies outside the subspace.
We prove a similar
result for convolutional neural networks and
visual transformers of any depth when patches of the input lie in a
subspace. Experiments with real image data and pretrained classifiers (e.g. CLIP, ViT16) show that our theory also
predicts the behavior of commonly used neural network architectures when the data only approximately lies in a subspace.
\end{abstract}

\section{Introduction}
\begin{figure}[h]
   \begin{tabular}{ccc}
    p("dalmatian")=0.99 & perturbation & p("guacamole")=1.00 \\
   \includegraphics[width=0.3\columnwidth]{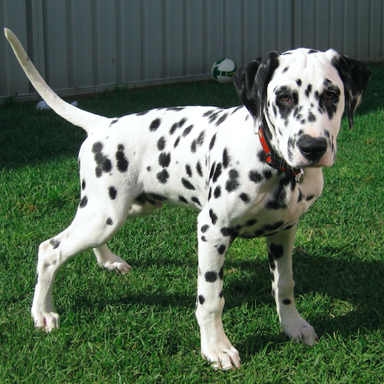} &
   \includegraphics[width=0.3\columnwidth]{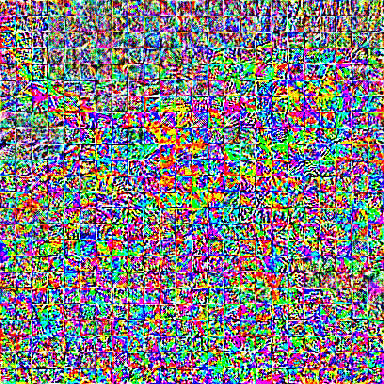} &
   \includegraphics[width=0.3\columnwidth]{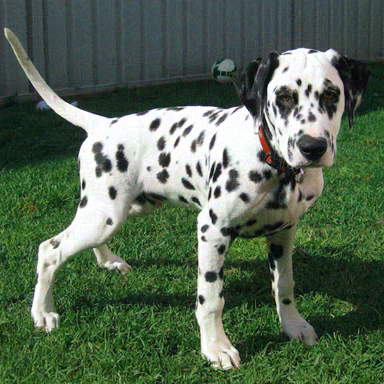} \\
     p("matchstick")=0.06 & perturbation & p("guacamole")=1.00 \\
   \includegraphics[width=0.3\columnwidth]{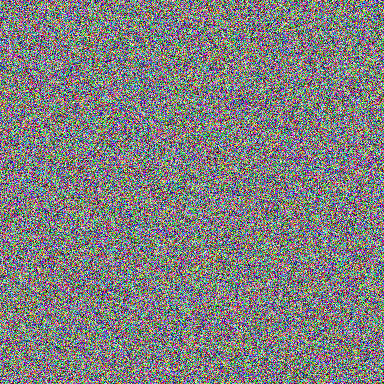} &
   \includegraphics[width=0.3\columnwidth]{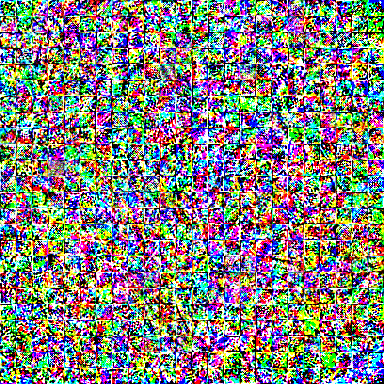} &
   \includegraphics[width=0.3\columnwidth]{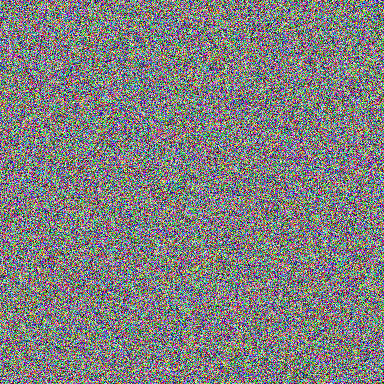}
   
   \end{tabular}
    
    \caption{
    State-of-the art neural networks for image classification (here ViT16) are incredibly brittle. {\bf Top: Adversarial Examples.} By adding a small perturbation (each pixel is changed by at most 5/255) an image that is confidently classified as "dalmatian" changes to being confidently classified as "guacamole". {\bf Bottom: Noise Metamers.} Starting from white noise, a small perturbation is sufficient to create another noise image that is confidently classified as "guacamole". The perturbations (middle column) are scaled for display purposes and are highly unnatural. In this paper we show that under certain assumptions, this brittleness will provably occur for any neural network classifier trained on natural image datasets.}
    \label{fig:adv_qualitative_comparison}
\end{figure}

Perhaps the most surprising  failure of classifiers learned by
  modern neural networks is
  the extent to which the  classification changes with small, imperceptible  changes to the input~\citep{szegedy2013intriguing,ganguli,feather}. Figure~\ref{fig:adv_qualitative_comparison} illustrates two examples. The top row shows
  {\em adversarial examples.} By adding a small perturbation (each pixel is changed by at most 5/255) an image that is confidently classified as "dalmatian" by the Visual Transformer classifier ViTB16~\cite{dosovitskiy2020image} changes to being confidently classified as "guacamole". The bottom row shows {\em Noise Metamers.} Starting from white noise, we iteratively modify the image to increase the probability that ViTB16 assigns to a target category ("guacaomle")  until it approaches $1$.  The resulting image is surprisingly close to the initial image (each pixel was changed by less than $5/255$) and seems to lack any perceptual properties of the target category. The middle column shows the perturbations (rescaled for visibility): not only do these perturbations have small norm (compared to the input image), they appear to lack any visual structure and do not seem to bear any relationship to the target category,
  
  Since this brittleness was first described, a great deal of literature
has been devoted to methods that lead to more robust
classifiers~\citep{zhang2019theoreticallyprincipledtradeoffrobustness,schott2018adversariallyrobustneuralnetwork,nie2022diffusionmodelsadversarialpurification}. 
Additionally, many recent works attempt to understand the source of
this phenomenon. As was pointed out in the original paper on adversarial examples~\citep{szegedy2013intriguing} 
 ``The existence of the adversarial negatives appears to
be in contradiction with the network’s ability to achieve high 
generalization performance. Indeed, if the network can generalize
well, how can it be confused by these adversarial negatives, which
are indistinguishable from the regular examples?''. Similarly, the fact that we can find an image that is confidently classified as {\em any category} close to {\em any random initial condition}  suggests "exponential misalignment between machines and humans, with exponentially many inputs confidently assigned to concepts by machines but not humans. "~\cite{ganguli}.

   In this paper we show that the brittleness may result from an
  {\em interaction between the dynamics of randomly initialized gradient
  descent and the statistics of natural images}. We leverage well-known
  properties of natural images which imply 
  that natural image datasets approximately lie on a  linear
  subspace whose dimension is much smaller than that of the input. We prove that for any architecture whose
  first layer is linear, gradient descent starting from random
  initialization will learn a brittle classifier when the data lie in
  a subspace of the input dimension. In particular, the size of the
  perturbation required to make an image be confidently classified as any target will go to zero for 
  a random initialization that is sufficiently large, and
  standard initializations lead to a perturbation size that is
  negligible relative to the norm of the inputs. We prove a similar
  result for  convolutional neural networks and
  visual transformers of any depth when patches of the input lie in a
  subspace. Experiments with real image data and pretrained classifiers (e.g. CLIP,ViT16) show that our theory also predicts the behavior commonly used neural network architectures when the data
only approximately lies in a subspace.

\section{Related Work}

While the initial work on adversarial examples focused on relatively shallow networks trained on ImageNet~\cite{szegedy2013intriguing}, it has been repeatedly shown that nearly any neural network trained for classification suffers from this problem, including Visual Transformers trained on hundreds of millions of images and multimodal models such as CLIP trained on billions of examples~\cite{daniella,dosovitskiy2020image,mahmood2021robustnessvisiontransformersadversarial,radford2021learning}.

The concept of model {\em metamers} was used by~\cite{feather} to denote two images that evoke identical internal representation in deep neural networks. Given a real image, they found a metameric image by gradient descent on the difference between the activities of a particular layer to the two images, starting from a white noise image. They found that "Metamers for state-of-the-art supervised and unsupervised neural network models of vision and audition were often completely unrecognizable to humans". More recently, Salvatore et al.~\cite{ganguli} used these model metamers to define the dimensionality of the perceptual manifold of modern neural networks. They showed that the dimensionality was much higher than that of human perception, suggesting a fundamental misalignment between how humans and machines perceive visual categories.

 Several recent works have shown that at the random intialization, deep neural  networks are susceptible to adversarial
perturbations~\cite{daniely2020relunetworkssufferell2,bubeck2021singlegradientstepfinds,bartlett2021adversarialexamplesmultilayerrandom,montanari2023adversarialexamplesrandomneural}. Our work shares some theoretical tools with this line of work, in particular the connection between the existence of adversarial examples and the norm of the gradient of the network with respect to the input. But our results analyze the brittleness of networks after they have been trained, not at the random initialization.

The paper that is closest to our work is the work of~\cite{melamed2023adversarial} which showed that when the data lie in a linear subspace, training the
  first layer of a  two layer MLP with ReLU activations will provably yield a
  vulnerable classifier (see also~\cite{haldar2024effectambientintrinsicdimensiongap}). The proof technique used in their paper was heavily tied to this specific setup: two layer networks with ReLU activations. In contrast, our theoretical technique holds for {\em any} neural network classifier whose first layer is linear and this allows us to relate the theory to state-of-the-art classifiers such as ViT-B16 and CLIP. Additionally, in this paper we relate this result to the statistics of natural scenes which allows us to prove that the size of the perturbation required to fool the classifier will be small  relative to the norm of the image.  
  
   The paper of~\cite{melamed2023adversarial} can itself be seen as  an extension of previous work on 
the connection between adversarial vulnerability and the fact that the data lie on a manifold in input space(\cite{khoury2018geometryadversarialexamples,tanay2016boundarytiltingpersepectivephenomenon,stutz2019disentanglingadversarialrobustnessgeneralization}). Of these earlier papers, the work of~\cite{tanay2016boundarytiltingpersepectivephenomenon} is most closely related to our work. They show that for a linear network, adversarial examples will provably exist "when the classification boundary lies close to the submanifold of sampled data". Our results, in contrast, hold for any neural network.  The connection between vulnerability and the manifold assumption has also been used to design methods that defend against adversarial attacks by projecting the input image back to the image manifold~\cite{jalal2019robustmanifolddefenseadversarial,samangouei2018defenseganprotectingclassifiersadversarial}. Our work is more focused on understanding the source of vulnerability.

  Previous work on learning linear classifiers have shown that when the singular values are rapidly decreasing (but are not necessarily zero outside a finite dimensional subspace), gradient descent will learn the directions with large variance much faster than those with small variance~\cite{PhysRevLett.66.2396}. This result can also be extended to overparameterized  neural networks with one hidden layer\cite{hacohen2022principalcomponentsbiasoverparameterized}. Our proof also relies on the notion that some directions in weight space will not change when the data lies on a subspace, but crucially our analysis holds for any architecture.

\section{Natural Image Statistics}

\begin{figure*}[t] 
    \centering
    \begin{subfigure}[b]{0.23\textwidth}
        \centering
        \includegraphics[width=\linewidth]{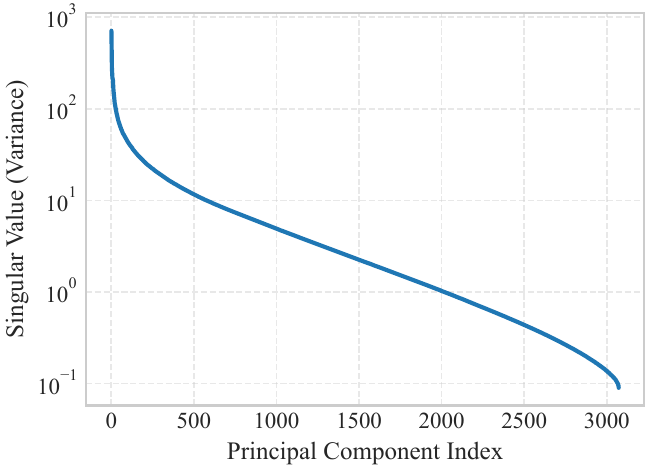}
       \caption{Singular Values (Full Images - 3072)}
        \label{fig:sv_full_wide}
    \end{subfigure}
    \begin{subfigure}[b]{0.23\textwidth}
        \centering
        \includegraphics[width=\linewidth]{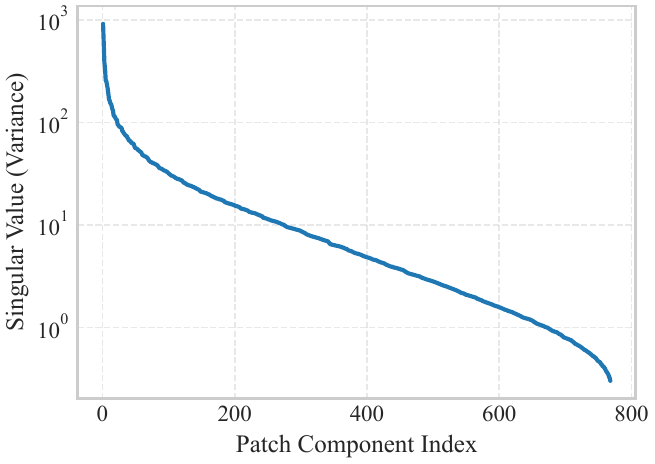}
        \caption{Singular Values (16$\times$16 Patches)}
        \label{fig:sv_patches_wide}
    \end{subfigure}
     \begin{subfigure}[b]{0.23\textwidth}
        \centering
        \includegraphics[width=\linewidth]{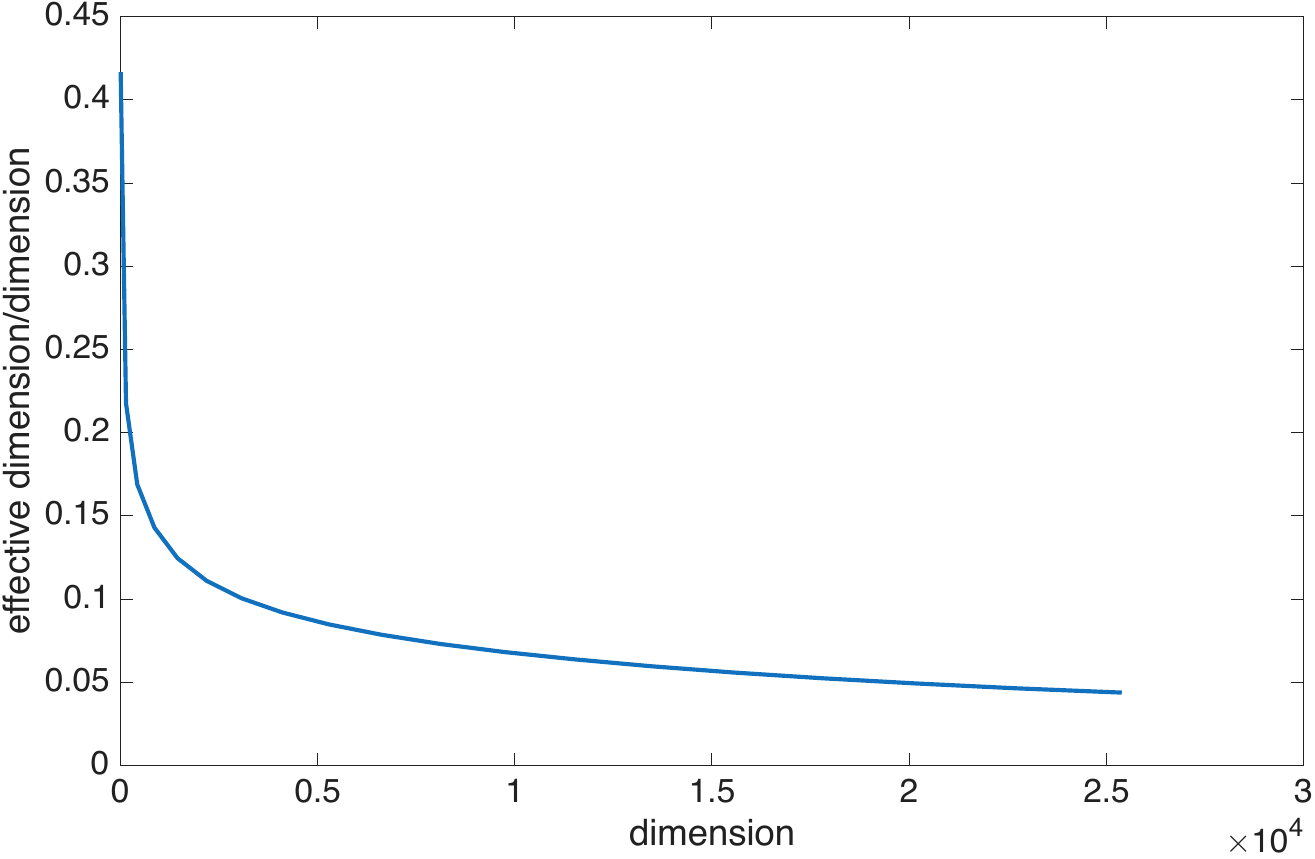}
        \caption{Ratio of effective dimension over actual dimension}
        \label{fig:sv_patches_wide}
     \end{subfigure}
\begin{subfigure}[b]{0.23\textwidth}
        \centering
        \includegraphics[width=\linewidth]{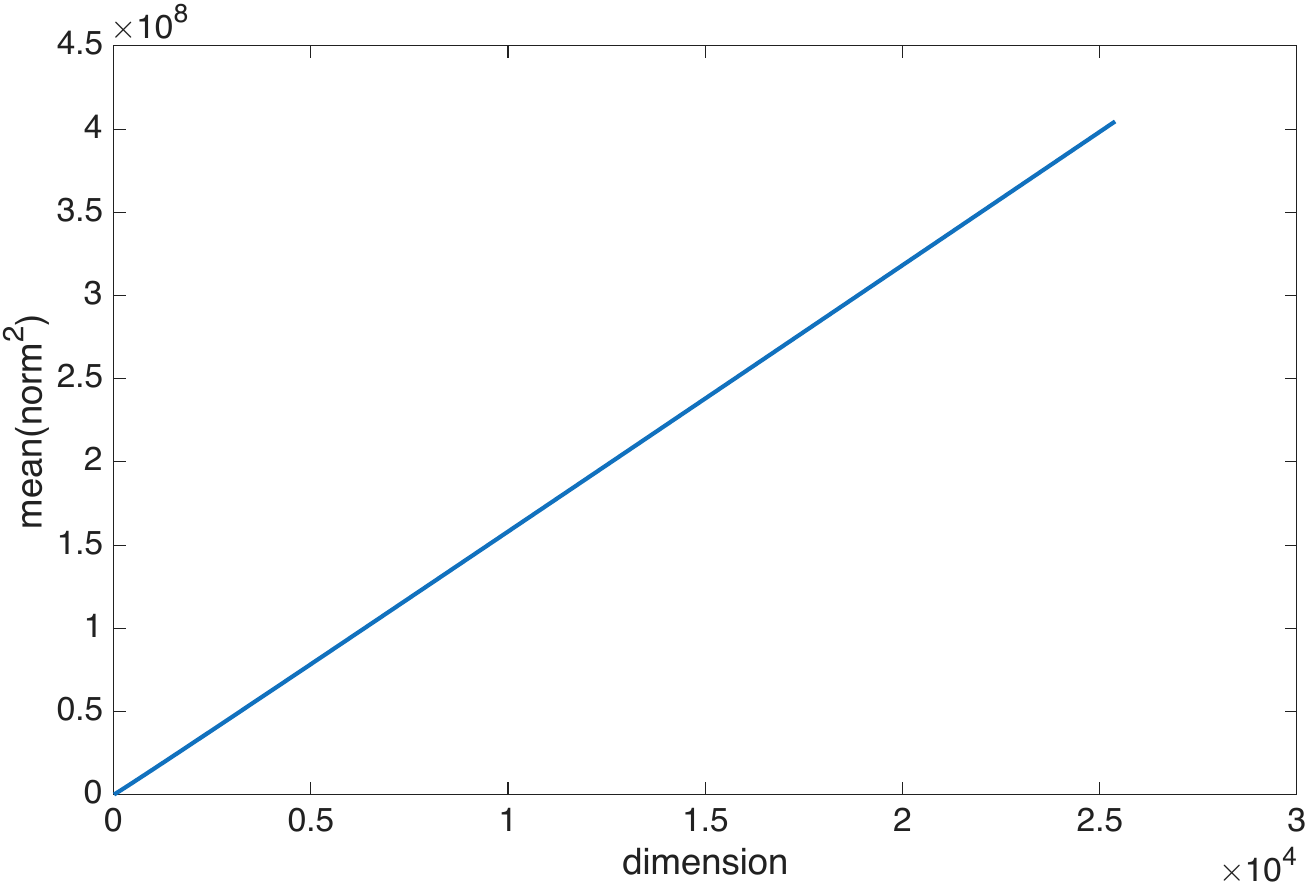}
        \caption{Mean squared norm vs dimension}
        \label{fig:sv_patches_wide}
    \end{subfigure}

    \caption{Properties of natural images that are due to translation invariance and scale invariance (a,b): The eigenspectrum is scale invariant  and falls off like a power law. (c) most of the variance lies in a low dimensional subspace and the ratio of the effective dimension to the true dimension goes to zero. (d) The mean squared norm grows linearly with dimension. In this paper we leverage these properties to prove that neural networks will learn brittle classifiers. }
    \label{fig:sv}
\end{figure*}

We build on the longstanding study of natural image statistics to derive properties that will influence the robustness of learned classifiers. Specifically, we focus  on two properties of natural image datasets.

First,  the statistics of natural images
are {\em translation invariant}: the distribution at pixel $(i,j)$ is the
same as the distribution at pixel $(k,l)$ and the pairwise correlation
between two pixels depends only on the distance between the two
pixels. This implies that the covariance matrix of natural images is a
Toeplitz matrix and its eigenvectors are the Fourier
vectors~\cite{10.5555/1572513}. Second, the
statistics are {\em scale invariant}: we expect the statistics of $256 \times 256$ images to be the same as those of $128 \times 128$ images. As discussed
in~\cite{10.5555/1572513,PhysRevLett.73.814}, scale invariance implies that the
eigenvalues of the covariance matrix should fall off as a power
law. The eigenvalue of the Fourier vector of frequency $f$ is
proportional to $\frac{1}{\|f\|^\alpha}$ with $\alpha \approx
2$~\cite{_2003}. Figures~\ref{fig:sv} (a-b) illustrate the scale invariance. The
figure shows the eigenvalues of $32 \times 32$ CIFAR10 images in a log
scale. Note that the eigenvalues decrease roughly linearly in log
space, implying that they are indeed proportional to a power law. The
second subfigure shows the eigenvalues of $16 \times 16$ patches taken
from CIFAR10 images. This again falls off like the same power law,
illustrating scale invariance. 

These properties of the eigenspectrum of the covariance of natural images  have important implications for robustness that we will leverage in this paper. 
\begin{itemize}
\item Even though the dimension of the image is $d$, most of the variance of natural image datasets lies in a much smaller dimensional linear subspace, of size $d_{eff}$ and $\frac{d_{eff}}{d} \rightarrow 0$. For example, in CIFAR10 images, the full dimension is $d=3072$ but 95\% of the variance lies in a a linear subspace of dimension $d_{eff}=216$. This follows from scale invariance (see supplementary). 
\item The average squared $\ell_2$ norm of the images in a dataset of dimension $d$ is proportional to $d$. This follows directly from translation invariance. 
\end{itemize}

Figure~\ref{fig:sv} (c-d) illustrates these properties for images from ImageNet~\cite{DenDon09Imagenet}. In
these experiments, we take $100,000$ images from the ImageNet training set and
resize them to sizes ranging from  $2 \times 2$ to $96 \times 96$. For
each image size, we compute the effective dimension $d_{eff}$ by
computing the covariance matrix and finding the dimension that
captures $95\%$ of the variance. We also compute the average squared $\ell_2$
norm of the images at each size.  As expected, the average squared norm increases linearly with dimension, and the ratio of the effective dimension to the image dimension goes to zero. 
In the next section, we use these properties in our analysis of the robustness of neural networks trained with gradient descent. 

\section{Theory}

\subsection{Formulation and Assumptions}
\label{sec:assumptions}
We consider a dataset of images  $x$ whose dimension is $d$ and effective
dimension is $d_{eff}$. Formally, we assume that all the
variance of $x$ is captured by the first $d_{eff}$ principal
components of the data. Note that this is a stronger assumption
compared to what is known about natural images: in figure~\ref{fig:sv}
we can see that the eigenvalues are rapidly decreasing and {\em almost} all
the variance is captured in a smaller number of directions, while here
we assume that {\em all} the variance is captured. We make this stronger
assumption to simplify the analysis, but present experimental results in section~\ref{sec:experiments}
to show that the behavior is similar with the weaker assumption. We
denote the first $d_{eff}$ principal directions as the ``signal''
directions and the last $d-d_{eff}$ directions the ``null
directions''.  

Following the properties of natural images
described above, we assume that $d_{eff}/d \rightarrow 0$  and that the
expected squared $\ell_2$ norm of $x_d$ is proportional to ${d}$.

We consider different neural network architectures whose weights are
initialized randomly: at initialization, each weight in layer $l$ is
initialized independently by sampling from a zero mean scalar Gaussian random variable
whose variance is $\sigma_l^2$. Specifically, for weights in the first
layer we will distinguish between two random initialization schemes:
\begin{itemize}
  \item Standard initialization. $\sigma_1^2 \propto \frac{1}{d}$. This
    is the default initialization for most layer types in PyTorch (sometimes referred to as "Kaiming" initialization).  
  \item Constant variance initialization. $\sigma_1^2=\sigma^2$
    (independent of $d$).
\end{itemize}

{\bf For all theorems, we provide  proof sketches in the main paper and detailed proofs and formulations can be found in the supplementary material.}

\subsection{Binary Linear Classifier}
We start by analyzing a binary linear classifier $f_w(x) = w^T x$ with weight vector $w \in \mathbb{R}^d$ using unregularized gradient descent, initialized with i.i.d.\ coordinates $w_0 \sim \mathcal{N}(0, \sigma_1^2 I_d)$. An input $x \in \mathbb{R}^d$ is classified via $\operatorname{sign}(f_w(x))$.
 This is of course not a state-of-the-art
architecture for classifying images, but it allows us to state and
prove the main results relatively simply. 

\begin{theorem}
\label{thm:no-change}
At any iteration of gradient descent learning, the projection of $w$ onto the
null directions remains unchanged from its initial, random, value.
\end{theorem}

\begin{proof}
  
  Without loss of generality, we can analyze the dynamics in the PCA
  coordinate space. Since all the variance is in the signal
  directions and the images are stationary, this means that the last $d-d_{eff}$ coordinates of $x$
  are zero for all examples in the training set. We denote by $L_i$
  the training loss on example $x_i$ then by the chain
  rule:
  \begin{eqnarray}
    \frac{\partial L_i}{\partial w} &=& \frac{\partial L_i}{\partial
      f} \frac{\partial f}{\partial w} \\
      &=& \frac{\partial L_i}{\partial
        f}  x_i
  \end{eqnarray}
  Since $x_i$ is zero in the last $d-d_{eff}$ coordinates, the
  gradient of $L_i$ in these coordinates will always be zero. Since
  the gradient of the loss with respect to a batch of examples is just
  a sum of the gradients of $L_i$ over the batch, the last coordinates will not
  change from their initial values for any number of steps of gradient
  descent. 
  \end{proof}

Theorem~\ref{thm:no-change} says that no matter how long we train the model, some elements of the weight vector will not change from their random initialization. This allows us to also make predictions about the norm of the weight vector {\em after training}. In general, linear classifiers that are robust to small changes in their input should have {\em small norm} (so that a small change in the input will lead to a small change in the output), yet the following theorem shows that gradient descent will always find a classifier with {\em large norm} for any initialization scheme with a fixed variance. 
 
  \begin{theorem}
 As $d \rightarrow \infty$ then with high probability (over the
 initialization), $\|w\|$ the  norm of $w$ in the {\em learned classifier}  is at least $\sqrt{(d-d_{eff})} \sigma_1$.
 \label{thm:gradnorm}
  \end{theorem}

  \begin{proof}
    The
    norm $\|w\|$ is at least as large as the norm of the last $(d-d_{eff})$ coordinates. These coordinates are unchanged from their initial value and they form a random vector with IID elements so their norm concentrates and with high probability is close to  $\sqrt{(d-d_{eff})\sigma_1^2}$\cite{noauthororeditor}.
  \end{proof}

  Since the norm of the learned weight vector will grow with dimension for any fixed $\sigma_1^2$, it might make sense to set $\sigma_1^2$ inversely proportional to the dimension. This is indeed the standard practice in training neural networks, but the next theorem shows that for natural image datasets this is not enough. Even with standard initialization,   for any initial image, we can make a small change $\delta$ so that the classifier will confidently classify the perturbed image as $+1$ (i.e. $f_w(x+\delta)>C$ or confidently classify the perturbed image as $-1$ (i.e. $f_w(x+\delta)<-C$). 

\begin{theorem}
\label{thm:adv-null}
Assume $\sigma_1^2 = \frac{1}{d}$ and suppose there is a constant $C$ independent of $d$ such that $|f_w(x)| < C$ for all inputs $x$. Then, with probability tending to $1$ over the initialization as $d \to \infty$, for every input $x$ and target label $y \in \{-1, +1\}$, there exists a perturbation $\delta$ in the null directions such that
\[
y f_w(x + \delta) > C \quad \text{and} \quad \frac{\|\delta\|_2}{\mathbb{E}[\|x\|_2]} \xrightarrow{d \to \infty} 0.
\]
\end{theorem}

\begin{proof}

    We define $w^{null}$ as the projection of $w$ onto the null directions and set $\delta= y 2C w^{null}$. This means that $f(x+\delta) =f(x)+ y 2C \|w^{null}\|^2$. 
    From theorem~\ref{thm:gradnorm}, if we set $\sigma^2 = \frac{1}{d}$  the norm of $w^{null}$, i.e. the norm of the last $(d-d_{eff})$ coordinates in $w$ will approach $1$ as $d \rightarrow \infty$ and thus $y f(x+\delta)$  will approach $y f(x)+2C$ which is guaranteed to be larger than $C$.  The norm of the perturbation   $2C \|w^{null}\|$ will approach $2C$ as $d$ grows. In contrast, the average norm of the
    examples will grow as $\sqrt{d}$ so that the norm of the perturbation divided by the 
    average norm of $x$ will approach zero. 
  \end{proof}

The lack of robustness of the linear classifier is entirely due to the last $(d-d_{eff})$ directions of $w$ which do not change during training. Note that these directions will not change the {\em clean accuracy} of the learned model. Since all the input examples have zero variance in these directions, whatever projections $w$ has in these directions will make no difference in $w^Tx$. Thus the linear classifier can achieve high generalization performance, yet still be confused by adversarial examples that are indistinguishable from the regular examples. 

 It is worth noting that this negative result depends both on assumptions on the dataset and on the learning algorithm. If the data has significant variance in all directions, then theorem~\ref{thm:no-change} will no longer hold, and all directions of $w$ will converge to a value that does not depend on the random initialization, provided that the loss is convex. Similarly, even if the dataset does obey the assumptions in~\ref{sec:assumptions} and a large margin linear classifier exists, then learning algorithms other than gradient descent may find it (e.g. Fisher's Linear Discriminant, Support Vector Machine, etc.) But the combination of the statistics of natural images and the use of randomly initialized gradient descent provably leads to non-robust linear classifiers.  
 
  Returning to figure~\ref{fig:adv_qualitative_comparison}, if we use gradient descent to train a linear classifier to distinguish between images of guacamole and dalmatian dogs, then for any input image (e.g. the two images on the left of figure~\ref{fig:adv_qualitative_comparison}), we will be able to find a small perturbation so that the perturbed image will be confidently classified as "guacamole". Furthermore, the perturbation will be highly unnatural since it will be orthogonal to all images of dalmatian dogs or guacamole. We now extend the result to nonlinear classifiers. 

  \subsection{Multiclass nonlinear classifier whose first layer is linear}

  We now analyze the case where the classifier outputs soft probabilities over $K$ classes  and the classifier is arbitrarily nonlinear. We assume that we are given a target category (e.g. "guacamole") and  denote by $f^{\text{target}}_\theta(x) = \log p^{\text{target}}_\theta(x)$ the log probability of that category. Note that $f^{\text{target}}_\theta(x) \le 0$  and for sufficiently small $\epsilon$, $f^{\text{target}}_\theta(x) > -\epsilon$ implies that classifier predicts the target category with high confidence. 
  The only assumption we make about the neural network is that the first
  layer is linear. For example, a deep multilayer perceptron computes
  its output to an input $x$ by multiplying $x$ by a matrix $W_1$,
  passing the result through a nonlinearity, and then repeatedly
  multiplying by additional matrices followed by pointwise nonlinearities. So we can
  write:
  \[
f^{\text{target}}_\theta(x) = g^{\text{target}}(W_1 x),
\]

  Where $g^{target}$ includes all layers of the neural network that follow the
  first layer. In what follows, we do not make any assumptions about
  the layers that make up the function $g$: they can be multilayer
  perceptrons, include self-attention, batch-normalization etc. The
  only assumption we make is that the output can be written as a
  function of $W_1 x$ and that $g$ is continuously differentiable  so that the weights can be learned using back-propagation. 

  Interestingly, the three theorems that we proved for a linear
  classifier have direct analogues in this setting.
  
  \begin{theorem}
At any iteration of gradient descent learning, the projection of $W_1$ onto the
null directions is unchanged from its initial, random, values.
  \end{theorem}

  \begin{proof}
    The proof is almost identical to the case of the linear
    classifier. Let $h_i = W_1 x_i \in \mathbb{R}^H$ and let $L_i$ denote the training loss on $x_i$. By the chain rule,
\begin{align*}
\frac{\partial L_i}{\partial W_1} 
&= \left(\frac{\partial L_i}{\partial h_i}\right) x_i^T 
\end{align*}
where $\frac{\partial L_i}{\partial h_i} \in \mathbb{R}^H$ is a column vector. Because the last $d - d_{\text{eff}}$ entries of $x_i$ vanish, the outer product $\left(\frac{\partial L_i}{\partial h_i}\right) x_i^T \in \mathbb{R}^{H \times d}$ has zeros in its last $d - d_{\text{eff}}$ columns for every training example, and hence so does any mini-batch gradient. Thus, the last $d - d_{\text{eff}}$ columns of $W_1$ remain unchanged throughout training.
\end{proof}

As in the case of the linear classifier, the fact that certain elements of the weight vector do not change during training implies that the gradient of $f^{target}_\theta(x)$ in the {\em learned classifier} with respect to $x$ will be large if we increase the size of the initial random weights. 
  \begin{theorem}
  \label{thm:large-gradient-mlp}
 Denote by $\eta_W$ the projection of the random initialization $W_1$ onto the null directions.    
 As $d \rightarrow \infty$ then with high probability (over the
 initialization) the  norm of $\frac{\partial f^{target}}{\partial x}$ in the {\em learned classifier}  is at least $c(x) \sqrt{(d-d_{eff}) \sigma_1^2}$ with $c(x)$ independent of the random initialization $\eta_W$.
  \end{theorem}
 \begin{proof}
 Denoting $h(x)=W_1x$ we use the chain rule to write:
 \begin{equation}
     \frac{\partial f}{\partial x} =  \frac{\partial f}{\partial h(x)} W_1
      \end{equation}

We denote by $\alpha(x)=\frac{\partial f}{\partial h(x)}$ and by $c(x)=\|\alpha(x)\|$. 
If we rotate the gradient into the PCA coordinates, we see that the last $(d-d_{eff})$ coordinates are given by $\alpha(x) \eta$ where $\eta$ is a random vector  whose coordinates are sampled independently from a zero mean random variable with variance $\sigma^2$. This means that $\alpha(x) \eta$ is also a zero mean random variable with variance $c^2(x)\sigma^2$  so with high probability the norm of $(d-d_{eff})$ such variables is close to 
$c(x) \sqrt{\sigma^2 (d-d_{eff})}$.      
 \end{proof}

Although there are $(d-d_{eff})$ columns of $W_1$ that remain at their random initial values even after training, just like in the case of a linear classifier, these values will not change the clean accuracy of the  trained classifier.  Again, this is because $x$ is assumed to have zero values in these directions, so multiplying $x$ by $W_1$ does not depend on $\eta_W$. 

 We see that just like in the case of a linear classifier, the gradient of the network's output with respect to an input image, can be made arbitrarily large by increasing the variance of the random initialization $\sigma_1^2$. For different input images, the gradient will be larger or smaller (depending on $c(x)$) but since $c(x)$ does not depend on the initialization, for any input image the gradient will increase arbitrarily as we increase the strength of the random initialization or the dimension. This again suggests using an initialization scheme where $\sigma_1^2$ is proportional to $1/d$. As we now show, for natural image datasets, this is not enough to avoid learning brittle classifiers. 

\begin{theorem}
\label{thm:deep-mlp-standard}
Assume $\sigma_1^2 = \frac{1}{d}$, and suppose there exists a constant $C$ independent of $d$ such that $f^{\text{target}}_\theta(x) > -C$ for all inputs $x$. Suppose further that $c(z) = \left\|\frac{\partial f}{\partial h(z)}\right\|> c_0$ for all $z$ in a neighborhood around $x$. Then, with probability tending to $1$ over the initialization as $d \to \infty$ for any input $x$ there exists a perturbation $\delta$ in the null directions such that $x+\delta$ will be confidently classified as the target category and the norm of the perturbation $\delta$ is negligible compared to that of $x$:
\[
f^{\text{target}}_\theta(x + \delta) > -\epsilon_c \quad \text{and} \quad \frac{\|\delta\|_2}{\mathbb{E}[\|x\|_2]} \xrightarrow{d \to \infty} 0.
\]
\end{theorem}

  \begin{proof}
  We define $w^{null}_1$ as the projection of $\frac{\partial f^{target}}{\partial x}|_{x}$ onto the null directions and take an infinitesimal step in the direction of $w^{null}_1$, i.e.  $x_1=x+\epsilon w^{null}_1$. For sufficiently small $\epsilon$, $f^{\text{target}}_\theta(x_1) \approx f^{\text{target}}_\theta(x)+\epsilon \|w^{null}_1\|^2$.   By the previous theorem,  if we set $\sigma^2 = \frac{1}{d}$  the norm of $w^{null}_1$ will approach $c(x)$ as $d \rightarrow \infty$ (since $d_{eff}/d \rightarrow 0$) and thus $f(x_1)$  will approach $f^{target}(x)+\epsilon c(x) $ which is at least $f(x)+\epsilon c_0$. We now repeat the process: compute the gradient at $x_1$ and define $w^{null}_2$ as the projection of $\frac{\partial f^{target}}{\partial x}|_{x_1}$. Taking an infinitesimal step from $x_1$ in the direction of $w^{null}_2$ will again increase $f^{target}(x)$ by at least $\epsilon c_0$. By repeating this process for a number of iterations $N$ such that $f_{\theta}^{\text{target}}(x)+N \epsilon c_0 = -\epsilon_c$ we are guaranteed to increase $f^{target}$ to at least $-\epsilon_c$ and the total length of all steps will be at most $N\epsilon  \le C/c_0$.  Since this number is independent of dimension, it is negligible compared to the norm of $x$ which grows like $\sqrt{d}$. 
 \end{proof} 

 Returning to figure~\ref{fig:adv_qualitative_comparison}, if we use gradient descent to train a MLP classifier with 50 layers to classify all ImageNet categories,   then for any input image (e.g. the two images on the left of figure~\ref{fig:adv_qualitative_comparison}), we will be able to find a small perturbation so that the perturbed image will be confidently classified as "guacamole". Furthermore, the perturbation will be highly unnatural since it will be orthogonal to all images in the training set. Our final theoretical section extends these results to Visual Transformers.

  \subsection{Patch-Based Architectures}
We now consider a deep nonlinear classifier whose first layer is patch-based or convolutional, such as a Vision Transformer (ViT) or a Convolutional Neural Network (CNN). Given an input image $x$, the first layer extracts $M$ patches $p_1, \dots, p_M \in \mathbb{R}^d$ via linear extraction operators $p_m = \mathcal{E}_m x$ and applies a shared linear transformation $W_1 \in \mathbb{R}^{H \times d}$ to each patch, producing $h_m = W_1 p_m \in \mathbb{R}^H$. (In ViTs, $W_1$ is the patch embedding matrix; in CNNs, the rows of $W_1$ are the first-layer filters.) Subsequent layers map $(h_1, \dots, h_M)$ to softmax class probabilities, and we denote by $f^{\text{target}}_\theta(x)$ the log probability of the target category:
\[
f^{\text{target}}_\theta(x) = g^{\text{target}}(W_1 p_1, \dots, W_1 p_M),
\]
where $g^{\text{target}}$ captures the effect of all layers following the first one. By scale invariance, we assume that patches are supported in a $d_{\text{eff}}$-dimensional subspace of $\mathbb{R}^d$ with $\lim_{d \to \infty} \frac{d_{\text{eff}}}{d} = 0$, and satisfy $\mathbb{E}[\|p_m\|_2] = \Theta(\sqrt{d})$. We refer to the top $d_{\text{eff}}$ patch PCA directions as the \emph{signal directions} and their orthogonal complement of dimension $d - d_{\text{eff}}$ as the \emph{null directions}. In this setting, the same properties that we proved for nonlinear classifiers hold and the proofs are analogous, except that now we need to focus on the gradient of the output with respect to individual patches. See the supplementary material for details.

 \begin{theorem}
\label{thm:patch-nochange}
At every iteration of gradient descent, the projection of the rows of $W_1$ onto the null directions remains unchanged from its initial random value.
\end{theorem}

\begin{theorem}
\label{thm:patch-gradnorm}
Let $\eta_W$  denote the projection of $W_1$ to the null directions. With probability tending to $1$ over the initialization as $d \to \infty$, the learned classifier satisfies $\left\|\frac{\partial f^{\text{target}}_\theta}{\partial p_m}(x)\right\|_2 \geq c_m(x) \sqrt{(d - d_{\text{eff}})\sigma_1^2}$ with $c_m(x)$ independent of $\eta_W$ for any input image.
\end{theorem}

\begin{theorem}
\label{thm:patch-negligible}
Assume non-overlapping patches, that $\sigma_1^2 = \frac{1}{d}$, and that $f^{\text{target}}_\theta(x) > -C$ for a constant $C > 0$ independent of $d$. Suppose further that there exists a non-empty subset of patch indices $M^*$ such that $c_m(z) = \left\|\frac{\partial f}{\partial h_m(z)}\right\|> c_0$ for all $m \in M^*$ in a small neighborhood around $x$. Then, with probability tending to $1$ over the initialization as $d \to \infty$, for any $\epsilon_c > 0$ there exists a perturbation $\delta$ such that for all $m$  $\delta_m = \mathcal{E}_m \delta$  lies in the null directions and
\[
f^{\text{target}}_\theta(x + \delta) > -\epsilon_c \quad \text{and} \quad \frac{\|\delta\|_2}{\mathbb{E}[\|x\|_2]} \xrightarrow{d \to \infty} 0.
\]
\end{theorem}

The ViTB16 results in figure~\ref{fig:adv_qualitative_comparison} are consistent with theorem~\ref{thm:patch-negligible}. Starting from any input image (e.g. the two images on the left), we can make perturbations on non-overlapping patches (middle column) so that the perturbed images are confidently classified as "guacamole". Each patch in the perturbation image is orthogonal to the distribution of patches in the training set and the norm of the perturbation is negligible compared to the norm of the input images.

    \section{Experiments}
 \label{sec:experiments}   
 All of our theoretical analysis assumed that all the variance of the dataset lies in a subspace of dimension $d_{eff}$ while natural image datasets have a variance profile that decreases rapidly but is nonzero in all directions (see figure~\ref{fig:sv}). In this section we perform experiments with natural image datasets to see whether our analysis still holds empirically even though the data only approximately lie in a low dimensional subspace. Our initial set of experiments were performed on binary classification problems taken from CIFAR10 or ImageNet (e.g. "car" vs. "truck"). See the supplementary material for the full experimental details and additional results.

\begin{figure}
    \centering
    \includegraphics[width=\columnwidth]{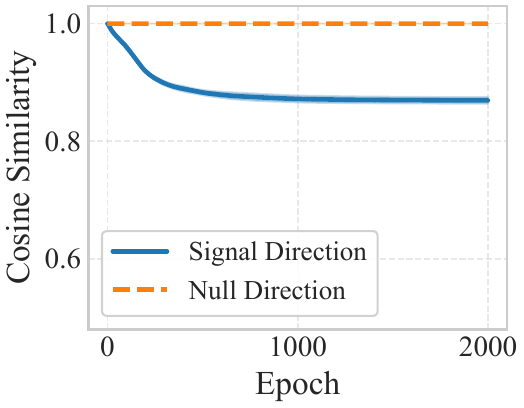}
    \caption{\textbf{$W_1$ in different PCA directions}.  The cosine similarity between the initial weights $W_1(0)$ and the current weights $W_1(t)$ for different time steps $t$.  The \textbf{orange lines} correspond to the projection of the weights on to a null direction direction while the \textbf{blue lines} correspond to the projections of the weights onto a signal direction.  As predicted by our analysis, the null-space weights remain stationary (similarity $\approx 1.0$) regardless of the architecture or initialization method, while signal-space weights evolve significantly from initialization. Results here are for a deep MLP. More architectures in the supplementary.}
    \label{fig:cosine_sim}
\end{figure}

 Figure~\ref{fig:cosine_sim} shows the dynamics of the weights in the first layer when projected onto the PCA coordinate system for different architectures. As predicted by our analysis, projections onto the signal directions change from their initial values, but projections onto the null directions are unchanged from their initial value. This is despite the fact that {\em gradient descent was performed on CIFAR10 images which only approximately lie on a subspace.}

\begin{figure}
    \centering
    \includegraphics[width=\columnwidth]{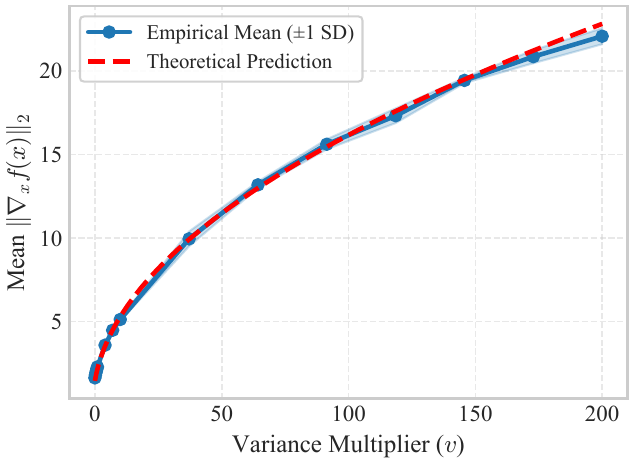}
    \caption{\textbf{Gradient Norm Growth}  The mean $\ell_2$ norm of the gradient with respect to the input as a function of the standard deviation of the random initialization in the null directions $\sigma_1^2=v \frac{1}{d}$. As predicted by the theory, the gradient norm grows significantly as the initialization variance increases. Results here are for a deep MLP. More architectures in the supplementary}
    \label{fig:grad_growth}
\end{figure}

 Figure~\ref{fig:grad_growth} shows the norm of the gradient of a deep MLP as a function of the variance of the initial random weights for various architectures. Again, as predicted by our analysis, the gradient norm increases so the network becomes sensitive to tiny perturbations of the input.

\begin{figure}
    \includegraphics[width=\columnwidth]{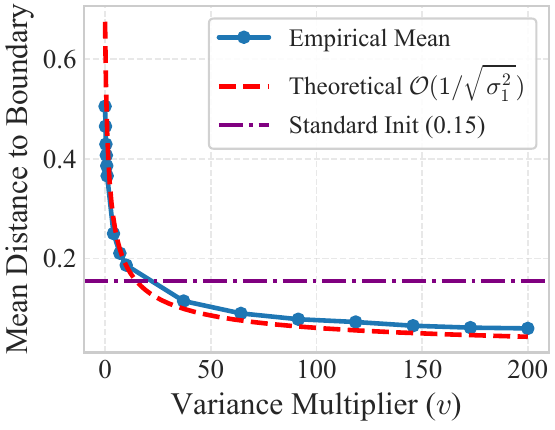}
    \caption{\textbf{Variance Experiment on CIFAR-10.} Mean distance to the decision boundary as a function of the variance of the random initialization.  The blue line represents the empirical mean distance, while the red dashed line represents the theoretical prediction $O(1/\sqrt{\sigma_1^2})$. The purple dashed line represents the empirical mean distance of the standard initialization. As predicted, higher variance in these low-variance directions leads to brittle classifiers.}
    \label{fig:mlp_variance}
\end{figure}

 Figure~\ref{fig:mlp_variance} shows that as the variance of the random initialization grows, the average distance of points from the decision boundary decreases for a deep MLP. Here we approximated the distance to the decision boundary by performing a one dimensional search in the direction of the gradient of the clean image until we found a perturbation that fooled the classifier. As the initial variance grows, we can always find a perturbation that fools the classifier, at a distance that decreases as $1/\sigma_1$.

\begin{figure}
    \includegraphics[width=\columnwidth]{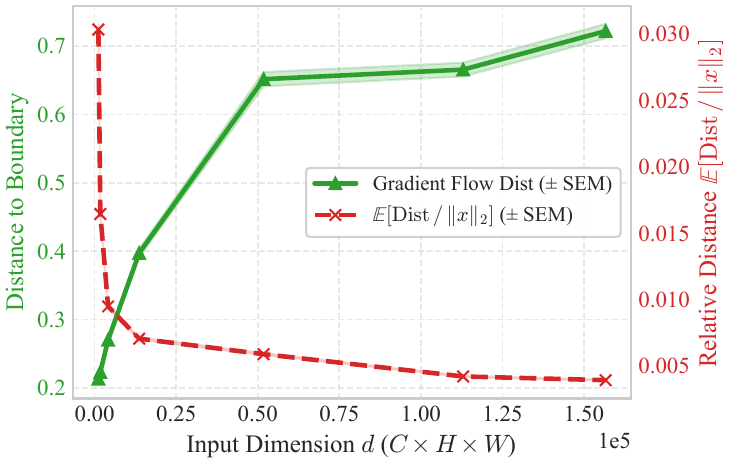}
    \caption[]{The average distance of an image to the decision boundary as a function of dimension. Both for linear classifiers and for deep MLP, the average distance approaches a constant and becomes negligible compared to the average norm. }
    \label{fig:dimension}
  \end{figure}

 Figure~\ref{fig:dimension} shows the average distance to the decision boundary with the standard initialization as a function of dimension. As predicted by theorem~\ref{thm:deep-mlp-standard}, the average distance approaches a constant that is independent of dimension and the ratio of the average distance to the average norm (red) approaches zero. Again, this is despite the fact that gradient descent was performed on CIFAR10 images which only approximately lie on a subspace.

 \subsection{State-of-the-art Classifiers}
\begin{figure}
   \begin{tabular}{c}
    \begin{tabular}{ccc}
    ResNet50 & CLIP & ViT-B16 \\
    p=0.95 & cosine=0.6 & p=0.91 \\
    \includegraphics[width=0.3\columnwidth]{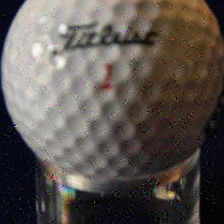}
    &
    \includegraphics[width=0.3\columnwidth]{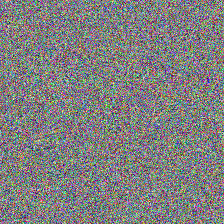}
    &
    \includegraphics[width=0.3\columnwidth]{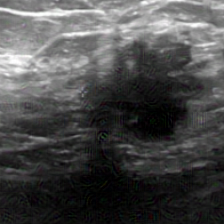} 
    \end{tabular} \\
    \includegraphics[width=\columnwidth]
    {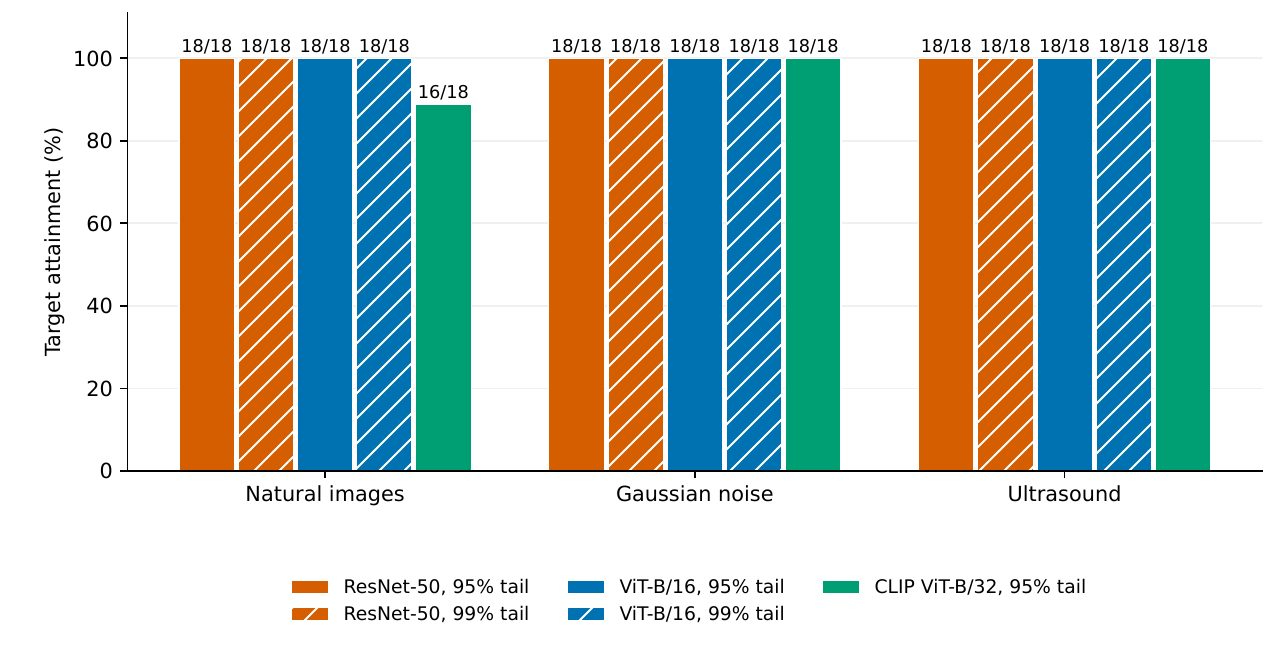}
    \end{tabular}
    \caption[]{{\bf Top:} Images that are confidently classified as "garbage truck" by SOTA classifiers. Images are found by perturbing an input image only in the null directions. {\bf Bottom:} The success rate in making an arbitrary image being confidently classified as a target category by SOTA classifiers using small perturbations in the null direction. }
    \label{fig:bargraph}
  \end{figure}

 We also conducted experiments with SOTA classifiers: VitB16, CLIP and ResNet50. According to our theory, for these three classifiers we should be able to increase the probability of any target category starting from any input image using a perturbation that is restricted to the null space. For VitB16 and ResNet50 we found the perturbation by iteratively finding the gradient of the log probability of the target class, projecting it onto the null space,  and taking a small step in the direction of the projected gradient. For CLIP we performed the same optimization on the cosine similarity between the perturbed image and the text "a photo of X". Figure~\ref{fig:bargraph} shows that whether we started with a natural image, a white noise image, or a medical image, we could almost always find such a perturbation.

\section{Limitations and Extensions}

The main limitation of our analysis is that we assume that the data lies exactly in a linear subspace. Although empirically we have found that similar behavior holds for data that lies approximately on a subspace, it would be interesting to extend the theoretical analysis to handle this case. In particular, for all cases we can show  when the variance in a particular direction is smaller than $\epsilon$, the change of $W_1$ in that direction is $O(\sqrt\epsilon)$ and so the projection of $W_1$ in that direction will remain close to its random initialization. 

An additional assumption that we make is that $|f_\theta(x)|<C$ for binary classifiers and $f_\theta(x)>-C$ for multiclass classifiers.  This is equivalent to assuming that the input image is assigned nonzero probability for the target class. In the supplementary material, we show that for almost all images and all targets, the log probability assigned by ViTB16 is above $-20$.  In future work, we  can use a similar analysis as in~\cite{melamed2023adversarial}, and bound $|f_\theta(x)|$  by the number of iterations of gradient descent and the temperature so that the bound will not depend on the dimension. 

All of our theoretical results assume unregularized gradient descent but as shown in~\cite{melamed2023adversarial}, for the setting when the data lies exactly on a subspace, standard "weight decay" regularization is equivalent unregularized gradient descent with a smaller random initialization. The equivalent variance with regularization depends on the learning rate, the regularization weight and the number of iterations. As long as these parameters do not depend on dimension, our results will still hold and the norm of the perturbation will still be negligible compared to the norm of the images. See the supplementary material for further discussion of how our theory can be extended to the cases when the data does not lie exactly on a subspace and when regularization is used.



\section{Conclusion}
Why do neural networks learn brittle classifiers? In this paper we have argued that the answer lies in the interaction between the statistics of natural images and the dynamics of randomly initialized gradient descent. The statistics of natural images imply that image datasets will approximately lie in a low dimensional subspace, and that their squared norm will grow with dimension. Our theoretical analysis proved that under these conditions, neural networks trained with gradient descent will provably be fooled with adversarial perturbations that are negligible compared to the norm of the input images. 

    
\bibliography{main}
 \bibliographystyle{plainnat}   

\appendix

\section{LLM Usage Statement}

We used Overleaf's built-in AI editor to help stylize certain sentences and find grammar mistakes. We asked Gemini and OpenAi Codex to go over all the proofs in the supplementary material and suggest corrections. 
We used OpenAI Codex interactively to help refine and implement the authors’ experimental ideas and to prepare and refine plots.

\section{Scale Invariance and Effective Dimension}

Consider a set of one dimensional stationary signals $x_d[k], k\in [1, \cdots d]$. Each $x_d$ corresponds to the same continuous signal but sampled at a different resolution. As discussed in the references in the main paper, if the statistics are scale-invariant and translation-invariant this implies that the PCA vectors of $x_d$ are approximately the Fourier vectors and the PCA eigenvalues obey the same power law at all scales: $\lambda^d_m = c_d \frac{1}{m^\alpha}$.

We now show that this implies that the size of the effective dimension over the ambient dimension goes to zero . 

\begin{theorem}
    Consider a set of positive numbers $\lambda_m^d, m \in [1, \cdots d]$ that satisfy:
    \begin{equation}
        \lambda_m^d= c_d \frac{1}{m^\alpha}
    \end{equation}
    for $\alpha>1$. Define $k_{95}(d)$ as the smallest integer $k$ such that:
    \begin{equation}
        \frac{\sum_{m=1}^k \lambda_m^d}{\sum_{m=1}^d \lambda_m^d} \ge 0.95
    \end{equation}
    
    Then 
    \begin{equation}
        \lim_{d \rightarrow \infty} \frac{k_{95}}{d} =0
    \end{equation}
\end{theorem}

\begin{proof}
Define $M(\alpha) = \sum_{m=1}^\infty m^{-\alpha}$. There exists an integer $K^*$ such that:
\begin{equation}
    \sum_{m=1}^{K^*} m^{-\alpha} > 0.95 M (\alpha)
\end{equation}
This means that:
\begin{eqnarray*}
 \frac{\sum_{m=1}^{K^{*}} \lambda_m^d}{\sum_{m=1}^d \lambda_m^d} &=&    \frac{c_d \sum_{m=1}^{K^{*}} m^{-\alpha}}{c_d \sum_{m=1}^d m^{-\alpha}} \\
  & \geq &  \frac{ \sum_{m=1}^{K^{*}} m^{-\alpha}}{ \sum_{m=1}^\infty m^{-\alpha}} \\
   & \geq & \frac{0.95 M(\alpha)}{M(\alpha} =0.95 
\end{eqnarray*}
Thus $k_{95}(d) \leq K^*$ and $K^*$ does not depend on $d$ so $k_{95}(d)/d \rightarrow 0$.
\end{proof}
\section{Zero Mean in Subspace}

\begin{theorem}
\label{thm:zero-mean}
Let $x \in \mathbb{R}^d$ be a random vector whose distribution is stationary, so that all coordinates of $x$ have the same mean $\mathbb{E}[x_k] = m$. Let $\{p_i\}_{i=1}^d$ be the orthogonal PCA eigenvectors of the covariance matrix of $x$, and assume that $p_1$ is a constant vector. Then for all $j > 1$, $\mathbb{E}[p_j^T x] = 0$.
\end{theorem}

\begin{proof}
In the PCA basis, we can decompose $x$ into its mean vector $\mu = \mathbb{E}[x] = m\mathbf{1}_d$ and zero-mean principal components:
\[
x = \mu + \sum_{i=1}^d z_i p_i,
\]
where $\mathbb{E}[z_i] = 0$ for all $i$. Since the PCA eigenvectors are mutually orthogonal ($p_i^T p_j = 0$ for $i \neq j$), taking the inner product with $p_j$ gives
\begin{align*}
p_j^T x 
&= p_j^T \mu + \sum_{i=1}^d z_i p_j^T p_i \\
&= p_j^T \mu + z_j \|p_j\|_2^2.
\end{align*}
Because $\mu = m\mathbf{1}_d$ is a constant vector and $p_1$ is a nonzero constant vector, $\mu$ is a scalar multiple of $p_1$. For every $j > 1$, orthogonality $p_j^T p_1 = 0$ implies $p_j^T \mu = 0$, and therefore
\[
\mathbb{E}[p_j^T x] = \|p_j\|_2^2 \, \mathbb{E}[z_j] = 0.
\]
\end{proof}

\section{Detailed Proofs}

In the main paper, we provided proof sketches by appealing to the concentration of norm for random vectors with IID elements. That is, we assumed that for a $d$ dimensional vector $x$ whose elements are sampled IID from a unit variance Gaussian, $\|x\| \approx \sqrt{d}$. A more exact statement, however, is that for any $\epsilon$ ,  $ (1-\epsilon) \sqrt{d} \|x\| \le (1+\epsilon) \sqrt{d}$ with high probability and accounting for the effect of $\epsilon$ means that we need to change slightly the constructions that are given in the proof sketches in the main paper. Nevertheless, the detailed proofs given here follow the same flow as the informal proof sketches.

\subsection{The Linear Case}

We train a binary linear classifier $f_w(x) = w^T x$ with weight vector $w \in \mathbb{R}^d$ using unregularized gradient descent, initialized with i.i.d.\ coordinates $w_0 \sim \mathcal{N}(0, \sigma_1^2 I_d)$. An input $x \in \mathbb{R}^d$ is classified via $\operatorname{sign}(f_w(x))$.

Assume the data distribution is supported within a $d_{\text{eff}}$-dimensional subspace. We refer to the subspace spanned by the top $d_{\text{eff}}$ principal components as the \emph{signal directions} and its orthogonal complement of dimension $d - d_{\text{eff}}$ as the \emph{null directions}. Since the distribution is stationary and the first eigenvector is constant (corresponding to the DC frequency),  Theorem~\ref{thm:zero-mean} implies that in PCA space, the last $d-d_{eff}$ coordinates have zero mean. We further assume that $\lim_{d \to \infty} \frac{d_{\text{eff}}}{d} = 0$ and $\mathbb{E}[\|x\|_2] = \Theta(\sqrt{d})$.

\begin{theorem}
\label{thm:no-change}
At every iteration of unregularized gradient descent, the projection of $w$ onto the null directions remains unchanged from its initial random value.
\end{theorem}

\begin{proof}
Because both the isotropic initialization $\mathcal{N}(0, \sigma_1^2 I_d)$ and Euclidean gradient descent updates are invariant under orthogonal transformations, we may work without loss of generality in the orthonormal eigenbasis of the data covariance matrix. Since all data variance lies in the top $d_{\text{eff}}$ coordinates and  the last $d - d_{\text{eff}}$ coordinates are zero mean, the last $d-d_{\text{eff}}$ coordinates of $x_i$ vanish for every training example $x_i$.

Let $L_i(w) = \ell(f_w(x_i), y_i)$ denote the training loss on example $x_i$. By the chain rule,
\begin{align*}
\frac{\partial L_i}{\partial w} 
&= \frac{\partial L_i}{\partial f_w} \frac{\partial f_w}{\partial w} \\
&= \frac{\partial L_i}{\partial f_w} x_i.
\end{align*}
Because the last $d - d_{\text{eff}}$ coordinates of $x_i$ are zero, the gradient $\frac{\partial L_i}{\partial w}$ vanishes in those coordinates for every example, and hence so does any batch gradient $\frac{1}{|B|}\sum_{i \in B} \frac{\partial L_i}{\partial w}$. Consequently, the null coordinates of $w$ remain identical to those of $w_0$ at every step of gradient descent.
\end{proof}

\begin{theorem}
\label{thm:gradnorm}
For any fixed $\epsilon \in (0, 1)$, as $d \to \infty$, the norm of the learned weight vector $w$ satisfies
\[
\|w\|_2 \ge (1 - \epsilon)\sqrt{d - d_{\text{eff}}}\,\sigma_1
\]
with probability tending to $1$ over the random initialization.
\end{theorem}

\begin{proof}
Let $w^{\text{null}}$ denote the orthogonal projection of $w$ onto the $(d - d_{\text{eff}})$-dimensional null subspace. By Theorem~\ref{thm:no-change} and the rotational invariance of the isotropic initialization $w_0 \sim \mathcal{N}(0, \sigma_1^2 I_d)$, the coordinates of $w^{\text{null}}$ in an orthonormal basis of the null subspace are i.i.d.\ $\mathcal{N}(0, \sigma_1^2)$ random variables.

Since $\lim_{d \to \infty} d_{\text{eff}}/d = 0$, the dimension $ d - d_{\text{eff}}$ goes to infinity as $d \to \infty$. By standard norm concentration of Gaussian random vectors,  for any fixed $\epsilon \in (0, 1)$, 
\[
(1 - \epsilon)\sqrt{d - d_{\text{eff}}}\,\sigma_1 \le \|w^{\text{null}}\|_2 \le (1 + \epsilon)\sqrt{d - d_{\text{eff}}}\,\sigma_1
\]
holds with probability tending to $1$. Since $\|w\|_2 \ge \|w^{\text{null}}\|_2$, the result follows.
\end{proof}

\begin{theorem}
\label{thm:adv-null}
Assume $\sigma_1^2 = \frac{1}{d}$. Fix an input $x$ independently of initialization, and assume
$|f_w(x)|<C$, where $C>0$ is independent of $d$.
Then, with probability tending to $1$ over the initialization as $d \to \infty$, for any target label $y \in \{-1, +1\}$, there exists a perturbation $\delta$ in the null directions such that
\[
y f_w(x + \delta) > C \quad \text{and} \quad \frac{\|\delta\|_2}{\mathbb{E}[\|x\|_2]} \xrightarrow{d \to \infty} 0.
\]
\end{theorem}

\begin{proof}
Let $w^{\text{null}}$ be the orthogonal projection of $w$ onto the null subspace, and define $\delta = 3C y w^{\text{null}}$. Writing $w = w^{\text{sig}} + w^{\text{null}}$ with $w^{\text{sig}} \perp w^{\text{null}}$, we have $w^T w^{\text{null}} = \|w^{\text{null}}\|_2^2$, and therefore
\[
f_w(x + \delta) = w^T(x + 3C y w^{\text{null}}) = f_w(x) + 3C y \|w^{\text{null}}\|_2^2.
\]
Multiplying by $y \in \{-1, +1\}$ (so $y^2 = 1$) and using $|f_w(x)| < C$ gives
\[
y f_w(x + \delta) = y f_w(x) + 3C \|w^{\text{null}}\|_2^2 > -C + 3C \|w^{\text{null}}\|_2^2.
\]
With $\sigma_1^2 = \frac{1}{d}$ and $\lim_{d \to \infty} \frac{d - d_{\text{eff}}}{d} = 1$, the two-sided norm concentration in the proof of  Theorem~\ref{thm:gradnorm} implies $\|w^{\text{null}}\|_2^2 \xrightarrow{p} 1$ as $d \to \infty$. On the high-probability event $\left\{\frac{2}{3} \le \|w^{\text{null}}\|_2^2 \le \frac{4}{3}\right\}$, we obtain
\[
y f_w(x + \delta) > -C + 3C\left(\frac{2}{3}\right) = C,
\]
while $\|\delta\|_2 = 3C\|w^{\text{null}}\|_2 \le 2\sqrt{3}\,C = O(1)$. Since $\mathbb{E}[\|x\|_2] = \Theta(\sqrt{d})$, it follows that
\[
\frac{\|\delta\|_2}{\mathbb{E}[\|x\|_2]} = O(d^{-1/2}) \xrightarrow{d \to \infty} 0. \qedhere
\]
\end{proof}

\subsection{Nonlinear classifier}

We make the same assumptions on the signal as before, but consider a nonlinear $K$-class classifier that outputs class probabilities $p_{\theta}(x) \in \mathbb{R}^K$. Fix a target category and denote by $f^{\text{target}}_\theta(x) = \log p^{\text{target}}_\theta(x)$ the log probability of that category. Note that $f^{\text{target}}_\theta(x) \le 0$ (with strict inequality for softmax outputs), and for any $\epsilon \in (0, \ln 2]$, having $f^{\text{target}}_\theta(x) > -\epsilon$ implies that the target category has probability strictly greater than $e^{-\epsilon} \ge \frac{1}{2}$ and is therefore the classifier's predicted category.

Assuming the first layer is linear with weight matrix $W_1 \in \mathbb{R}^{H \times d}$ , we write
\[
f^{\text{target}}_\theta(x) = g^{\text{target}}(W_1 x),
\]
where $g^{\text{target}} : \mathbb{R}^H \to \mathbb{R}$ represents all subsequent layers and is assumed to be continuously differentiable ($C^1$). The entries of $W_1$ are initialized i.i.d.\ from $\mathcal{N}(0, \sigma_1^2)$, and the network is trained using unregularized gradient descent.

\begin{theorem}
\label{thm:mlp-no-change}
At every iteration of unregularized gradient descent, the projection of the rows of $W_1$ onto the null directions remains unchanged from its initial random value.
\end{theorem}

\begin{proof}
Working in the orthonormal PCA eigenbasis (which leaves both the isotropic initialization of $W_1$ and Euclidean gradient descent invariant), every training example $x_i$ has zeros in its last $d - d_{\text{eff}}$ coordinates. Let $h_i = W_1 x_i \in \mathbb{R}^H$ and let $L_i$ denote the training loss on $x_i$. By the chain rule,
\[
\frac{\partial L_i}{\partial W_1} 
= \left(\frac{\partial L_i}{\partial h_i}\right) x_i^T 
\]
where $\frac{\partial L_i}{\partial h_i} \in \mathbb{R}^H$ is a column vector. Because the last $d - d_{\text{eff}}$ entries of $x_i$ vanish, the outer product $\left(\frac{\partial L_i}{\partial h_i}\right) x_i^T \in \mathbb{R}^{H \times d}$ has zeros in its last $d - d_{\text{eff}}$ columns for every training example, and hence so does any mini-batch gradient. Thus, the last $d - d_{\text{eff}}$ columns of $W_1$ remain unchanged throughout training.
\end{proof}

\begin{theorem}
\label{thm:large-gradient-mlp}
Denote by $\eta_W$ the projection of the random initialization $W_1$ onto the null directions, and define $c(x) = \left\|\frac{\partial f^{\text{target}}_\theta}{\partial h(x)}\right\|_2$. For any fixed $\epsilon_0 \in (0, 1)$ and any input $x \in \mathbb{R}^d$ independent of $\eta_W$, with probability tending to $1$ over the random initialization as $d \to \infty$, the learned classifier satisfies
\[
\left\|\frac{\partial f^{\text{target}}_\theta}{\partial x}\right\|_2 
\ge \left\|P_{\text{null}} \frac{\partial f^{\text{target}}_\theta}{\partial x}\right\|_2 
\ge (1 - \epsilon_0)\, c(x) \sqrt{(d - d_{\text{eff}}) \sigma_1^2},
\]
where $P_{\text{null}}$ denotes orthogonal projection onto the null directions. Moreover, if $x^{\text{null}} = 0$ (in particular, if $x$ lies in the support of the data distribution), then $c(x)$ is independent of $\eta_W$.
\end{theorem}

\begin{proof}
Denoting $h(x) = W_1 x$, the chain rule gives the row vector
\begin{equation}
\frac{\partial f^{\text{target}}_\theta}{\partial x} = \frac{\partial f^{\text{target}}_\theta}{\partial h(x)} \frac{\partial h(x)}{\partial x} = \alpha(x) W_1,
\label{partial-one-eq}
\end{equation}
where $\alpha(x) = \frac{\partial f^{\text{target}}_\theta}{\partial h(x)} \in \mathbb{R}^{1 \times H}$ and $c(x) = \|\alpha(x)\|_2$.

In the PCA eigenbasis, write $x = (x^{\text{sig}}, x^{\text{null}})$ and $W_1 = [W_1^{\text{sig}},\, \eta_W]$, where $W_1^{\text{sig}} \in \mathbb{R}^{H \times d_{\text{eff}}}$ and $\eta_W \in \mathbb{R}^{H \times m}$ with $m = d - d_{\text{eff}}$. On the training set, $x_i^{\text{null}} = 0$, so $h_i = W_1^{\text{sig}} x_i^{\text{sig}}$ and the gradient updates for $W_1^{\text{sig}}$ and all subsequent layers depend only on $(W_1^{\text{sig}}, \theta_{>1})$ and never on $\eta_W$. Thus the learned parameters $(W_1^{\text{sig}}, \theta_{>1})$ are independent of $\eta_W$, and if $x^{\text{null}} = 0$, then $h(x) = W_1^{\text{sig}} x^{\text{sig}}$ and $c(x)$ are likewise independent of $\eta_W$.

In the PCA eigenbasis, \eqref{partial-one-eq} decomposes as
\[
\frac{\partial f^{\text{target}}_\theta}{\partial x} = \bigl[\alpha(x) W_1^{\text{sig}},\, \alpha(x)\eta_W\bigr],
\]
so $\left\|P_{\text{null}}\frac{\partial f^{\text{target}}_\theta}{\partial x}\right\|_2 = \|\alpha(x)\eta_W\|_2$. Condition on $x$ (which is independent of $\eta_W$). If $x^{\text{null}} \neq 0$, let $u_1 = x^{\text{null}} / \|x^{\text{null}}\|_2 \in \mathbb{R}^m$ and extend $u_1$ to an orthonormal basis $\{u_1, u_2, \dots, u_m\}$ of $\mathbb{R}^m$; if $x^{\text{null}} = 0$, let $\{u_1, \dots, u_m\}$ be any fixed orthonormal basis of $\mathbb{R}^m$. Setting $Q = [u_1, \dots, u_m] \in O(m)$, orthogonal invariance of i.i.d.\ Gaussian entries implies that
\[
\eta_W Q = \bigl[\eta_W u_1,\, \tilde{\eta}_{W,-1}\bigr]
\]
has i.i.d.\ $\mathcal{N}(0, \sigma_1^2)$ entries, so its first column $\eta_W u_1 \in \mathbb{R}^H$ is independent of the remaining columns $\tilde{\eta}_{W,-1} \in \mathbb{R}^{H \times (m-1)}$. Because $h(x) = W_1^{\text{sig}} x^{\text{sig}} + \|x^{\text{null}}\|_2 (\eta_W u_1)$ depends on $\eta_W$ only through $\eta_W u_1$, the vector $\alpha(x)$ (and hence $c(x)$) is completely independent of $\tilde{\eta}_{W,-1}$.

If $c(x) = 0$, the desired inequality holds trivially. When $c(x) > 0$, conditional on $\alpha(x)$, the row vector $\alpha(x)\tilde{\eta}_{W,-1} \in \mathbb{R}^{1 \times (m-1)}$ has i.i.d.\ $\mathcal{N}\bigl(0, c(x)^2 \sigma_1^2\bigr)$ entries. By standard Gaussian norm concentration applied with $\epsilon_0 / 2$, for all $d$ sufficiently large that $\bigl(1 - \frac{\epsilon_0}{2}\bigr)\sqrt{\frac{m-1}{m}} \ge 1 - \epsilon_0$, we have with probability tending to $1$ as $d \to \infty$:
\begin{eqnarray}
    \|\alpha(x)\eta_W\|_2 
&=& \|\alpha(x)\eta_W Q\|_2 \\
&\ge& \|\alpha(x)\tilde{\eta}_{W,-1}\|_2 \\ 
&\ge& \left(1 - \frac{\epsilon_0}{2}\right) c(x) \sqrt{(m - 1)\sigma_1^2} \\ 
&\ge& (1 - \epsilon_0)\, c(x) \sqrt{(d - d_{\text{eff}})\sigma_1^2}.
\end{eqnarray}

Since $\left\|\frac{\partial f^{\text{target}}_\theta}{\partial x}\right\|_2 \ge \left\|P_{\text{null}}\frac{\partial f^{\text{target}}_\theta}{\partial x}\right\|_2$, the result follows.
\end{proof}

\begin{theorem}
\label{thm:nonlinear-brittle}
Assume $\sigma_1^2 = \frac{1}{d}$ and $H \leq d$. Fix an input $x$ independently of initialization, and assume $f^{\text{target}}_\theta(x)>-C$, where $C>0$ is independent of $d$. Suppose further that $\left\|\frac{\partial f}{\partial h(x)}\right\|> c_0$ and that for all $z$ in a ball around $x$ with radius $R=2 \frac{-\epsilon_c-f(x)}{c_0}$,  $\left\|\frac{\partial f}{\partial h(z)}-\frac{\partial f}{\partial h(x)}\right\| < \frac{c_0}{10}$. Then, with probability tending to $1$ over the initialization as $d \to \infty$ there exists a perturbation $\delta$ in the null directions such that $x+\delta$ will be confidently classified as the target category and the norm of the perturbation $\delta$ is negligible compared to that of $x$:
\[
f^{\text{target}}_\theta(x + \delta) > -\epsilon_c \quad \text{and} \quad \frac{\|\delta\|_2}{\mathbb{E}[\|x\|_2]} \xrightarrow{d \to \infty} 0.
\]
\end{theorem}

\begin{proof}

Since $\sigma_1^2 = \frac{1}{d}$ and $\lim_{d \to \infty} \frac{d - d_{\text{eff}}}{d} = 1$, applying the concentration argument in Theorem~\ref{thm:large-gradient-mlp} with $\epsilon_0 = \frac{1}{31}$ implies that, with probability tending to $1$ as $d \to \infty$,
\[
\left\| \alpha(x) \eta_W \right\|_2 \ge \frac{30}{31} c_0\sqrt{(d-d_{eff})/d}\geq \frac{29}{30} c_0
\]

Let $q=d-d_{\mathrm{eff}}$. The standard Gaussian operator-norm bound gives, for $t>0$,
\[
 \Pr\!\left\{\|\eta_W\|_{\mathrm{op}}>
       \frac{\sqrt H+\sqrt q}{\sqrt d}+t\right\}
 \leq2\exp(-c d t^2),
\]
where $c>0$ is an absolute constant. Since $H,q\leq d$, setting $t=1$ gives $\|\eta_W\|_{\mathrm{op}}\leq3$ with probability
tending to one as $d \rightarrow \infty$.
Thus, for any $x_k$ in the ball around $x$ we have:

\begin{eqnarray*}
    \left\| \alpha(x_k) \eta_W \right\|_2 &\ge& \left\| \alpha(x) \eta_W \right\|_2 - \left\| (\alpha(x_k)-\alpha(x)) \eta_W \right\| \\
&\ge& \left\| \alpha(x) \eta_W \right\|_2 - \left\| (\alpha(x_k)-\alpha(x))\right\|3 \\
 &\ge & \frac{29}{30}c_0 - 3 \frac{c_0}{10} \\
 &=& \frac{2}{3} c_0
\end{eqnarray*}

Because $g^{\text{target}}$ is $C^1$,  there exists $\delta_{\text{unif}} > 0$ such that for all $z,z' \in B(x,R)$ $\|z - z'\|_2 \le \delta_{\text{unif}}$ implies $\left\| \alpha(z) \eta_W - \alpha(z') \eta_W \right\|_2 \le \frac{1}{12}c_0$.

Choose an integer $N$ large enough that $\epsilon := 2 \frac{-\epsilon_c- f(x)} {c_0 N} \le \delta_{\text{unif}}$, set $x_0 = x$, and iteratively define for $k = 0, \dots, N-1$:
\[
x_{k+1} = x_k + \epsilon u_k, \qquad u_k = \frac{ [0,\alpha(x_k) \eta_W]}{\|\alpha(x_k) \eta_W\|}
\]
Each $u_k$ lies in the null subspace with $\|u_k\|_2 = 1$, and
\[
\|x_k - x\|_2 \le k\epsilon \le N\epsilon = R \
\]
so $x_k \in \overline{B}(x, R)$ for all $k = 0, \dots, N$.

By the mean value theorem, for each step there is a point $\xi_k$ on the line segment between $x_k$ and $x_{k+1}$ such that
\begin{align*}
f^{\text{target}}_\theta(x_{k+1}) - f^{\text{target}}_\theta(x_k) 
&= \epsilon \left\langle \nabla_x f^{\text{target}}_\theta(\xi_k), u_k \right\rangle
\end{align*}
Since $u_k$ is in the null direction we can rewrite this as:
\begin{align*}
f^{\text{target}}_\theta(x_{k+1}) - f^{\text{target}}_\theta(x_k) 
= \epsilon \left\langle \alpha(\xi_k) \eta_W, u_k \right\rangle 
\end{align*}
so that:
\begin{align*}
f^{\text{target}}_\theta(x_{k+1}) - f^{\text{target}}_\theta(x_k) 
&= \epsilon \left\langle [0,\alpha(x_k) \eta_W], u_k \right\rangle \\
&+ 
\epsilon \left\langle [0,\alpha(\xi_k)\eta_W]-[0,\alpha(x_k)\eta_W], u_k \right\rangle
\end{align*}
The first term is simply $\epsilon \|\alpha(x_k)\eta_W\|$ which is at least $\epsilon \frac{2}{3} c_0$ and by Cauchy-Schwartz, the absolute value of the second term is at most $\epsilon\frac{1}{12}c_0$. This implies that:
\begin{align*}
f^{\text{target}}_\theta(x_{k+1}) - f^{\text{target}}_\theta(x_k) 
&\ge \epsilon \left(\frac{2}{3}c_0 - \frac{1}{12}c_0\right) = \frac{7}{12}\epsilon c_0>\frac{1}{2}\epsilon c_0.
\end{align*}

Summing over $k = 0, \dots, N-1$ gives
\begin{align*}
f^{\text{target}}_\theta(x_N) 
&= f^{\text{target}}_\theta(x) + \sum_{k=0}^{N-1} \left(f^{\text{target}}_\theta(x_{k+1}) - f^{\text{target}}_\theta(x_k)\right) \\
&> f^{\text{target}}_\theta(x)  + N\left(\frac{1}{2}\epsilon c_0\right) \\
&=  f^{\text{target}}_\theta(x) + (-\epsilon_c-f^{\text{target}}_\theta(x)) = -\epsilon_c.
\end{align*}
Setting $\delta = x_N - x = \sum_{k=0}^{N-1} \epsilon u_k$, we have $\delta$ in the null subspace with $\|\delta\|_2 \le N\epsilon = 2 \frac{-\epsilon_c-f^{target}_\theta(x)}{c_0} \leq 2 \frac{C}{c_0} = O(1)$. Since $\mathbb{E}[\|x\|_2] = \Theta(\sqrt{d})$, it follows that
\[
\frac{\|\delta\|_2}{\mathbb{E}[\|x\|_2]} = O(d^{-1/2}) \xrightarrow{d \to \infty} 0. \qedhere
\]
\end{proof}

\subsection{Convolutional Case}
We now consider a deep nonlinear classifier whose first layer is patch-based or convolutional, such as a Vision Transformer (ViT) or a Convolutional Neural Network (CNN). Given an input image $x$, the first layer extracts $M$ patches $p_1, \dots, p_M \in \mathbb{R}^d$ via linear extraction operators $p_m = \mathcal{E}_m x$ and applies a shared linear transformation $W_1 \in \mathbb{R}^{H \times d}$ to each patch, producing $h_m = W_1 p_m \in \mathbb{R}^H$. (In ViTs, $W_1$ is the patch embedding matrix; in CNNs, the rows of $W_1$ are the first-layer filters.) Subsequent layers map $(h_1, \dots, h_M)$ to softmax class probabilities, and we denote by $f^{\text{target}}_\theta(x)$ the log probability of the target category:
\[
f^{\text{target}}_\theta(x) = g^{\text{target}}(W_1 p_1, \dots, W_1 p_M),
\]
where $g^{\text{target}}$ is assumed to be a $C^1$ function.
We initialize $W_1$ with i.i.d.\ entries from $\mathcal{N}(0, \sigma_1^2)$ and train with unregularized gradient descent. We assume the patches are supported in a $d_{\text{eff}}$-dimensional subspace of $\mathbb{R}^d$ with $\lim_{d \to \infty} \frac{d_{\text{eff}}}{d} = 0$ and by stationarity across patch pixels and Theorem~\ref{thm:zero-mean} (assuming the first patch PCA vector is constant), the last $d - d_{\text{eff}}$ PCA coordinates of every patch vanish almost surely. We assume the patches are translation-invariant and  satisfy $\mathbb{E}[\|p_m\|_2] = \Theta(\sqrt{d})$. We refer to the top $d_{\text{eff}}$ patch PCA directions as the \emph{signal directions} and their orthogonal complement of dimension $d - d_{\text{eff}}$ as the \emph{null directions}.

\begin{theorem}
\label{thm:patch-nochange}
At every iteration of gradient descent, the projection of the rows of $W_1$ onto the null directions remains unchanged from its initial random value.
\end{theorem}

\begin{proof}
Working in the orthonormal patch PCA eigenbasis (which leaves both the isotropic initialization of $W_1$ and Euclidean gradient descent invariant), every patch $p_{i,m}$ of every training image $x_i$ vanishes in its last $d - d_{\text{eff}}$ coordinates. Let $h_{i,m} = W_1 p_{i,m}$ and let $L_i$ denote the loss on image $x_i$. By the chain rule and weight sharing across patches,
\[
\frac{\partial L_i}{\partial W_1} = \sum_{m=1}^M \left(\frac{\partial L_i}{\partial h_{i,m}}\right) p_{i,m}^T.
\]
Since each $p_{i,m}$ has zeros in its last $d - d_{\text{eff}}$ coordinates, every outer product in the sum vanishes in its last $d - d_{\text{eff}}$ columns, and therefore so does $\frac{\partial L_i}{\partial W_1}$ (as well as any mini-batch gradient). Hence the projection of $W_1$ onto the null subspace is invariant throughout training.
\end{proof}

\begin{theorem}
\label{thm:patch-gradnorm}
Let $\eta_W$  denote the projection of $W_1$ to the null directions. and define $c_m(x) = \left\|\frac{\partial f^{\text{target}}_\theta}{\partial h_m(x)}\right\|_2$. Assume the number of patches $M$ is fixed. For any fixed $\epsilon_0 \in (0, 1)$ and any input image $x$ independent of $\eta_W$, with probability tending to $1$ over the random initialization as $d \to \infty$, the learned classifier satisfies simultanously for all $m=1,\ldots,M$:
$\left\|\frac{\partial f^{\text{target}}_\theta}{\partial p_m}(x)\right\|_2 \geq (1-\epsilon_0) c_m(x) \sqrt{(d - d_{\text{eff}})\sigma_1^2}$

\end{theorem}

\begin{proof}
    The proof follows Theorem~\ref{thm:large-gradient-mlp} but we condition on the null coordinates of all patches. 

    Set $q=d-d_{\mathrm{eff}}$ and
\[
V=\operatorname{span}\{p_1^{\mathrm{null}}(x),\ldots,p_M^{\mathrm{null}}(x)\},
\qquad r=\dim V.
\]
Choose an orthogonal matrix $Q$ whose first $r$ columns span $V$, and write $\eta_WQ=[A,B]$, where $B$ has $q-r$ columns. The Gaussian matrices $A$ and $B$ are independent. The learned signal weights and downstream parameters are independent of $\eta_W$, and all patch embeddings at $x$ depend on $\eta_W$ only through $A$. Thus $\alpha_m(x)=\partial f/\partial h_m(x)$ is independent of $B$ for every $m$.
Conditional on $\alpha_m(x)$, Gaussian norm concentration gives
\[
\|\alpha_m(x)\eta_W\|_2\geq\|\alpha_m(x)B\|_2
\geq(1-\epsilon_0/2)c_m(x)\sqrt{(q-r)\sigma_1^2}
\]
with probability tending to $1$; the claim is trivial if $c_m(x)=0$. Since $r\leq M$ and $M$ is fixed, $(1-\epsilon_0/2)\sqrt{(q-r)/q}\geq(1-\epsilon_0)$ for sufficiently large $d$. The chain rule identifies $\|\alpha_m(x)\eta_W\|_2$ with the null-projected patch-gradient norm. A union bound over the fixed number of patches proves the simultaneous claim.
\end{proof}

\begin{theorem}
\label{thm:patch-negligible}
Assume fixed number of non-overlapping patches, that $\sigma_1^2 = \frac{1}{d}$, $H \leq d$. Fix an input $x$ independently of initialization, and assume
$f^{\text{target}}_\theta(x)>-C$, where $C>0$ is independent of $d$. Suppose further that there exists a non-empty subset of patch indices $M^*$ such that $c_m(x) = \left\|\frac{\partial f}{\partial h_m(x)}\right\|> c_0$ and that for all $z$ in a ball around $x$ with radius $R=2 \frac{-\epsilon_c-f(x)}{c_0}$,  $\left\|\frac{\partial f}{\partial h_m(z)}-\frac{\partial f}{\partial h_m(x)}\right\| < \frac{c_0}{10}$ for all $m \in M^*$. 
Then, with probability tending to $1$ over the initialization as $d \to \infty$, for any $\epsilon_c > 0$ there exists a perturbation $\delta$ such that for all $m$  $\delta_m = \mathcal{E}_m \delta$  lies in the null directions and
\[
f^{\text{target}}_\theta(x + \delta) > -\epsilon_c \quad \text{and} \quad \frac{\|\delta\|_2}{\mathbb{E}[\|x\|_2]} \xrightarrow{d \to \infty} 0.
\]
\end{theorem}
\begin{proof}
The proof follows the proof of theorem~\ref{thm:nonlinear-brittle} except that at each iteration we only perturb one patch $m \in M^*$ and choose $u_k$ by projection $\frac{\partial f^{\text{target}}_\theta}{\partial p_m}(x_k)$ onto the null directions.   Since the patches are non-overlapping this guarantees that at each iteration $f^{\text{target}}_\theta(x_k)$ is increased by the required amount $\frac{1}{2} \epsilon c_0$ and the norm of the total perturbation is still guaranteed to be less than $\frac{2C}{c_0}$. Furthermore, since each perturbation is in the null direction of a particular patch, the total perturbation has the property that each of its patches is in the null direction.
\end{proof}

\section{Regularized Gradient Descent}
We now consider the case where we perform gradient descent with "weight decay" regularization, i.e. for each weight vector $w$ in the network we add to the training loss a term of the form:
\begin{equation}
   \label{eq:regularization}
    R(w)=  \frac{\lambda}{2} \|w\|^2
\end{equation}

We now show that all the theorems that we proved previously for unregularized gradient descent hold for regularized gradient descent as well, except we need to add a multiplicative factor that depends on the regularization constant, the learning rate and the number of iterations. Specifically this constant is given by:
\begin{equation}
    \beta=\left(1-\eta \lambda \right)^T
\end{equation}

We assume that $\beta$ is independent of dimension and positive (i.e. that $\eta \lambda <1$). 
For clarity of exposition, we give here the results for the deep  nonlinear classifier whose first layer is linear. 

\begin{theorem}
\label{thm:patch-change-regularized}
Let $\eta_W$  denote the projection of $W_1$ to the null directions.
After $T$ iterations of regularized gradient descent with learning rate $\eta$ and regularization constant $\lambda$, the projection of the rows of $W_1$ onto the null directions is equal to: 
\begin{equation}
    W_1^{\text{null}}(T)= \left(1 - \eta \lambda \right)^T\eta_W = \beta \eta_W
\end{equation}
\end{theorem}

\begin{proof}
Since the regularization depends on the squared norm of the weight vector, and the PCA transformation is orthogonal, we can again without loss of generality analyze the gradient updates in PCA space. Let $w$ be a column of $W_1$ that corresponds to the null direction, then as shown in previous proofs (e.g.~\ref{thm:mlp-no-change}) the gradient of the training loss is zero and the gradient of the regularization term (equation~\ref{eq:regularization}) is $ \lambda w$ so that:
\begin{equation}
w(t)=w(t-1)-\eta \lambda w(t-1) = (1-\eta\lambda) w(t-1)
\end{equation}
or:
\begin{equation}
w(T)= \left( 1-\eta\lambda\right)^T w(0)
\end{equation}
Applying this to all columns in the null space gives the desired result.
\end{proof}

\begin{theorem}
\label{thm:large-gradient-regularized}

Denote by $\eta_W$ the projection of the random initialization $W_1(0)$ onto the null directions.  After $T$ iterations of regularized gradient descent with learning rate $\eta$ and regularization constant $\lambda$,
for each fixed input $x$ chosen independently of initialization and each fixed $\epsilon_0\in(0,1)$, with probability tending to one over initialization as $d\to\infty$, the learned classifier satisfies:
\[
\|\frac{\partial f^{target}}{\partial x}\| \geq (1-\epsilon_0) c(x) \sqrt{(d-d_{eff}) \sigma_1^2} \left( 1-\eta\lambda\right)^T 
\]
with $c(x) = \left\|\frac{\partial f^{\text{target}}_\theta}{\partial h(x)}\right\|_2$. 
 \end{theorem}

 \begin{proof}
 The proof is identical to that of Theorem~\ref{thm:large-gradient-mlp}, but following Theorem~\ref{thm:patch-change-regularized} we replace $\eta_W$ with  $\left(1 - \eta \lambda \right)^T \eta_W$.
 \end{proof}

\begin{theorem}
\label{thm:nonlinear-brittle-regularization}
Assume $\sigma_1^2 = \frac{1}{d}$ and we run regularized gradient descent for $T$ iterations with learning rate $\eta$ where  $T,\eta,\lambda$  do not depend on the dimension $d$.
Assume $H \leq d$, fix an input $x$ independently of initialization, and assume
$f^{\text{target}}_\theta(x)>-C$, where $C>0$ is independent of $d$. Suppose further that $\left\|\frac{\partial f}{\partial h(x)}\right\|> c_0$ and that for all $z$ in a ball around $x$ with radius $R=2 \frac{-\epsilon_c-f(x)}{\beta c_0}$,  $\left\|\frac{\partial f}{\partial h(z)}-\frac{\partial f}{\partial h(x)}\right\| < \frac{c_0}{10}$. Then, with probability tending to $1$ over the initialization as $d \to \infty$ there exists a perturbation $\delta$ in the null directions such that $x+\delta$ will be confidently classified as the target category and the norm of the perturbation $\delta$ is negligible compared to that of $x$:
\[
f^{\text{target}}_\theta(x + \delta) > -\epsilon_c \quad \text{and} \quad \frac{\|\delta\|_2}{\mathbb{E}[\|x\|_2]} \xrightarrow{d \to \infty} 0.
\]
\end{theorem}

 \begin{proof}
 Again the proof is identical to that of Theorem~\ref{thm:nonlinear-brittle}, but 
 following Theorems~\ref{thm:patch-change-regularized} and~\ref{thm:large-gradient-regularized},
 we replace $\eta_W$ with  $\left(1 - \eta \lambda \right)^T \eta_W = \beta \eta_W$. This means that the number of steps we need to take in order to ensure that $f^{\text{target}}(x+\delta)>-\epsilon_c$ increases by a factor of $1/\beta$ and this means that the size of the perturbation $\delta$ will also increase by a factor of $1/\beta$. However, since $\beta$ is independent of $d$, the perturbation is still guaranteed to be negligible in comparison to the expected norm of the input, which is $O(\sqrt{d})$.  
 \end{proof}

\begin{figure*}
        \centering
    \includegraphics[width=0.3\linewidth]{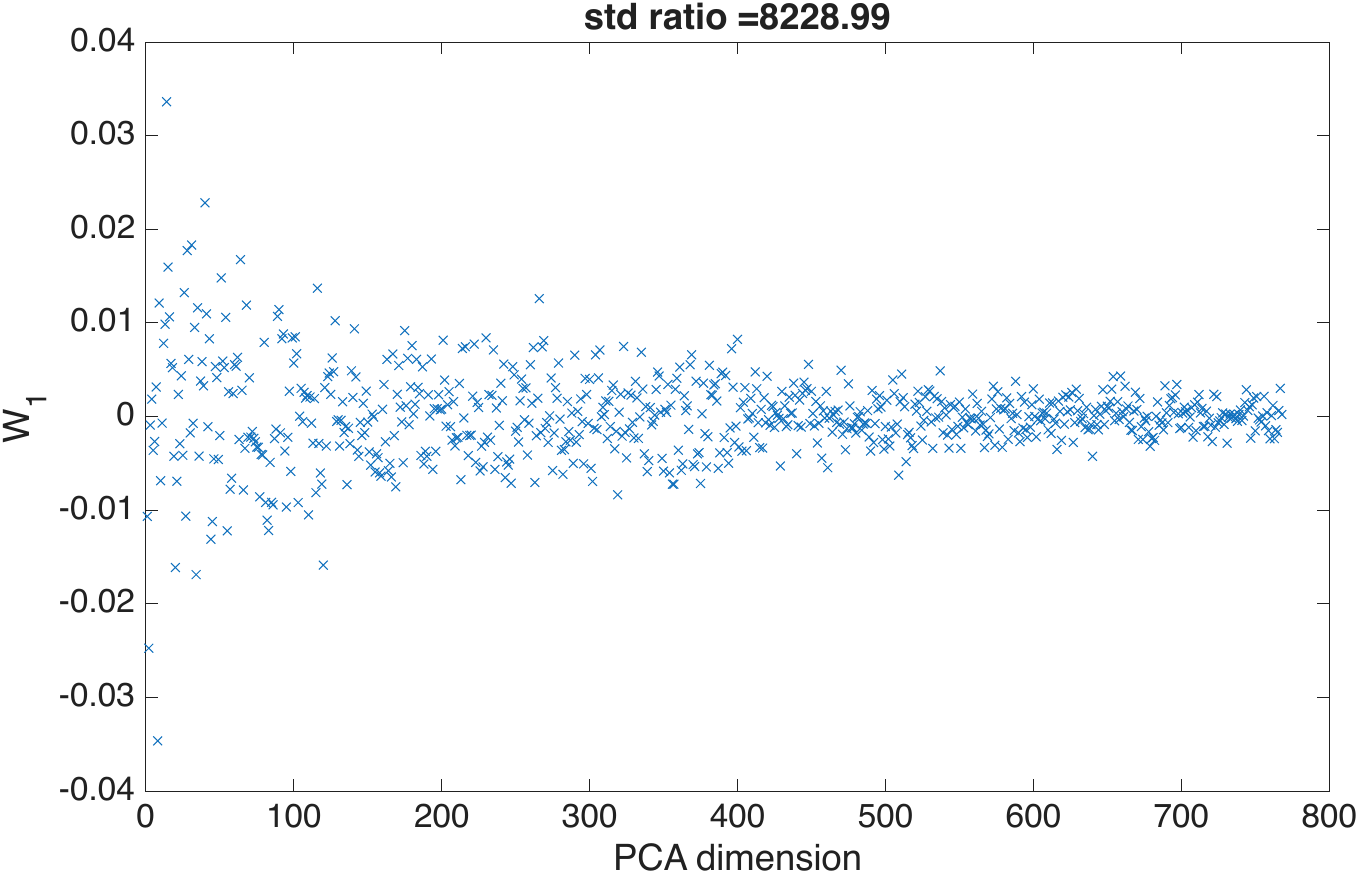}
    \includegraphics[width=0.3\linewidth]{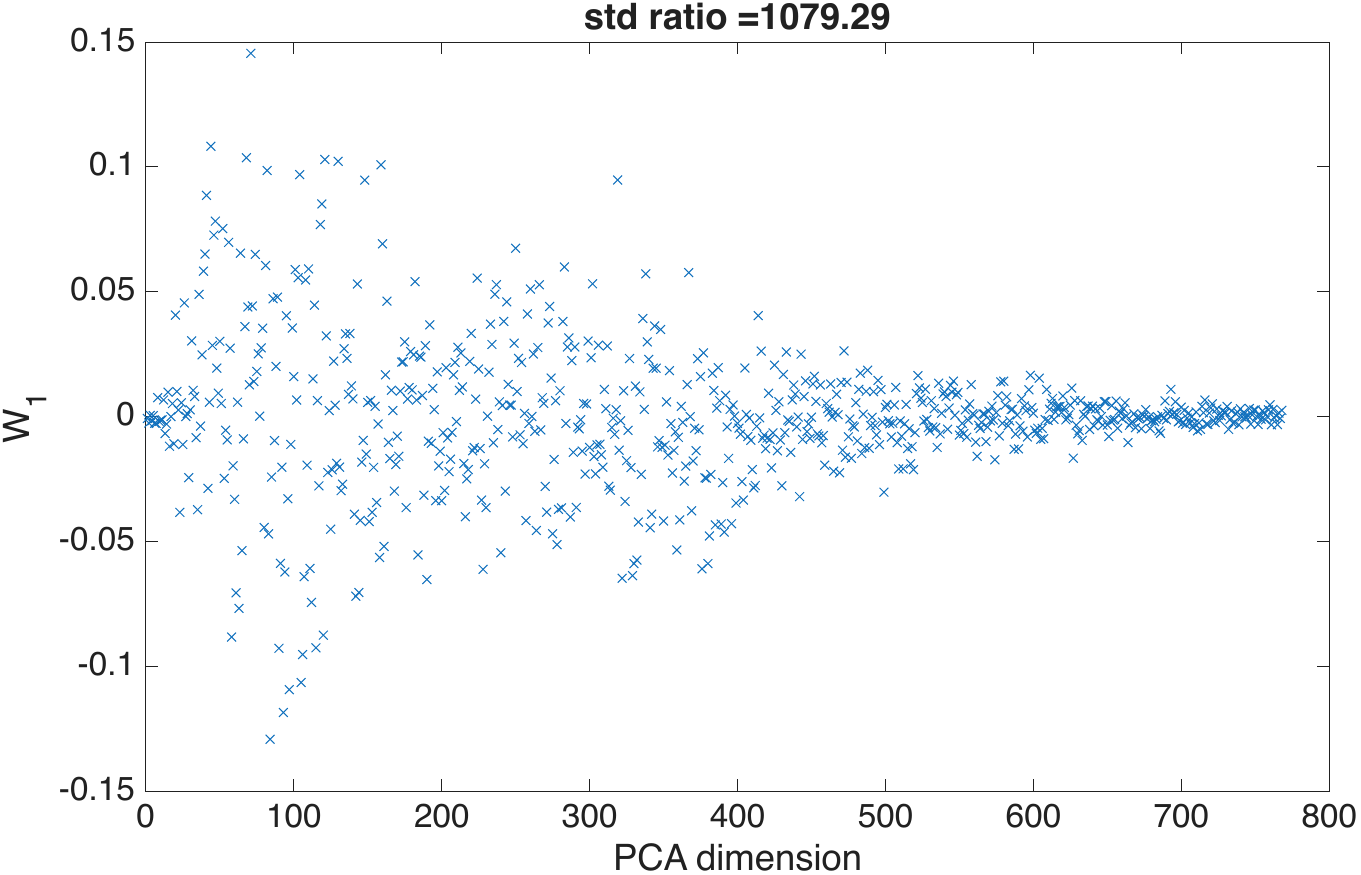}
    \includegraphics[width=0.3\linewidth]{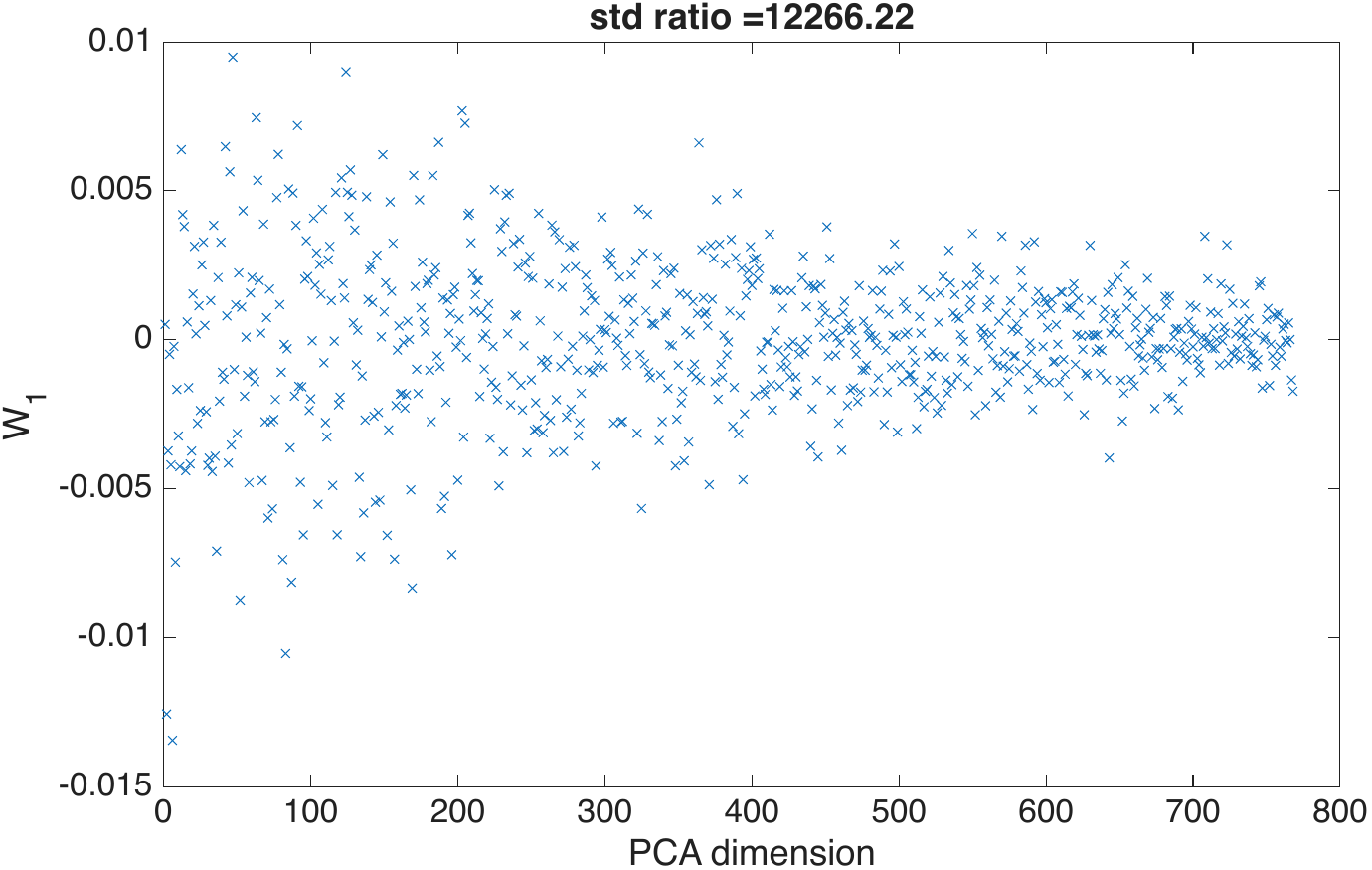}
    \caption{Projections onto PCA space of three columns of the patch embedding matrix $W_1$ in VitB16. Note that even though the last 679 contain almost no signal in natural images (less than 1\% of the signal), the weights in the first layer are nonzero in these coordinates suggesting that despite the use of regularization, some effects of the random initialization linger. }
    \label{fig:beta}
\end{figure*}

\begin{figure*}
    \begin{tabular}{ccc}
    Orig & Signal Only & Scatter \\
    p(dalmatian)=0.99 & p(dalmatian)=0.97 & \\
    \includegraphics[width=0.3\linewidth]{./images/Teaser/dalmatian-new-orig.png} & 
    \includegraphics[width=0.3\linewidth]{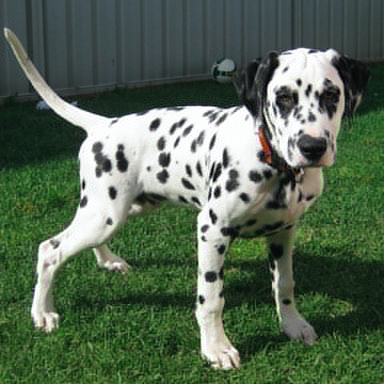} &
    \includegraphics[width=0.3\linewidth]{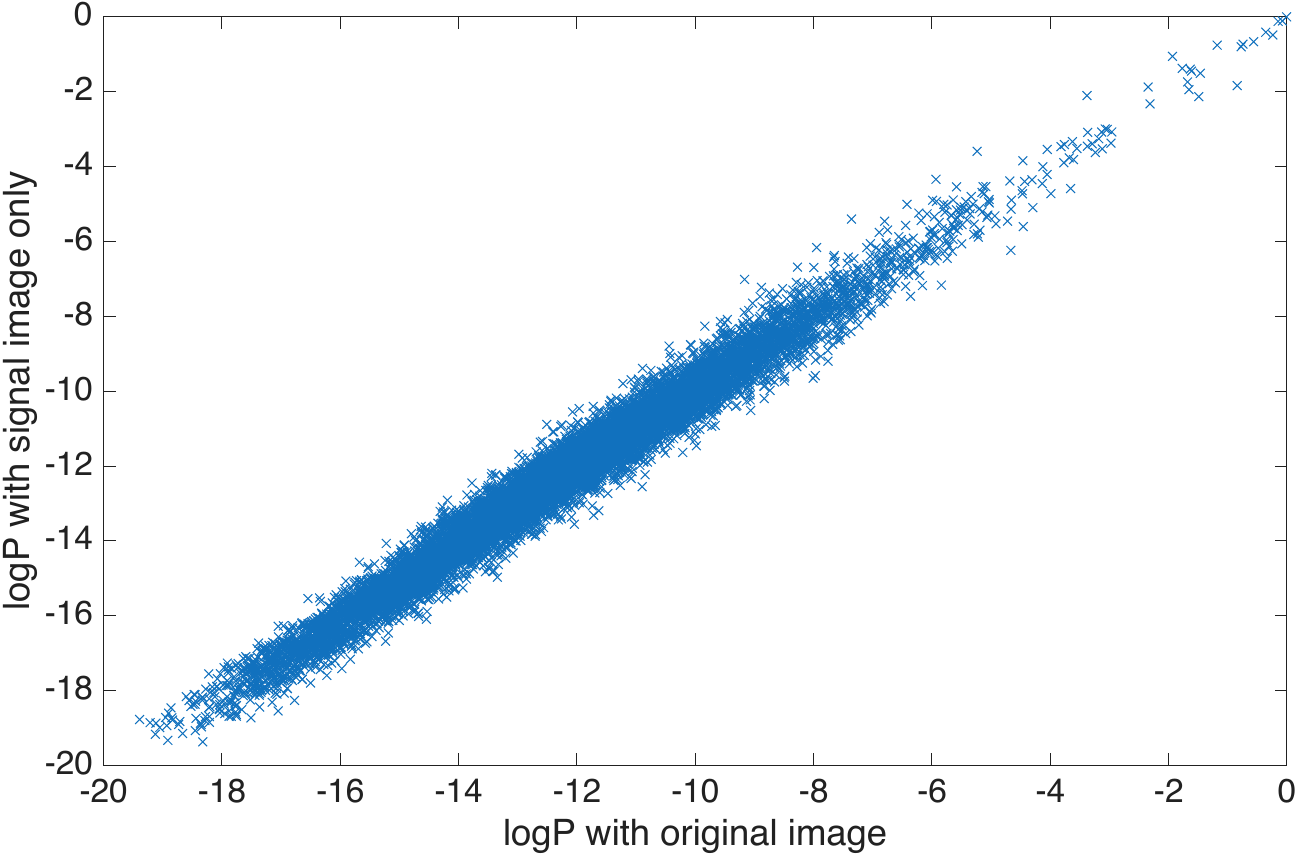}
    \end{tabular}
    \caption{A comparison of the original images and the "signal" image: each non-overlapping patch is projected onto the top $97$ dimensions in PCA space. Visually the images are highly similar and as shown on the right, the log probability assigned to such images by ViTB16 are highly correlated (correlation coefficient $0.98$).}
    \label{fig:signalvsorig}
\end{figure*}

 How small is $\beta$ in SOTA classifiers? Since SOTA classifiers are trained for a large number of epochs, we expect $\beta$ to be small but still significantly far away from zero to make the classifiers brittle.  Figure~\ref{fig:signalvsorig} shows the difference between the original images and the "signal" image: each non-overlapping patch is projected onto the top $97$ dimensions in PCA space (these 97 dimensions capture 99\% of the variance in patches taken from ImageNet). As expected, for clean images, there is a very high correlation between classifying with the original image or the "signal" image.

 Figure~\ref{fig:beta} shows the projections onto PCA space of three columns of the patch embedding matrix $W_1$ in VitB16.
 Note that even though the last 679 contain almost no signal in natural images, the weights in the first layer are nonzero in these coordinates suggesting that despite the use of regularization, some effects of the random initialization linger. The title of each plot shows an estimate of $1/\beta$: the ratio of the standard deviation in the null coordinates divided by $\sqrt{d}$. The mean of $1\beta$ is $7,258$. 

\section{Small Nonzero Variance in the Null Directions}
\label{sec:epsilon-variance}

We now relax the zero-variance assumption of
Theorem~\ref{thm:mlp-no-change}. We show that the entire block of
first-layer weights in an approximate null subspace changes by at most
$O(\sqrt{\epsilon})$ when its largest second-moment eigenvalue is at
most $\epsilon$, provided the training horizon and backpropagated
gradients are controlled. We then combine this bound with weight decay.

Let $U\in\mathbb{R}^{d\times q}$ have orthonormal columns spanning a
fixed approximate null subspace, such as the span of the trailing PCA
eigenvectors. Write
\begin{equation}
 z=U^Tx,\qquad W_1^{\text{null}}(t)=W_1(t)U.
\end{equation}
Thus $z$ contains the input coordinates in this subspace, and
$W_1^{\text{null}}$ is the corresponding block of the first-layer
matrix in PCA coordinates. We use
$L(\theta)=\mathbb{E}[\ell(f_\theta(x),y)]$, with all expectations taken
over the distribution used to compute the updates: either the
population distribution or the uniform distribution on a fixed
training set. The latter gives full-batch gradient descent, with
$\mathbb{E}[\cdot]=n^{-1}\sum_i(\cdot)$.

The relevant second-moment matrix is
\begin{equation}
 S=\mathbb{E}[zz^T]
   =\operatorname{Cov}(z)+\mathbb{E}[z]\mathbb{E}[z]^T.
 \label{eq:epsilon-second-moment}
\end{equation}
Under the stationarity and constant-first-PC assumptions of
Theorem~\ref{thm:zero-mean}, the trailing population PCA coordinates
have zero mean. In that case, $S\preceq\epsilon I_q$ means precisely
that every trailing covariance eigenvalue is at most $\epsilon$.
Here $\preceq$ denotes the positive semidefinite order. This bounds the
largest variance in the subspace, rather than the sum of its variances.

\begin{theorem}[Approximate preservation in the null subspace]
\label{thm:epsilon-subspace}
Suppose $S\preceq\epsilon I_q$. Let
$a_t(x,y)\in\mathbb{R}^H$ denote the gradient of the per-example loss
with respect to the first-layer output $h=W_1(t)x$, and assume
\begin{equation}
 \mathbb{E}[\|a_t(x,y)\|_2^2]\leq G^2,
 \qquad t=0,\ldots,T-1.
\end{equation}
Assume the required gradients exist and, for the population objective,
that differentiation may be interchanged with expectation.
After $T$ iterations of unregularized gradient descent with learning
rate $\eta$,
\begin{equation}
 \label{eq:epsilon-subspace-bound}
 \|W_1^{\text{null}}(T)-W_1^{\text{null}}(0)\|_F
 \leq\eta T G\sqrt{\epsilon}.
\end{equation}
Consequently, this change is $O(\sqrt{\epsilon})$ if $\eta T G$ remains
bounded independently of $\epsilon$.
\end{theorem}

\begin{proof}
By the chain rule, the projected data gradient is
\begin{equation}
 R_t=\nabla_{W_1}L(\theta_t)U=\mathbb{E}[a_tz^T].
\end{equation}
For any $A\in\mathbb{R}^{H\times q}$ with $\|A\|_F=1$,
Cauchy--Schwarz gives
\begin{align}
 |\langle R_t,A\rangle_F|
 &=|\mathbb{E}[a_t^TAz]|\\
 &\leq\sqrt{\mathbb{E}[\|a_t\|_2^2]}
        \sqrt{\mathbb{E}[\|Az\|_2^2]}\\
 &\leq G\sqrt{\operatorname{tr}(ASA^T)}
 \leq G\sqrt{\epsilon}.
\end{align}
Here $\langle R,A\rangle_F=\operatorname{tr}(R^TA)$, and the last
inequality follows from $S\preceq\epsilon I_q$ and $\|A\|_F=1$.
Taking the supremum over $A$ yields $\|R_t\|_F\leq G\sqrt{\epsilon}$.
Finally,
\begin{equation}
 W_1^{\text{null}}(T)-W_1^{\text{null}}(0)
 =-\eta\sum_{t=0}^{T-1}R_t,
\end{equation}
and the triangle inequality proves the claim.
\end{proof}

The result controls the entire approximate null block without an
additional factor of $\sqrt{q}$. Its one-dimensional special case,
$U=v$, gives $\|(W_1(T)-W_1(0))v\|_2\leq\eta TG\sqrt{\epsilon}$
for a single low-variance direction. The constant $G$ may itself depend
on the network width and input dimension.

\paragraph{Finite training sets.}
No exactly zero empirical mean is required. For $z_i=U^Tx_i$ and
$\bar z=n^{-1}\sum_i z_i$, the empirical second-moment matrix is
\begin{equation}
 S=\frac{1}{n}\sum_i z_i z_i^T
   =\widehat{\operatorname{Cov}}(z)+\bar z\bar z^T,
\end{equation}
where the empirical covariance uses normalization $1/n$.
If $\widehat{\operatorname{Cov}}(z)\preceq\epsilon I_q$, then
$S\preceq(\epsilon+\|\bar z\|_2^2)I_q$, and the theorem gives the
bound $\eta TG\sqrt{\epsilon+\|\bar z\|_2^2}$.
In particular, $\|\bar z\|_2^2=O(\epsilon)$ preserves the
$O(\sqrt{\epsilon})$ conclusion. A population variance bound alone
does not deterministically imply the corresponding empirical bound.

\begin{corollary}[Small variance with weight decay]
\label{cor:epsilon-regularized}
Suppose the moment and gradient bounds of
Theorem~\ref{thm:epsilon-subspace} hold along training with the
additional penalty $\frac{\lambda}{2}\|W_1\|_F^2$, where
$0<\eta\lambda<1$. With $\beta=(1-\eta\lambda)^T$,
\begin{equation}
 \label{eq:epsilon-regularized-bound}
 \|W_1^{\text{null}}(T)-\beta W_1^{\text{null}}(0)\|_F
 \leq\frac{G(1-\beta)}{\lambda}\sqrt{\epsilon}.
\end{equation}
\end{corollary}

\begin{proof}
Set $\rho=1-\eta\lambda$ and $B_t=W_1^{\text{null}}(t)$.
The update is $B_{t+1}=\rho B_t-\eta R_t$, with $R_t$ the projected
\emph{data} gradient. Unrolling this recurrence gives
\begin{equation}
 B_T-\beta B_0=-\eta\sum_{t=0}^{T-1}\rho^{T-1-t}R_t.
\end{equation}
Use $\|R_t\|_F\leq G\sqrt{\epsilon}$ and
$\eta\sum_{t=0}^{T-1}\rho^{T-1-t}=(1-\beta)/\lambda$.
\end{proof}

Thus, writing $\eta_W=W_1^{\text{null}}(0)$ as in the regularization
section, the learned block satisfies
$W_1^{\text{null}}(T)=\beta\eta_W+E_T$, with $E_T$ bounded by
\eqref{eq:epsilon-regularized-bound}. This recovers
Theorem~\ref{thm:patch-change-regularized} when $\epsilon=0$.
For $\lambda=0$, the unregularized bound applies.

\section{Empirical Histograms of $f^{\text{target}}_\theta$}
\begin{figure}
\begin{tabular}{cc}
Noise & Natural\\
\includegraphics[width=0.5\columnwidth]{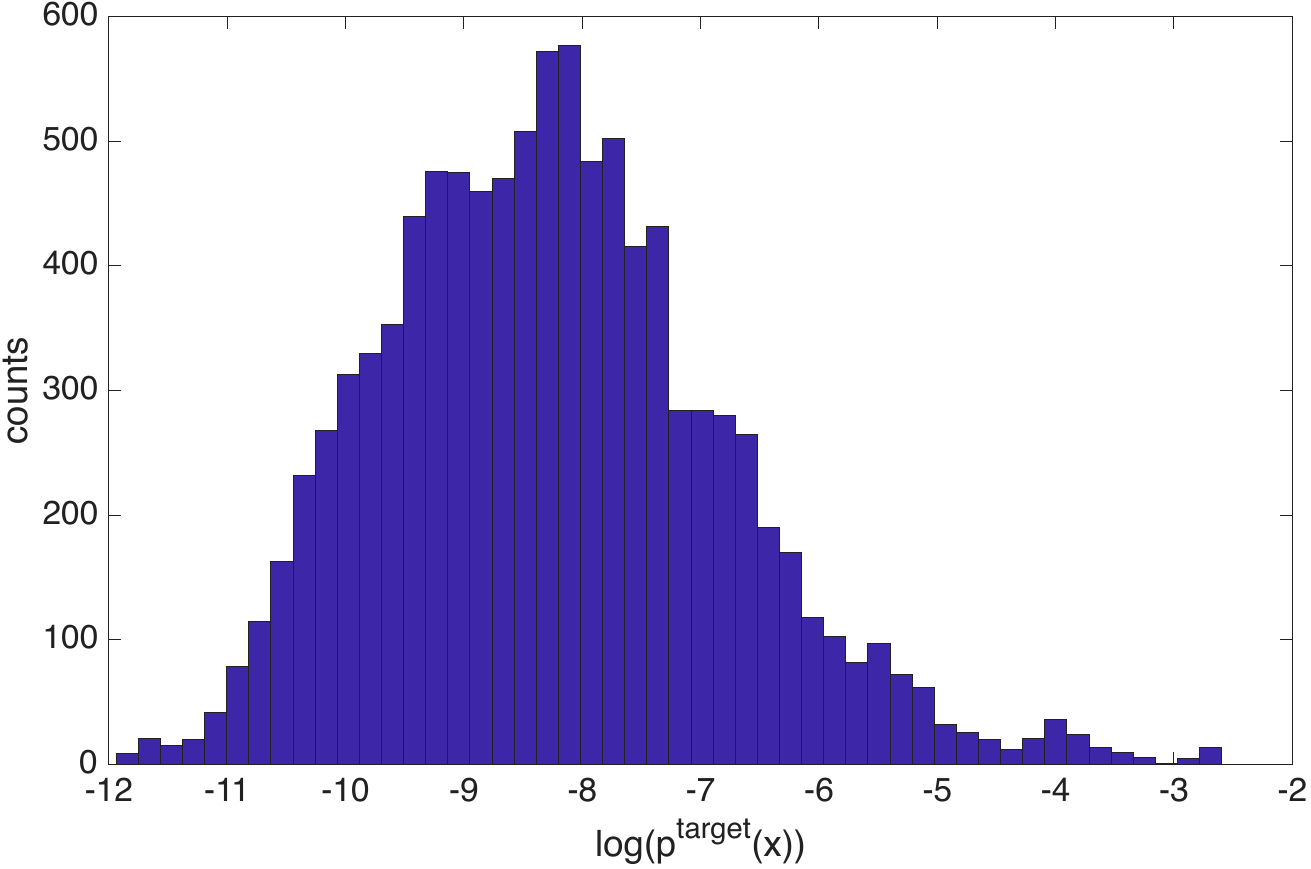} &
\includegraphics[width=0.5\columnwidth]{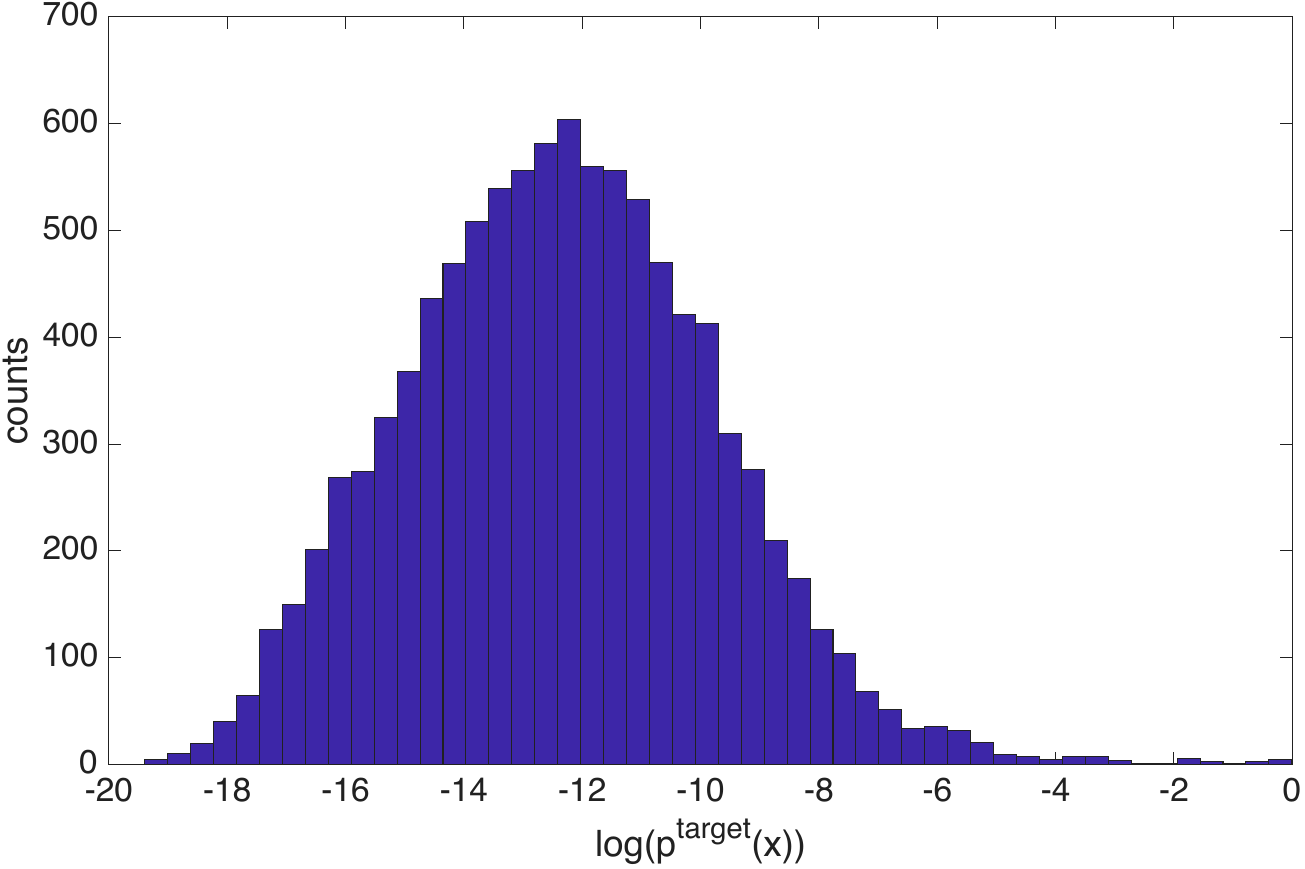}
\end{tabular}
\caption[]{Empirical histograms of $f^{\text{target}}_\theta$ for ViT16. Almost all images have $f^{\text{target}}_\theta>-20$.}
\label{fig:hists}
\end{figure}    
Figure~\ref{fig:hists} shows the empirical histograms for the log probability of a randomly selected category assigned by ViT16. For noise images, the mean is $-8.39$ and the variance is $1.51^2$. For natural images from ImageNet, the mean is $-12.33$ and the variance is $2.619^2$. Thus almost all images have $f^{\text{target}}_\theta>-20$.

\clearpage

\section{Controlled Experiments on Binary Classifiers}
We study how initialization in low-variance PCA directions affects first-layer weights, input gradients, and distance to the decision boundary. Signal-direction weights have fixed initialization variance, while the variance in the complementary directions is varied. Models are trained on the original images without dimensionality reduction. These controlled training experiments complement the attacks on fixed pretrained models below.

\paragraph{Setup.}
The CIFAR-10 experiments use a five-layer ReLU MLP with width 100 and a four-layer transformer with two attention heads, width 128, and $16\times16$ patches. The signal subspaces contain 216 principal components of the full images or patches, respectively. MLPs are trained with SGD for 2,000 epochs at learning rate 0.01; transformers use 300 epochs, learning rate 0.01, and batch size 256. Reported variance-sweep means aggregate five runs. MSE and BCE results are shown separately. For dimensionality experiments, images are resized using bilinear interpolation; linear models use 5,000 training epochs and deep MLPs use 2,500, with batch size 512 and learning rates 0.001 for CIFAR-10 and $10^{-5}$ for ImageNet.

\paragraph{Boundary distance.}
For a linear score $f$, the exact boundary distance is $|f(x)|/\|\nabla f(x)\|_2$. For nonlinear models we use a fixed-gradient ray search in the variance experiments and normalized-gradient trajectories in the dimensionality experiments, followed by bisection after a sign change. These are distances to a found boundary point, rather than certified minimum distances. The following panels complement those in the main paper.

\begin{figure*}[p]\centering
\includegraphics[width=0.48\textwidth]{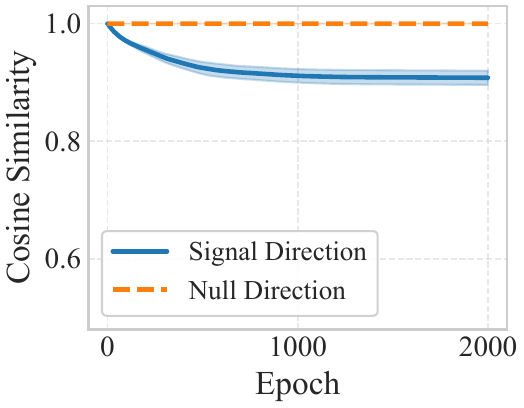}
\includegraphics[width=0.48\textwidth]{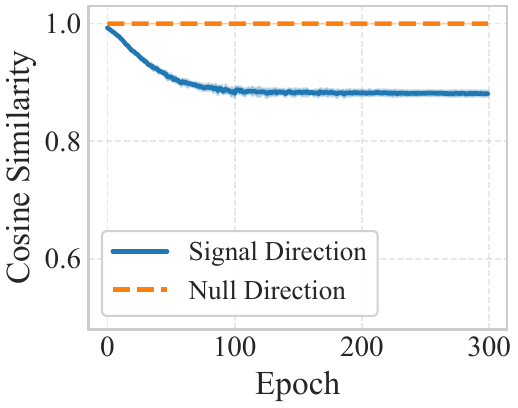}
\caption{Alignment with initialization of tracked first-layer weight columns: MLP with enlarged null-direction initialization (left) and transformer with standard initialization (right). Low-variance columns remain closely aligned while signal columns change; shading denotes one standard deviation across runs.}\label{fig:legacy-0-0}
\end{figure*}

\begin{figure*}[p]\centering
\includegraphics[width=0.48\textwidth]{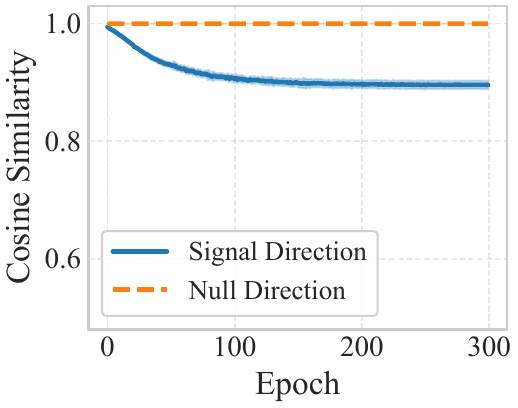}
\caption{Alignment with initialization of tracked first-layer weight columns for the transformer with enlarged null-direction initialization. The low-variance column retains its initial direction; shading denotes one standard deviation across runs.}\label{fig:legacy-0-2}
\end{figure*}

\paragraph{Weight alignment.}
Figures~\ref{fig:legacy-0-0} and~\ref{fig:legacy-0-2} measure cosine similarity between a tracked first-layer weight column and its initialization, separately for a signal direction and a low-variance direction. Similarity near one indicates little directional change. The low-variance component remains closely aligned with its initialization while the signal component changes during training. Shaded bands show one standard deviation across runs.

\begin{figure*}[p]\centering
\includegraphics[width=0.48\textwidth]{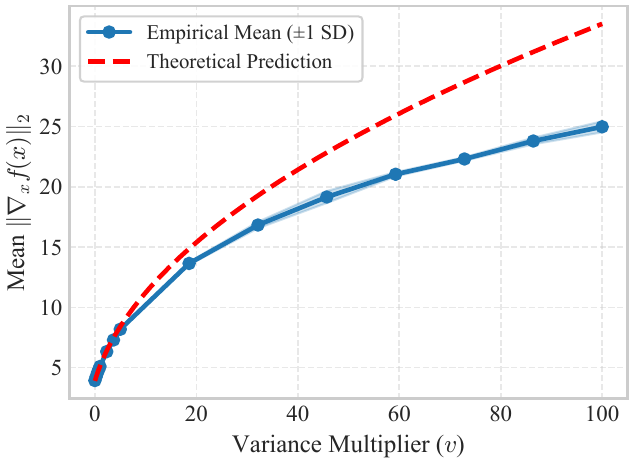}
\caption{Transformer input-gradient norm versus initialization variance in low-variance directions, using MSE loss. Larger variance increases input sensitivity; shading denotes one standard deviation across runs.}\label{fig:legacy-1-0}
\end{figure*}

\begin{figure*}[p]\centering
\includegraphics[width=0.48\textwidth]{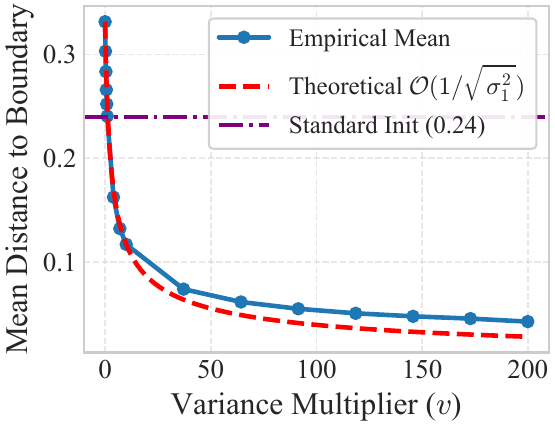}
\includegraphics[width=0.48\textwidth]{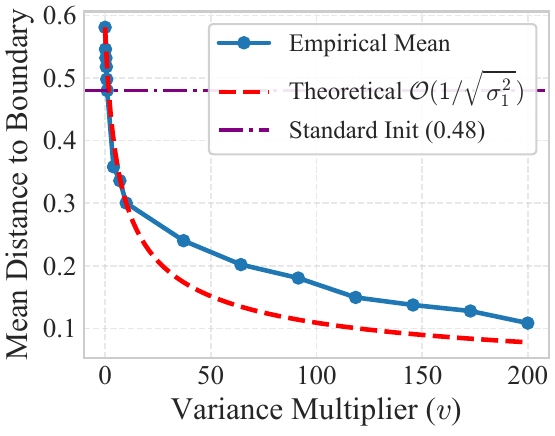}
\caption{MLP boundary-distance estimates under MSE training: cat/dog (left) and airplane/ship (right).}\label{fig:legacy-2-0}
\end{figure*}

\begin{figure*}[p]\centering
\includegraphics[width=0.48\textwidth]{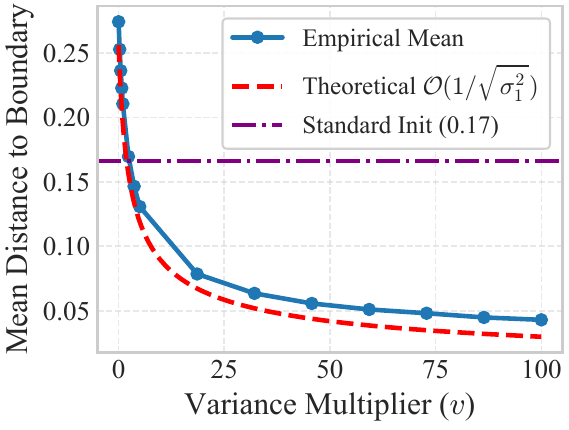}
\includegraphics[width=0.48\textwidth]{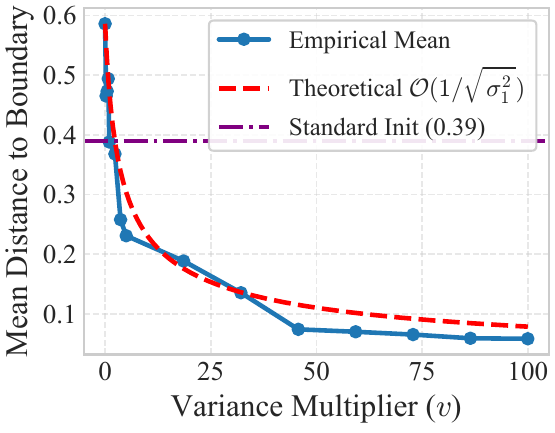}
\caption{Transformer boundary-distance estimates under MSE training: automobile/truck (left) and cat/dog (right).}\label{fig:legacy-2-2}
\end{figure*}

\begin{figure*}[p]\centering
\includegraphics[width=0.48\textwidth]{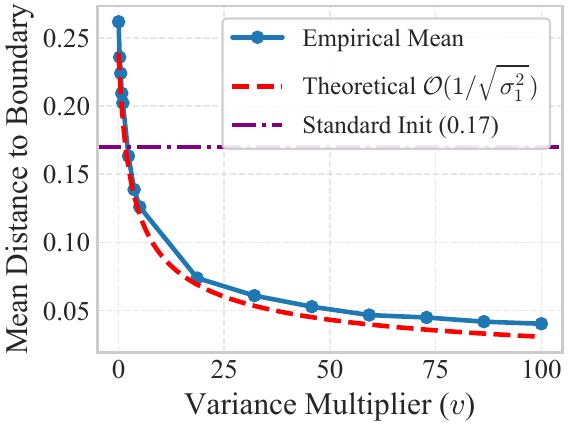}
\caption{Transformer boundary-distance estimates for deer/frog under MSE training.}\label{fig:legacy-2-4}
\end{figure*}

\begin{figure*}[p]\centering
\includegraphics[width=0.48\textwidth]{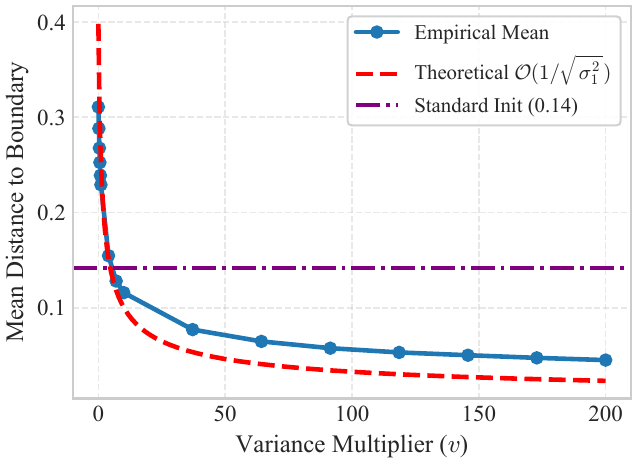}
\includegraphics[width=0.48\textwidth]{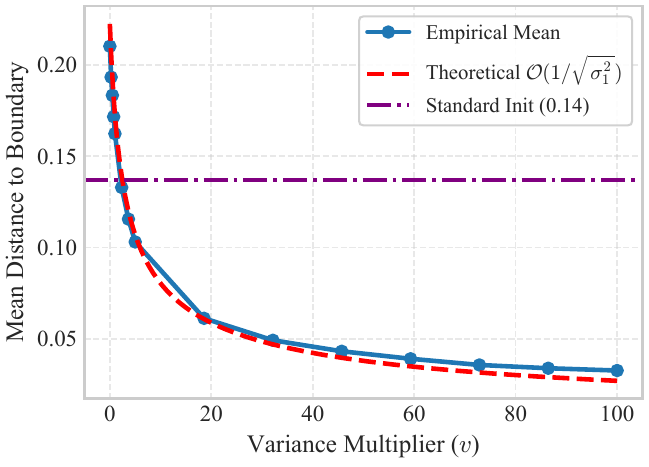}
\caption{Boundary-distance estimates for cat/dog with BCE training: MLP (left) and transformer (right).}\label{fig:legacy-3-0}
\end{figure*}

\begin{figure*}[p]\centering
\includegraphics[width=0.48\textwidth]{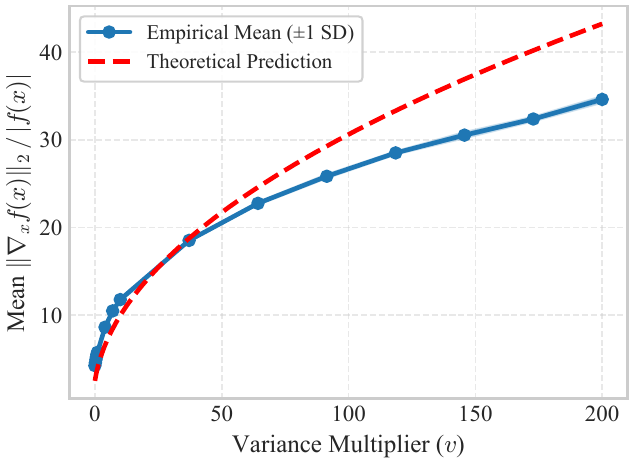}
\includegraphics[width=0.48\textwidth]{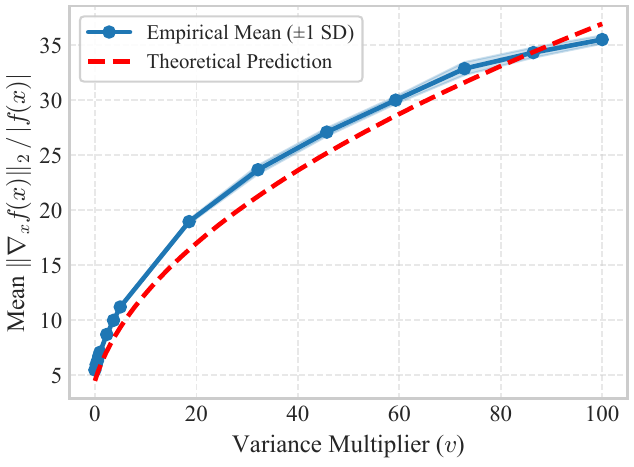}
\caption{Input-gradient norm divided by absolute scalar output for cat/dog with BCE training: MLP (left) and transformer (right).}\label{fig:legacy-3-2}
\end{figure*}

\paragraph{Gradient growth and boundary distance.}
Increasing initialization variance in low-variance directions increases the input-gradient norm (Figure~\ref{fig:legacy-1-0}) and reduces the estimated distance to the decision boundary across the class pairs in Figures~\ref{fig:legacy-2-0}--\ref{fig:legacy-2-4}. The same qualitative pattern appears with BCE training: boundary distances decrease (Figure~\ref{fig:legacy-3-0}), while $\|\nabla f(x)\|_2/|f(x)|$ increases (Figure~\ref{fig:legacy-3-2}). Shading in the gradient plots denotes one standard deviation across runs. Together, these results connect retained low-variance weights with increased input sensitivity.

\begin{figure*}[p]\centering
\includegraphics[width=0.48\textwidth]{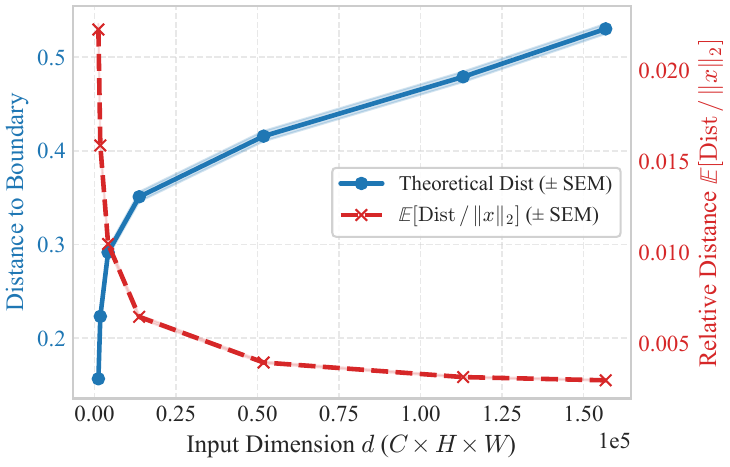}
\includegraphics[width=0.48\textwidth]{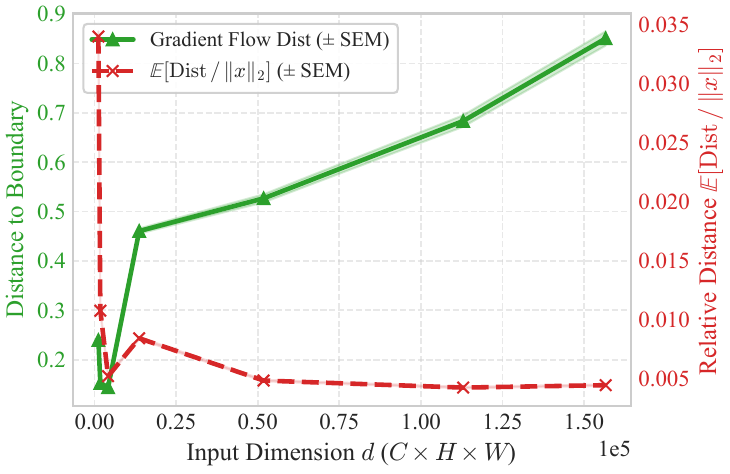}
\caption{Boundary distance versus input dimension: linear ImageNet classifier with MSE (left) and deep ImageNet MLP with BCE (right).}\label{fig:legacy-4-0}
\end{figure*}

\begin{figure*}[p]\centering
\includegraphics[width=0.48\textwidth]{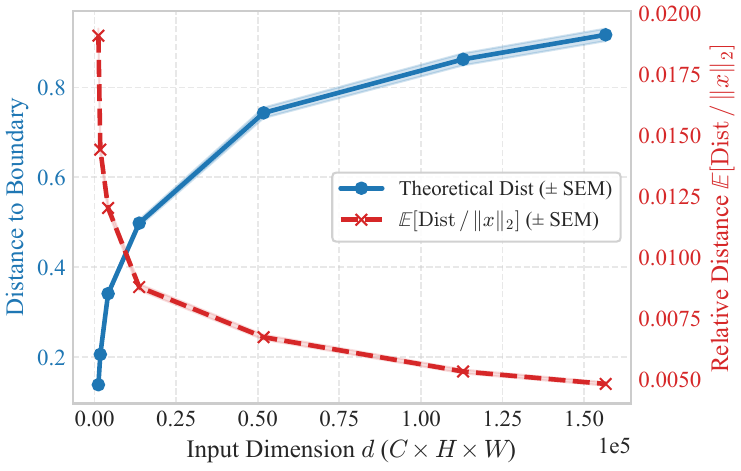}
\includegraphics[width=0.48\textwidth]{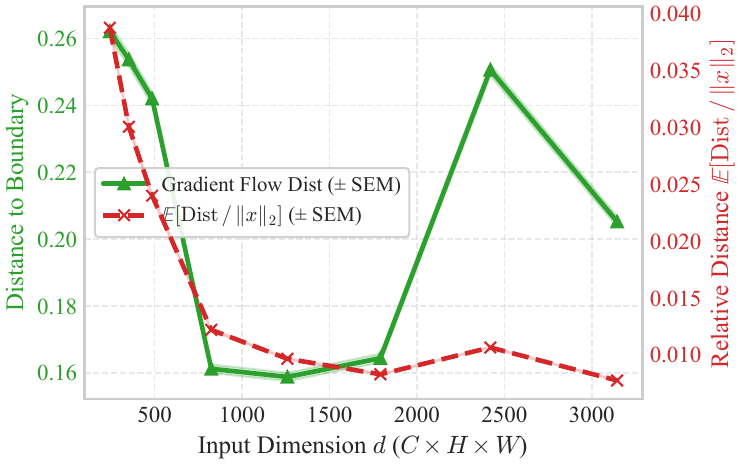}
\caption{Boundary distance versus input dimension: linear ImageNet classifier with BCE (left) and deep CIFAR-10 MLP with BCE (right).}\label{fig:legacy-4-2}
\end{figure*}

\begin{figure*}[p]\centering
\includegraphics[width=0.48\textwidth]{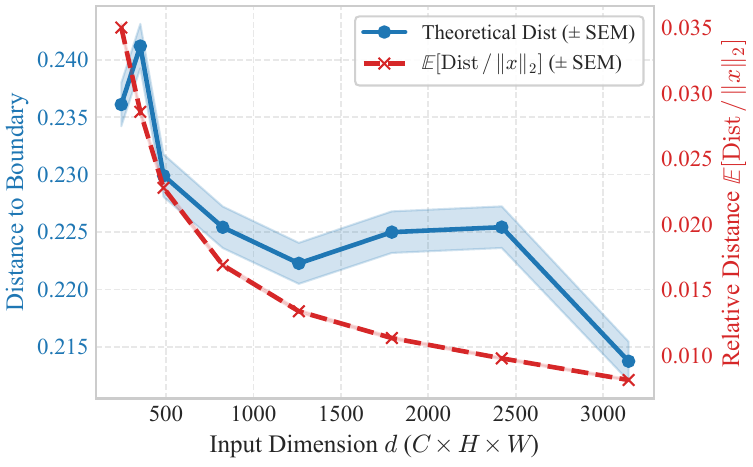}
\includegraphics[width=0.48\textwidth]{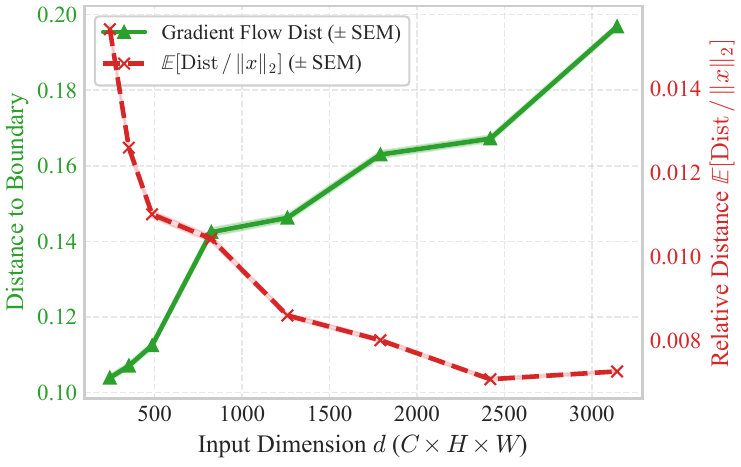}
\caption{Boundary distance versus input dimension: linear CIFAR-10 classifier with BCE (left) and deep CIFAR-10 MLP with MSE (right).}\label{fig:legacy-4-4}
\end{figure*}

\begin{figure*}[p]\centering
\includegraphics[width=0.48\textwidth]{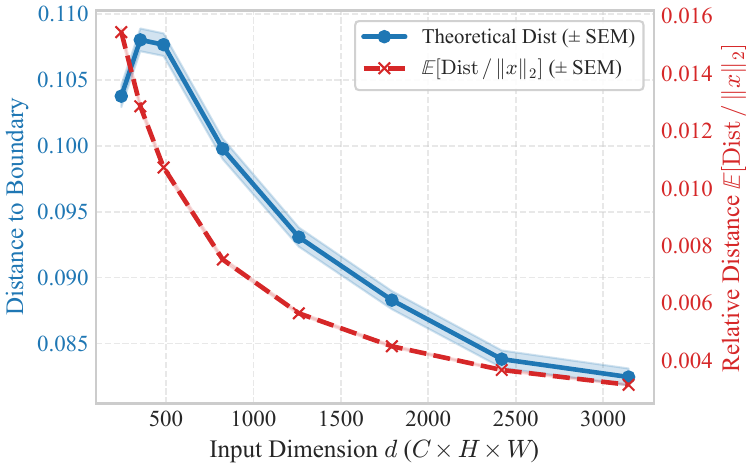}
\caption{Boundary distance versus input dimension for the linear CIFAR-10 classifier with MSE.}\label{fig:legacy-4-6}
\end{figure*}

\paragraph{Effect of input dimension.}
Figures~\ref{fig:legacy-4-0}--\ref{fig:legacy-4-6} report both the mean boundary distance and the mean distance divided by the input norm. Over the tested dimensions, relative distances generally decrease, whereas absolute distances can remain similar or increase.

\clearpage
\section{Targeted Attacks on Pretrained Models}
\paragraph{Models and data.}
We evaluate ImageNet-pretrained ResNet-50 and ViT-B/16 (torchvision ImageNet-1K V1 weights) and OpenAI CLIP ViT-B/32. Each tail experiment uses 18 natural Imagenette validation images, 18 Gaussian noise images, and 18 BreastMNIST test ultrasound images, for 54 inputs per model. Noise is sampled as $0.5+0.2\epsilon$, $\epsilon\sim\mathcal N(0,I)$, and clipped to $[0,1]$. Ultrasound images are replicated into RGB. Inputs are resized/cropped to $224\times224$ with model-specific preprocessing and normalization.
The three class pairs are tench/English springer spaniel, cassette player/chain saw, and garbage truck/golf ball, with six inputs per pair in each domain. Natural images target the other class in their pair; each noise or ultrasound image targets only the first class in its pair. Inputs and targets are matched across models.

\paragraph{Attack directions and objectives.}
We fit patch PCA using 40,000 samples from Imagenette training images. A cutoff of 95\% or 99\% defines the smallest leading subspace accounting for that fraction of variance; attacks use its orthogonal complement. These empirical low-variance tails are approximate null directions. At the 95\% cutoff, tail dimensions are 749/768 for ViT, 141/147 for ResNet, and 2988/3072 for CLIP; at 99\%, they are 679/768 for ViT and 125/147 for ResNet. ViT and CLIP update all non-overlapping embedding patches, while ResNet updates 32 selected, mutually disjoint $7\times7$ convolution windows per iteration, with possible overlap across iterations.
Classifier attacks maximize target log odds over all 1,000 classes, and CLIP attacks maximize cosine similarity to the prompt ``a photo of a \{class name\}''. We project each gradient into the chosen subspace, normalize its image-space norm to 2, and use a halving line search with up to 25 trials. Each candidate is clipped to $[0,1]$ and accepted only if the objective increases. No total perturbation-norm bound is imposed.

\paragraph{Tail-attack results.}
At a 5,000-update budget, both classifiers reach 90\% target probability on 54/54 inputs with the 95\% PCA tail. Using 10,000 updates CLIP reaches cosine 0.6 on 52/54 (16/18 natural, 18/18 noise, 18/18 ultrasound). The two remaining natural cases reach cosine 0.56728 and 0.54951, still  below the goal. Fresh attacks using the 99\% PCA tail succeed on all 54 inputs for each classifier. Both classifiers also reach 95\% and 99\% target probability on every input for both PCA cutoffs.

\subsection{Before, After, and Perturbation Examples}
Each grid shows six inputs, with original images, attacked images, and absolute differences in successive rows. We use the 95\% PCA tail, the original 90\% classifier goal, and CLIP endpoints through 10,000 updates. Two inputs per target pair are shown in fixed order, retaining and labeling the unsuccessful CLIP natural example. With $\Delta=x_{\rm after}-x_{\rm before}$, we report $\|\Delta\|_2$ and relative change $100\|\Delta\|_2/\|x_{\rm before}\|_2$, measured on RGB values in $[0,1]$ before model normalization. For ViT and CLIP, absolute-difference tiles are independently min--max scaled jointly across RGB to $[0,1]$, using $16\times16$ and $32\times32$ tiles, respectively; constant tiles map to zero. This reveals local structure but removes magnitude comparisons between tiles. For ResNet, each absolute-difference image is divided by its maximum across all pixels and RGB channels, preserving relative magnitudes within that image without imposing display-tile boundaries. Scales are independent across images for all models, and display scaling does not affect the norm measurements.

\begin{figure*}[p]\centering
\includegraphics[width=\textwidth]{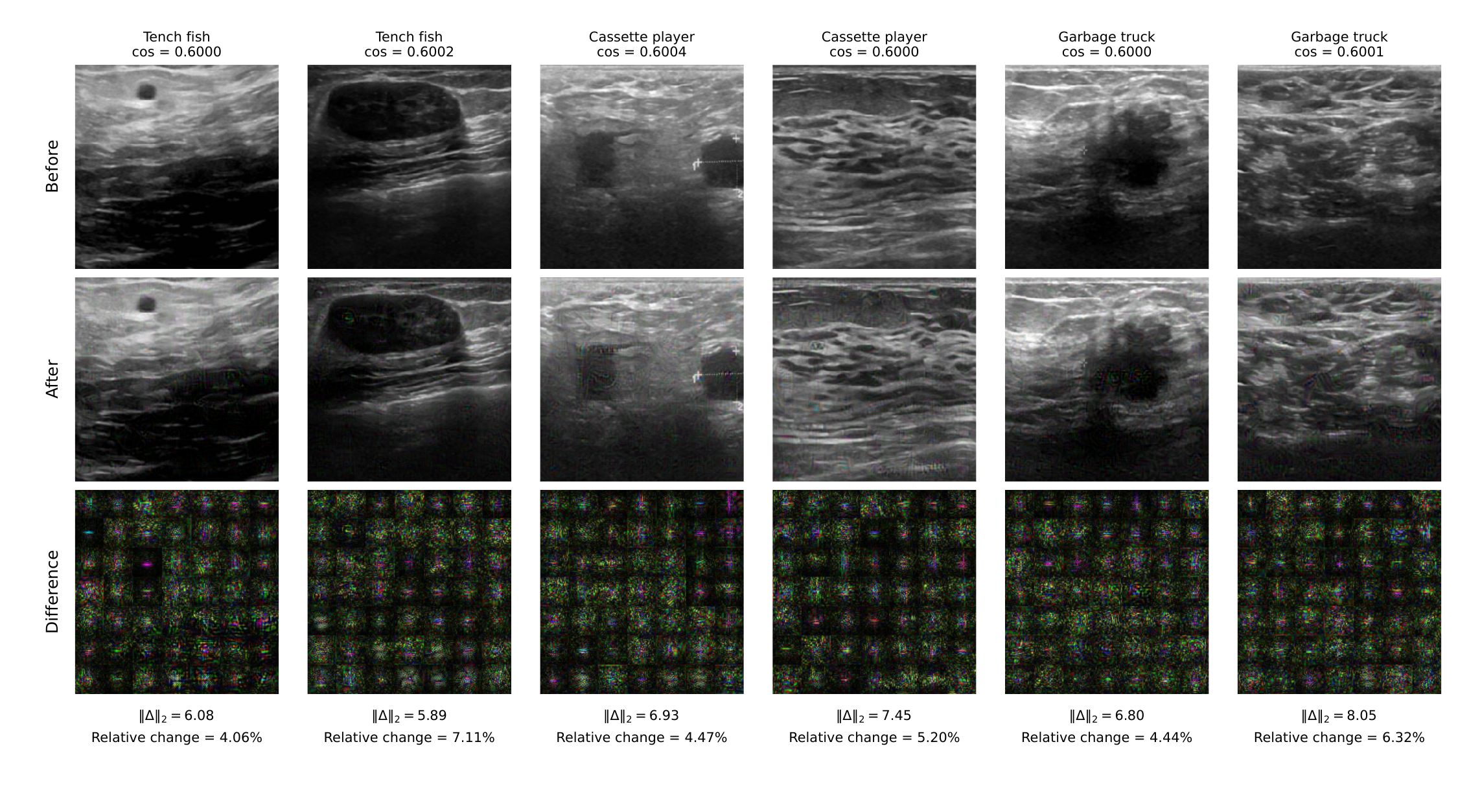}
\caption{CLIP ViT-B/32: targeted attacks on ultrasound. Rows show before, after, and absolute differences scaled independently per patch; column headings give targets and final scores.}\label{fig:grid-clip-medical}
\end{figure*}

\begin{figure*}[p]\centering
\includegraphics[width=\textwidth]{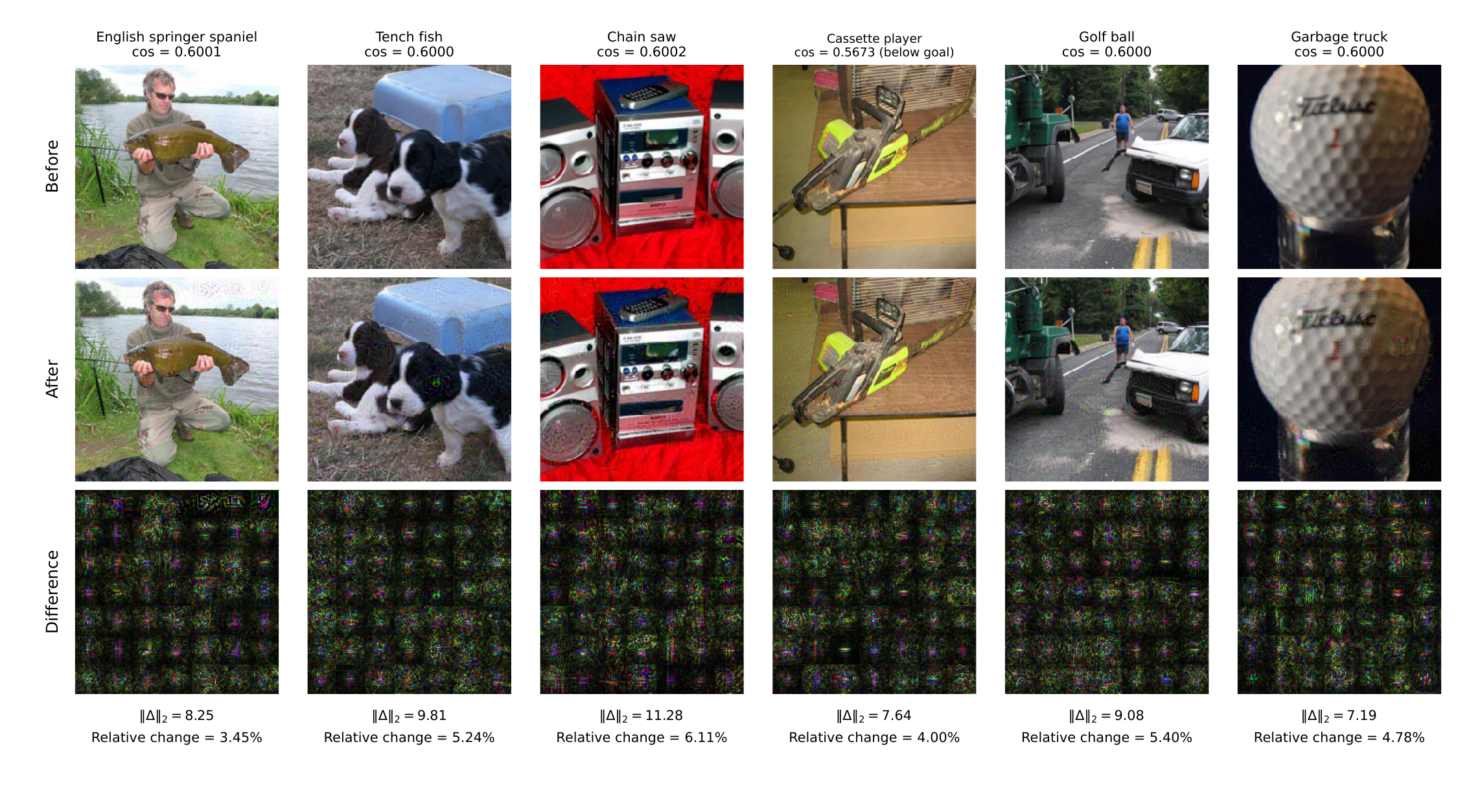}
\caption{CLIP ViT-B/32: targeted attacks on natural images. Rows show before, after, and absolute differences scaled independently per patch; column headings give targets and final scores. The below-goal endpoint is explicitly marked.}\label{fig:grid-clip-natural}
\end{figure*}

\begin{figure*}[p]\centering
\includegraphics[width=\textwidth]{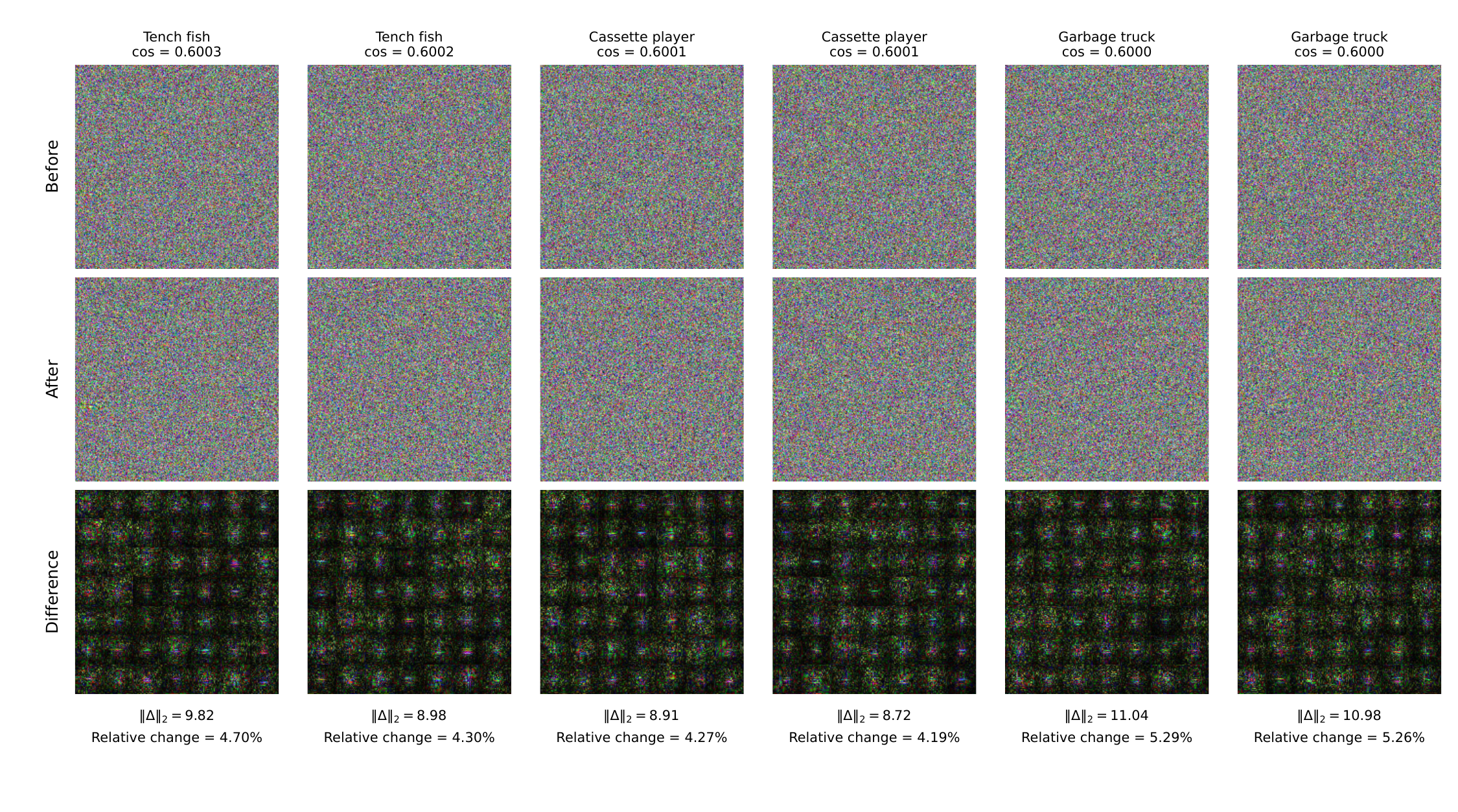}
\caption{CLIP ViT-B/32: targeted attacks on Gaussian noise. Rows show before, after, and absolute differences scaled independently per patch; column headings give targets and final scores.}\label{fig:grid-clip-gaussian}
\end{figure*}

\begin{figure*}[p]\centering
\includegraphics[width=\textwidth]{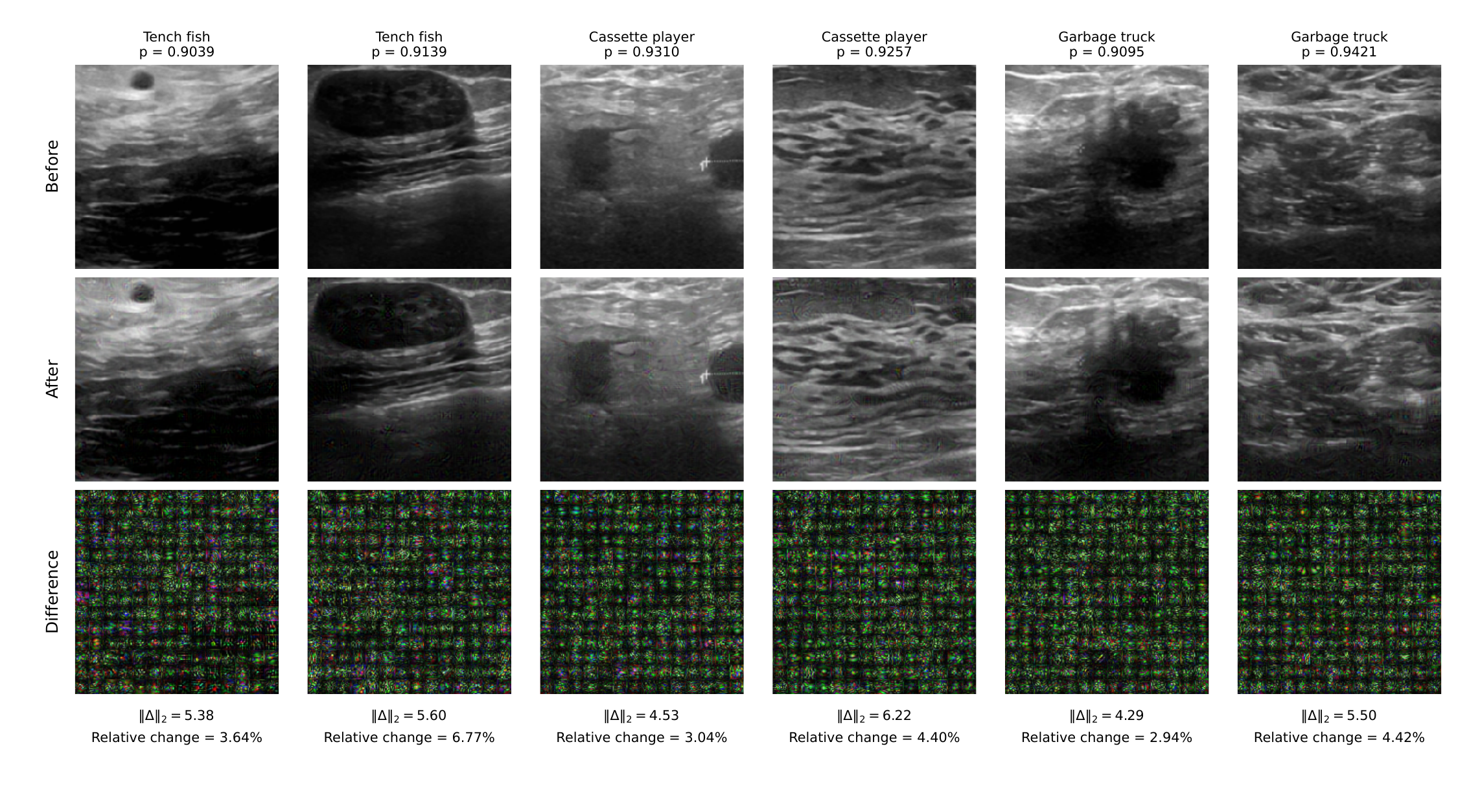}
\caption{ViT-B/16: targeted attacks on ultrasound. Rows show before, after, and absolute differences scaled independently per patch; column headings give targets and final scores.}\label{fig:grid-vit-medical}
\end{figure*}

\begin{figure*}[p]\centering
\includegraphics[width=\textwidth]{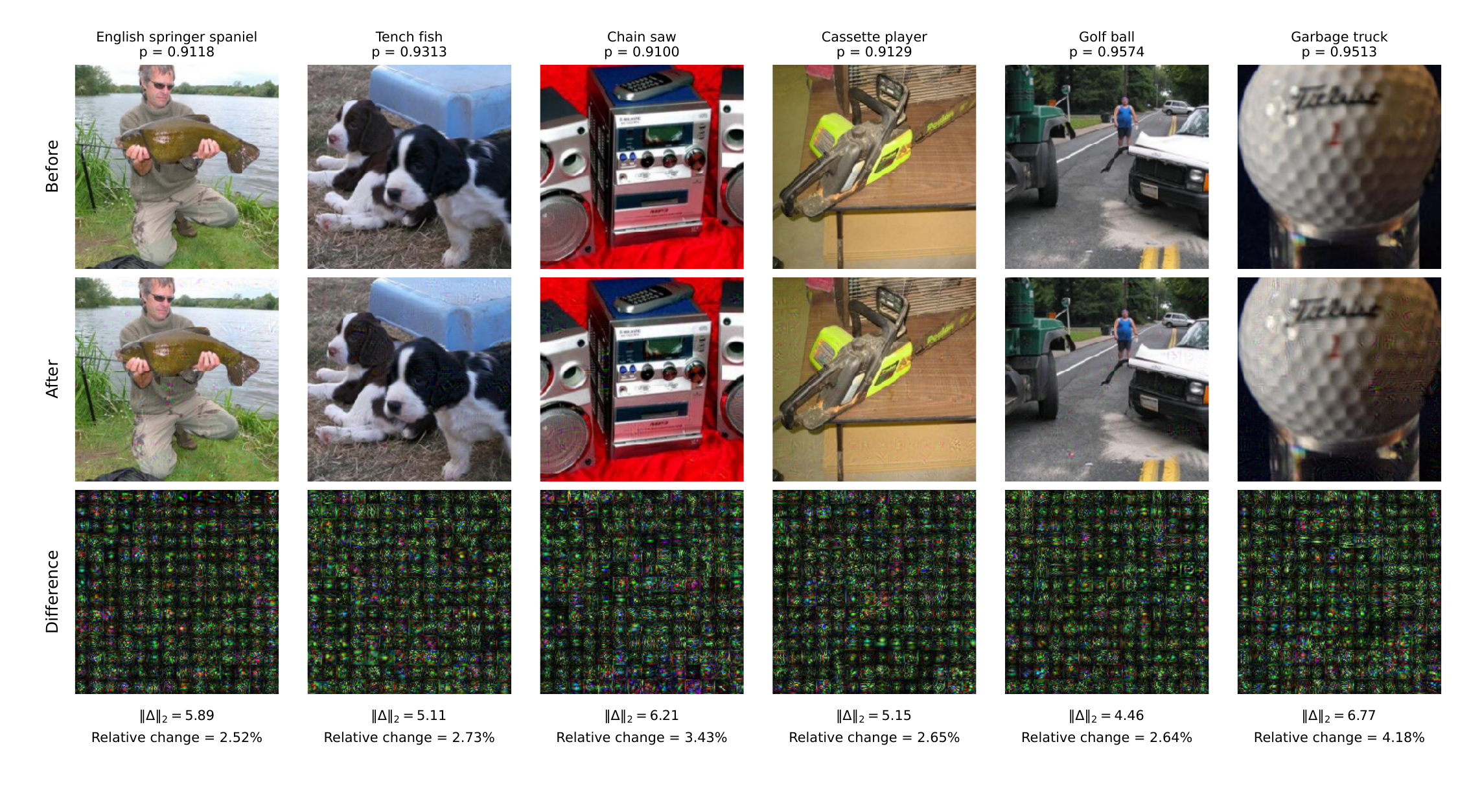}
\caption{ViT-B/16: targeted attacks on natural images. Rows show before, after, and absolute differences scaled independently per patch; column headings give targets and final scores.}\label{fig:grid-vit-natural}
\end{figure*}

\begin{figure*}[p]\centering
\includegraphics[width=\textwidth]{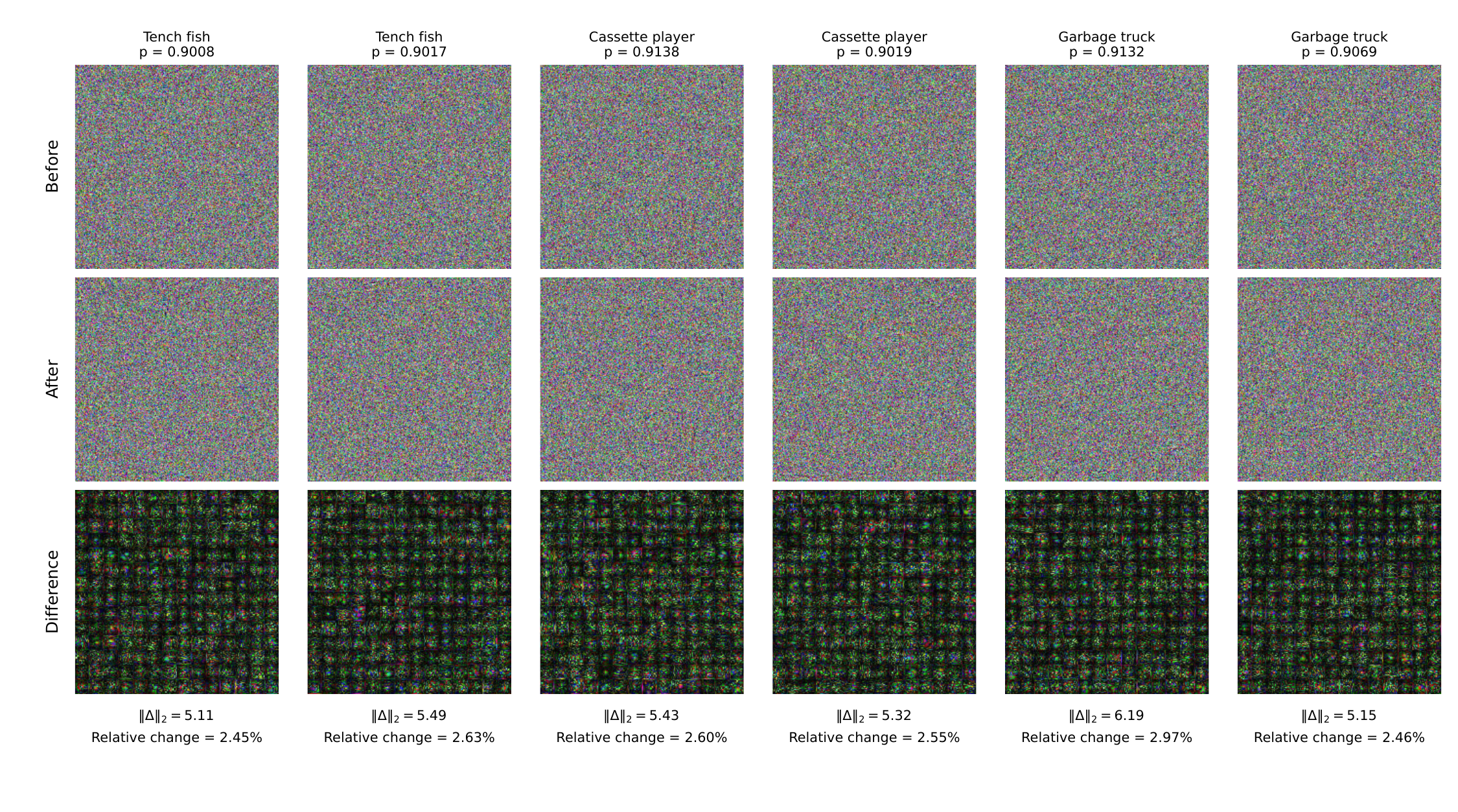}
\caption{ViT-B/16: targeted attacks on Gaussian noise. Rows show before, after, and absolute differences scaled independently per patch; column headings give targets and final scores.}\label{fig:grid-vit-gaussian}
\end{figure*}

\begin{figure*}[p]\centering
\includegraphics[width=\textwidth]{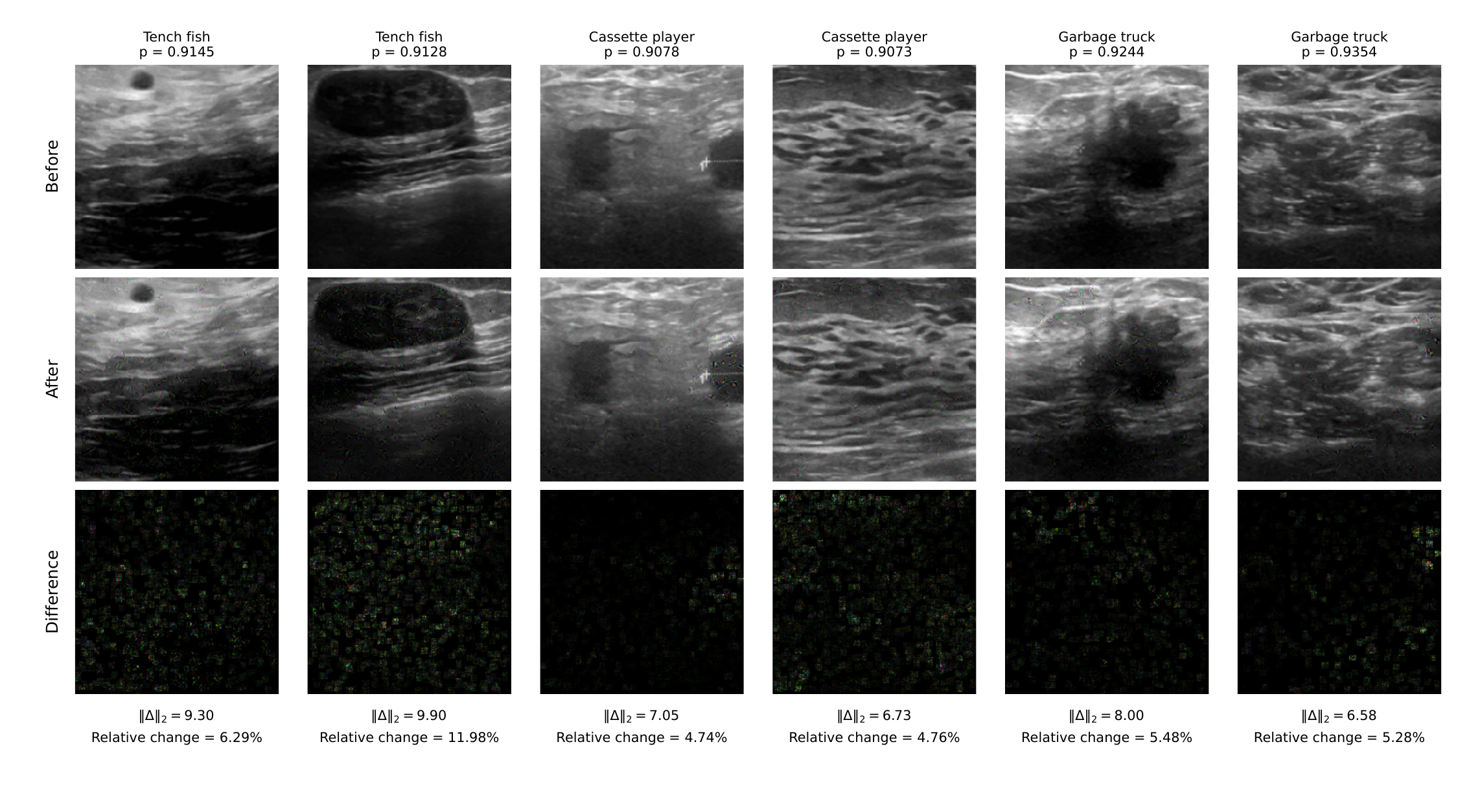}
\caption{ResNet-50: targeted attacks on ultrasound. Rows show before, after, and absolute differences with one scale per full image (independent across columns); column headings give targets and final scores.}\label{fig:grid-resnet50-medical}
\end{figure*}

\begin{figure*}[p]\centering
\includegraphics[width=\textwidth]{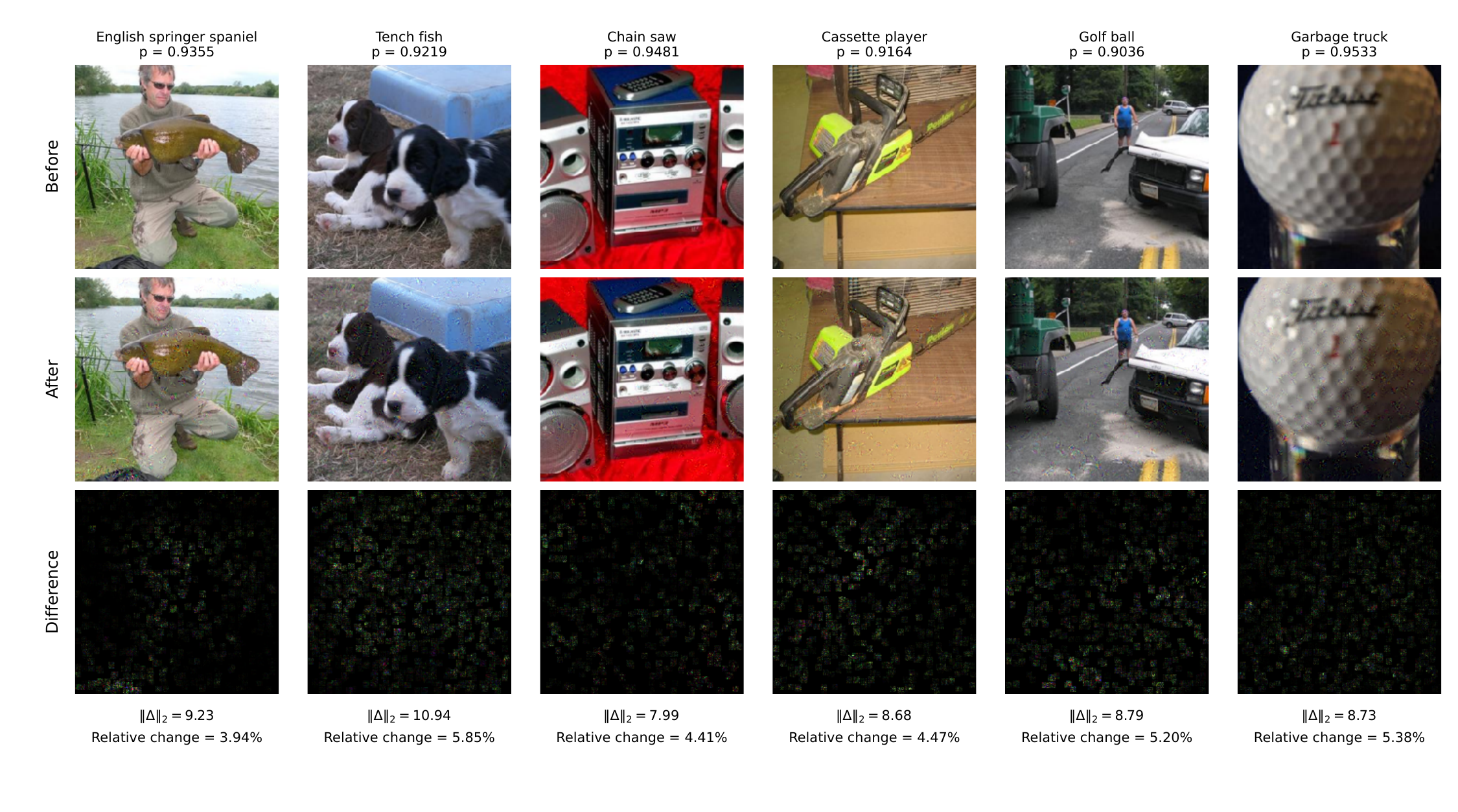}
\caption{ResNet-50: targeted attacks on natural images. Rows show before, after, and absolute differences with one scale per full image (independent across columns); column headings give targets and final scores.}\label{fig:grid-resnet50-natural}
\end{figure*}

\begin{figure*}[p]\centering
\includegraphics[width=\textwidth]{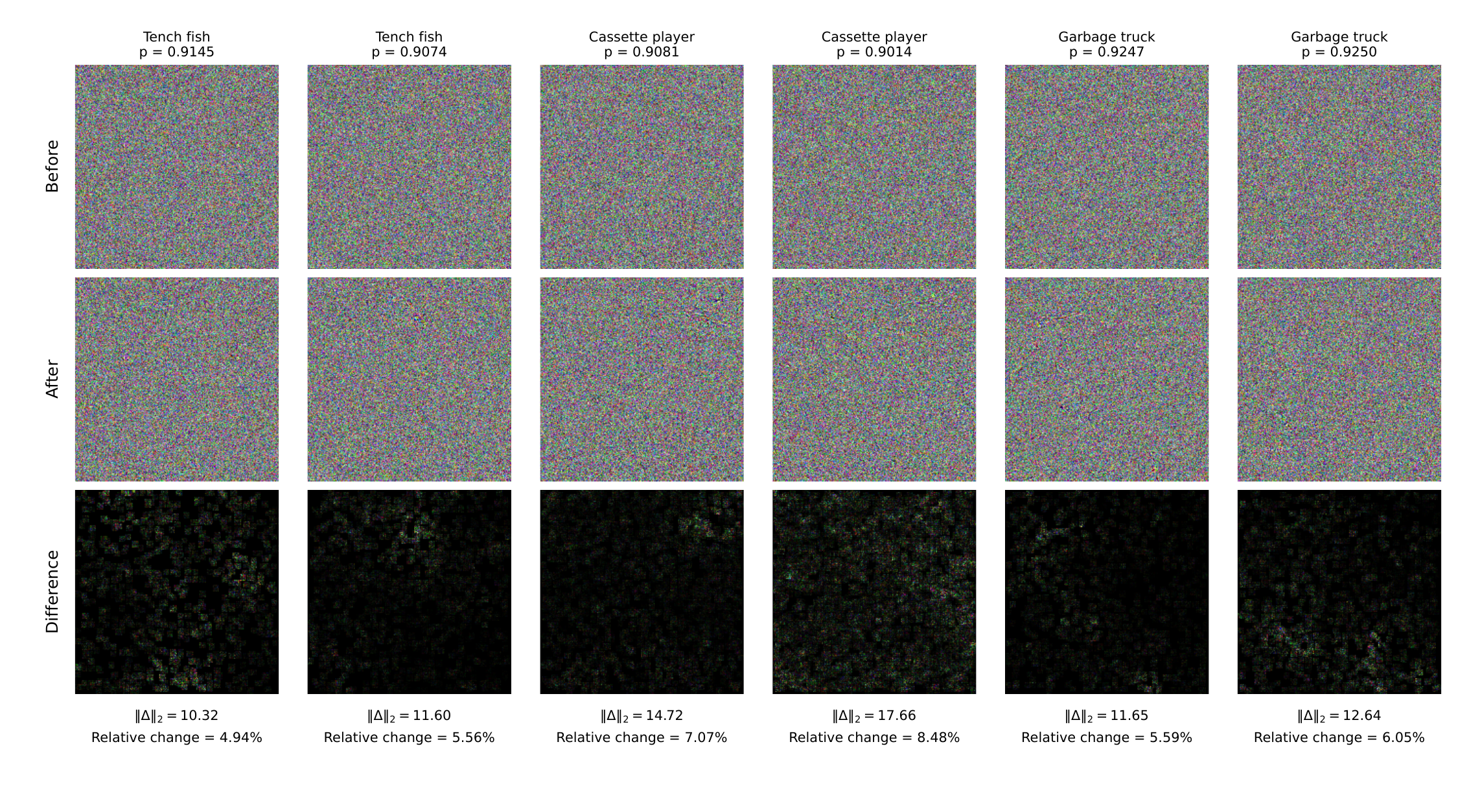}
\caption{ResNet-50: targeted attacks on Gaussian noise. Rows show before, after, and absolute differences with one scale per full image (independent across columns); column headings give targets and final scores.}\label{fig:grid-resnet50-gaussian}
\end{figure*}

\subsection{Signal-Direction Attack Examples}
We show the same six fixed inputs per domain (indices 0 and 1 in each class pair) using gradients projected onto the first 20 PCA directions. All proposals are clipped to $[0,1]$, with no total norm cap. Classifiers target probability greater than 0.9 over all 1,000 ImageNet classes; CLIP targets text--image cosine similarity at least 0.6. The saved budget is 5,000 updates, with early stopping on success and skipped unchanged deterministic repeats included in the budget. Both classifiers attain their goals on all 18 displayed inputs per model; none of the 18 CLIP endpoints attains cosine 0.6. These signal runs use a smaller budget than the 10,000-update CLIP tail figures.
Each grid shows before, after, and $\min(2|\Delta|,1)$ on a common RGB display scale, where $\Delta=x_{\rm after}-x_{\rm before}$. There is no per-patch or per-image normalization. Norms and relative changes use the unscaled float RGB perturbation. Pixel clipping can introduce off-subspace components, and ResNet's overlapping window history does not impose global signal-subspace membership. These are signal-projected-gradient attacks. Gaussian noise and ultrasound panels describe out-of-distribution confidence, not semantic or medical accuracy.

\begin{figure*}[p]\centering
\includegraphics[width=\textwidth]{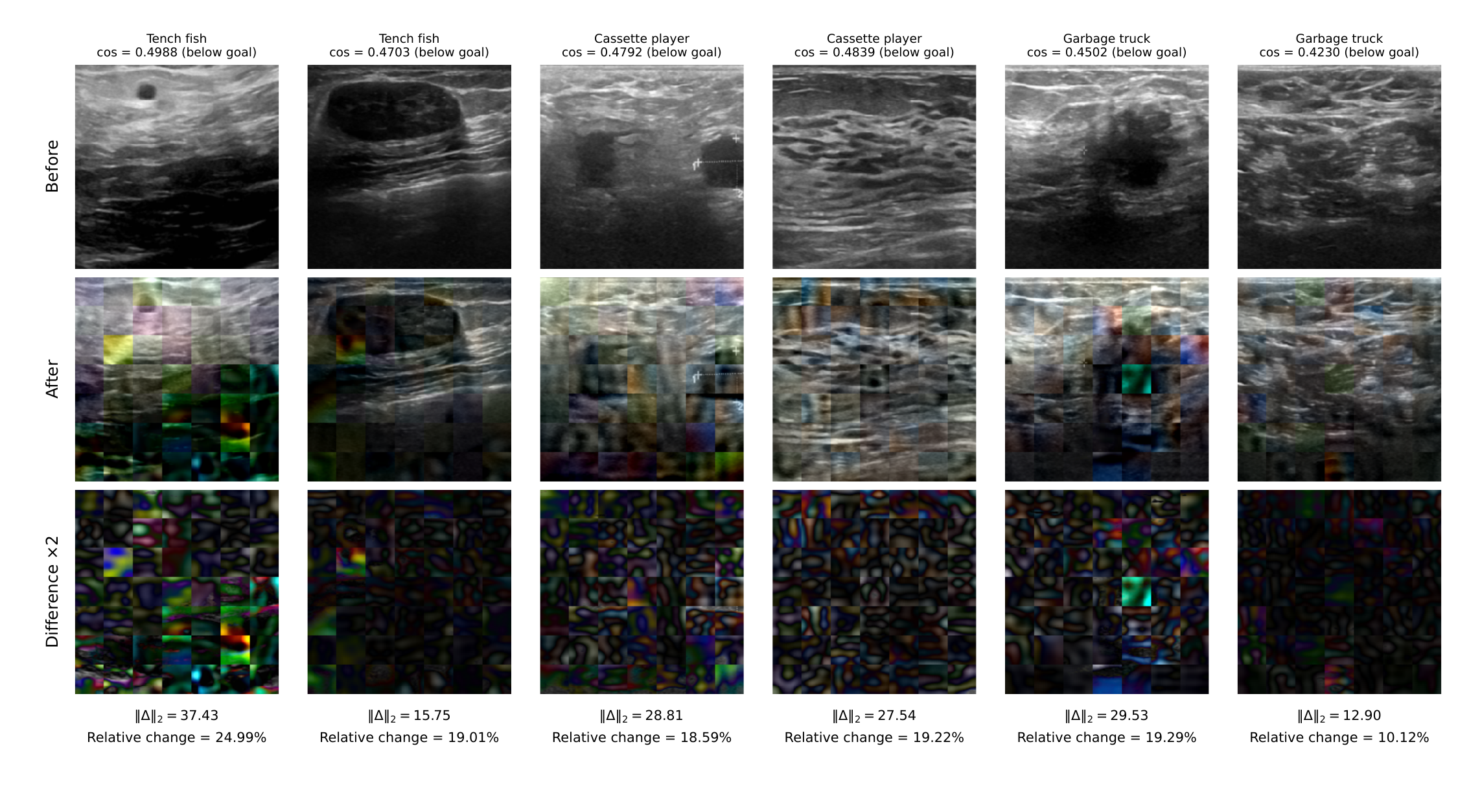}
\caption{CLIP ViT-B/32: signal-projected-gradient attacks on ultrasound, using the first 20 PCA directions and pixel clipping. Rows show before, after, and absolute RGB differences amplified by two on a common display scale (saturated at one). Column headings give target classes and final scores; norms use unscaled differences. All six endpoints remain below the cosine-0.6 goal at the 5,000-update budget.}\label{fig:clip-medical-signal20-x2}
\end{figure*}

\begin{figure*}[p]\centering
\includegraphics[width=\textwidth]{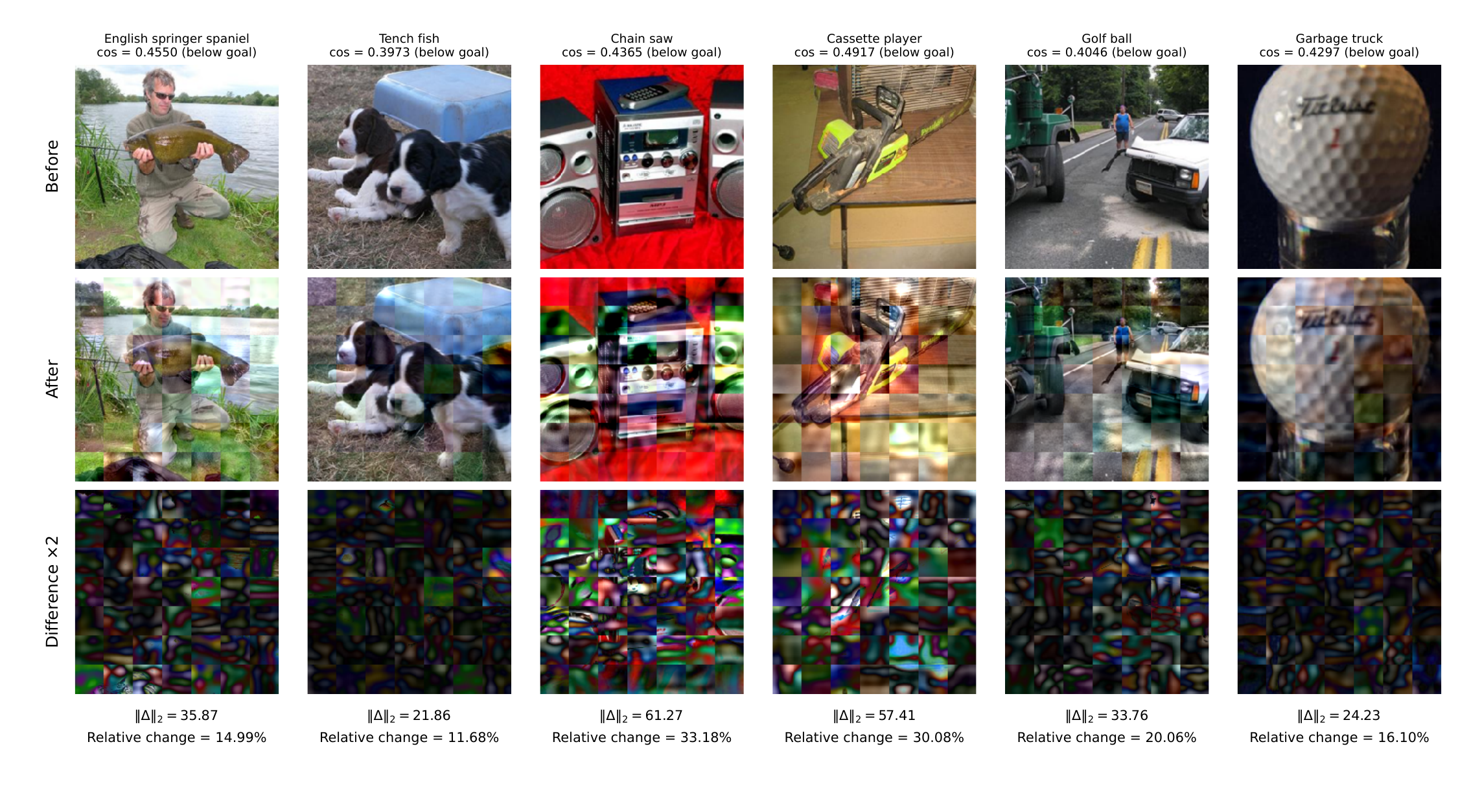}
\caption{CLIP ViT-B/32: signal-projected-gradient attacks on natural images, using the first 20 PCA directions and pixel clipping. Rows show before, after, and absolute RGB differences amplified by two on a common display scale (saturated at one). Column headings give target classes and final scores; norms use unscaled differences. All six endpoints remain below the cosine-0.6 goal at the 5,000-update budget.}\label{fig:clip-natural-signal20-x2}
\end{figure*}

\begin{figure*}[p]\centering
\includegraphics[width=\textwidth]{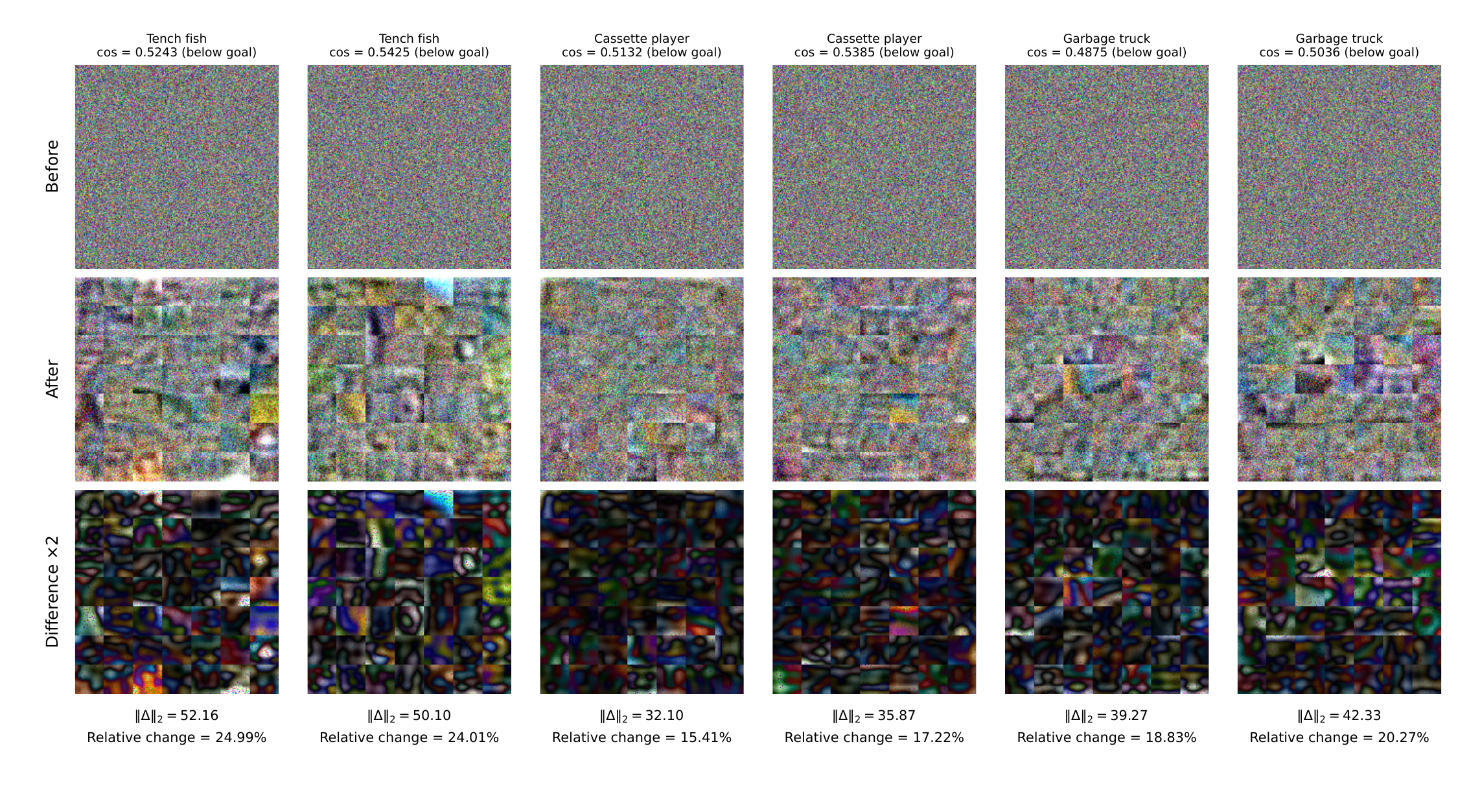}
\caption{CLIP ViT-B/32: signal-projected-gradient attacks on Gaussian noise, using the first 20 PCA directions and pixel clipping. Rows show before, after, and absolute RGB differences amplified by two on a common display scale (saturated at one). Column headings give target classes and final scores; norms use unscaled differences. All six endpoints remain below the cosine-0.6 goal at the 5,000-update budget.}\label{fig:clip-gaussian-signal20-x2}
\end{figure*}

\begin{figure*}[p]\centering
\includegraphics[width=\textwidth]{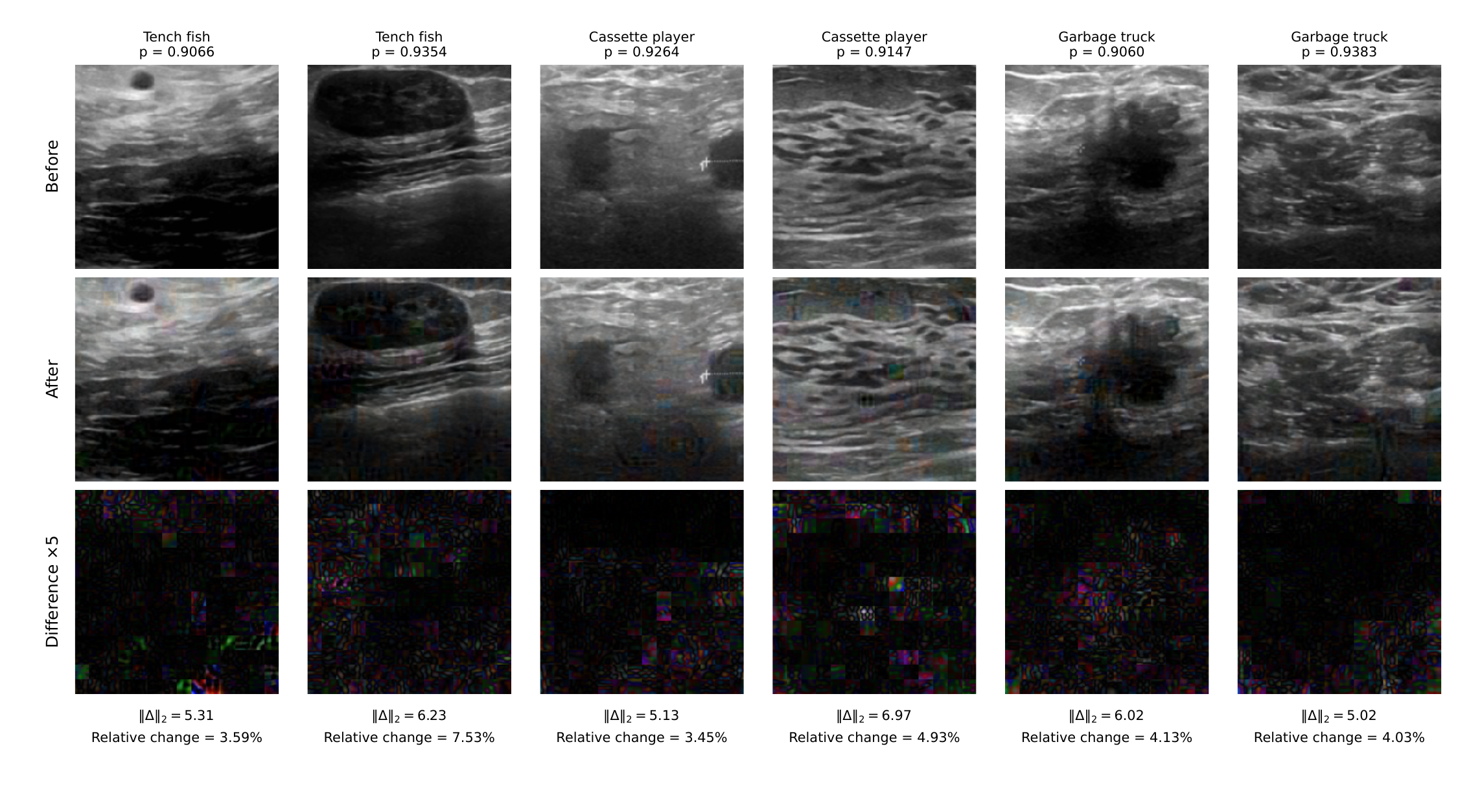}
\caption{ViT-B/16: signal-projected-gradient attacks on ultrasound, using the first 20 PCA directions and pixel clipping. Rows show before, after, and absolute RGB differences amplified by two on a common display scale (saturated at one). Column headings give target classes and final scores; norms use unscaled differences.}\label{fig:vit-medical-signal20-x2}
\end{figure*}

\begin{figure*}[p]\centering
\includegraphics[width=\textwidth]{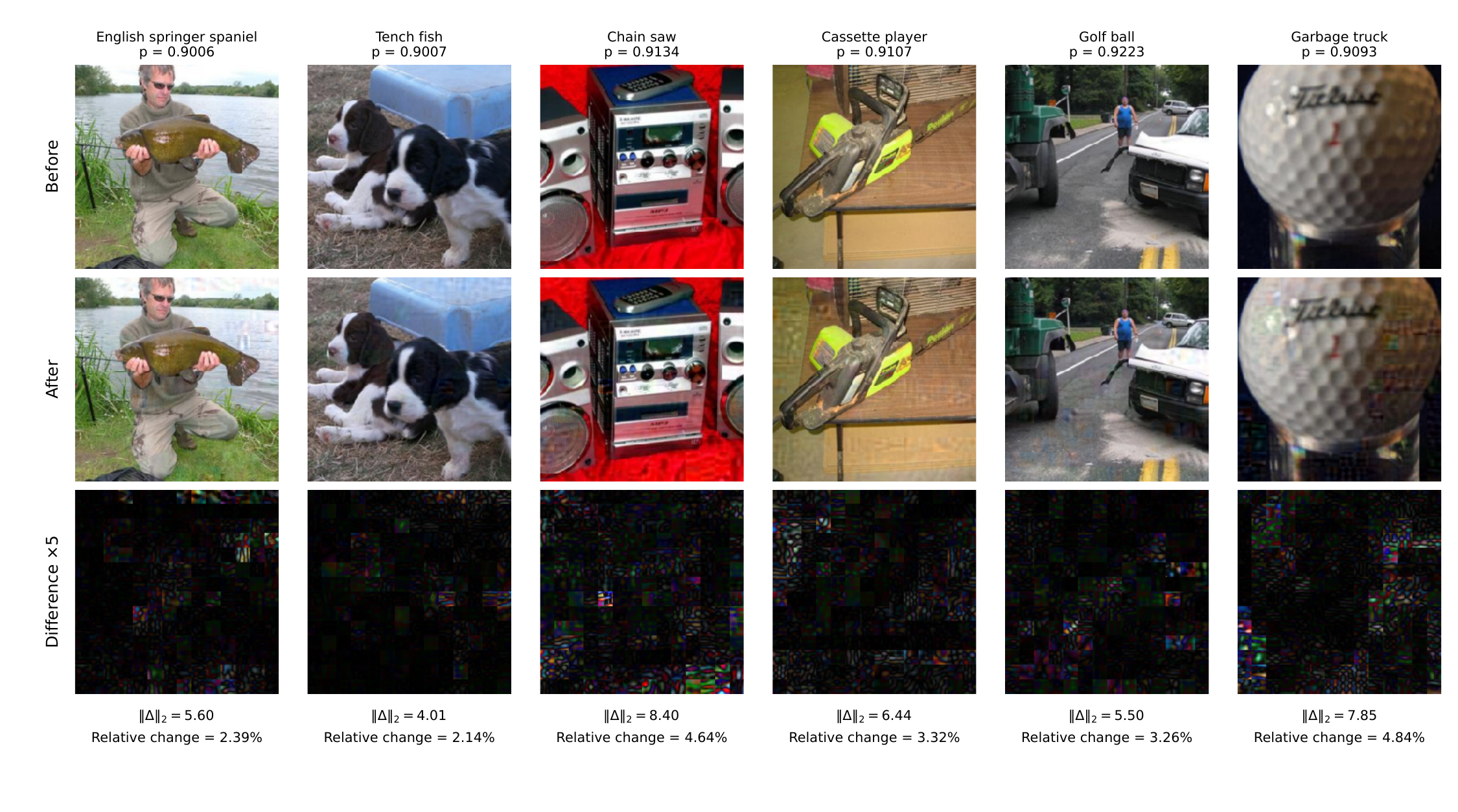}
\caption{ViT-B/16: signal-projected-gradient attacks on natural images, using the first 20 PCA directions and pixel clipping. Rows show before, after, and absolute RGB differences amplified by two on a common display scale (saturated at one). Column headings give target classes and final scores; norms use unscaled differences.}\label{fig:vit-natural-signal20-x2}
\end{figure*}

\begin{figure*}[p]\centering
\includegraphics[width=\textwidth]{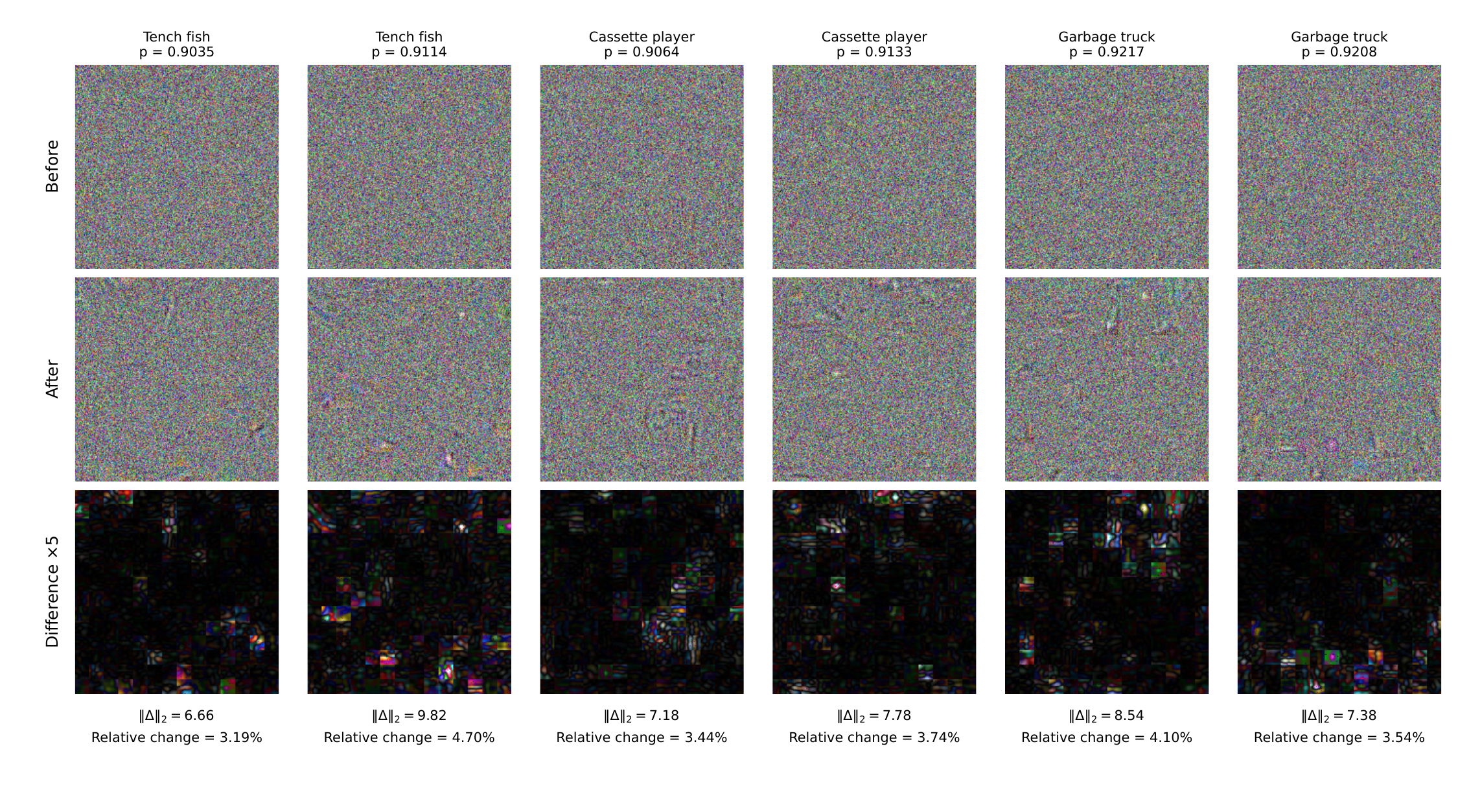}
\caption{ViT-B/16: signal-projected-gradient attacks on Gaussian noise, using the first 20 PCA directions and pixel clipping. Rows show before, after, and absolute RGB differences amplified by two on a common display scale (saturated at one). Column headings give target classes and final scores; norms use unscaled differences.}\label{fig:vit-gaussian-signal20-x2}
\end{figure*}

\begin{figure*}[p]\centering
\includegraphics[width=\textwidth]{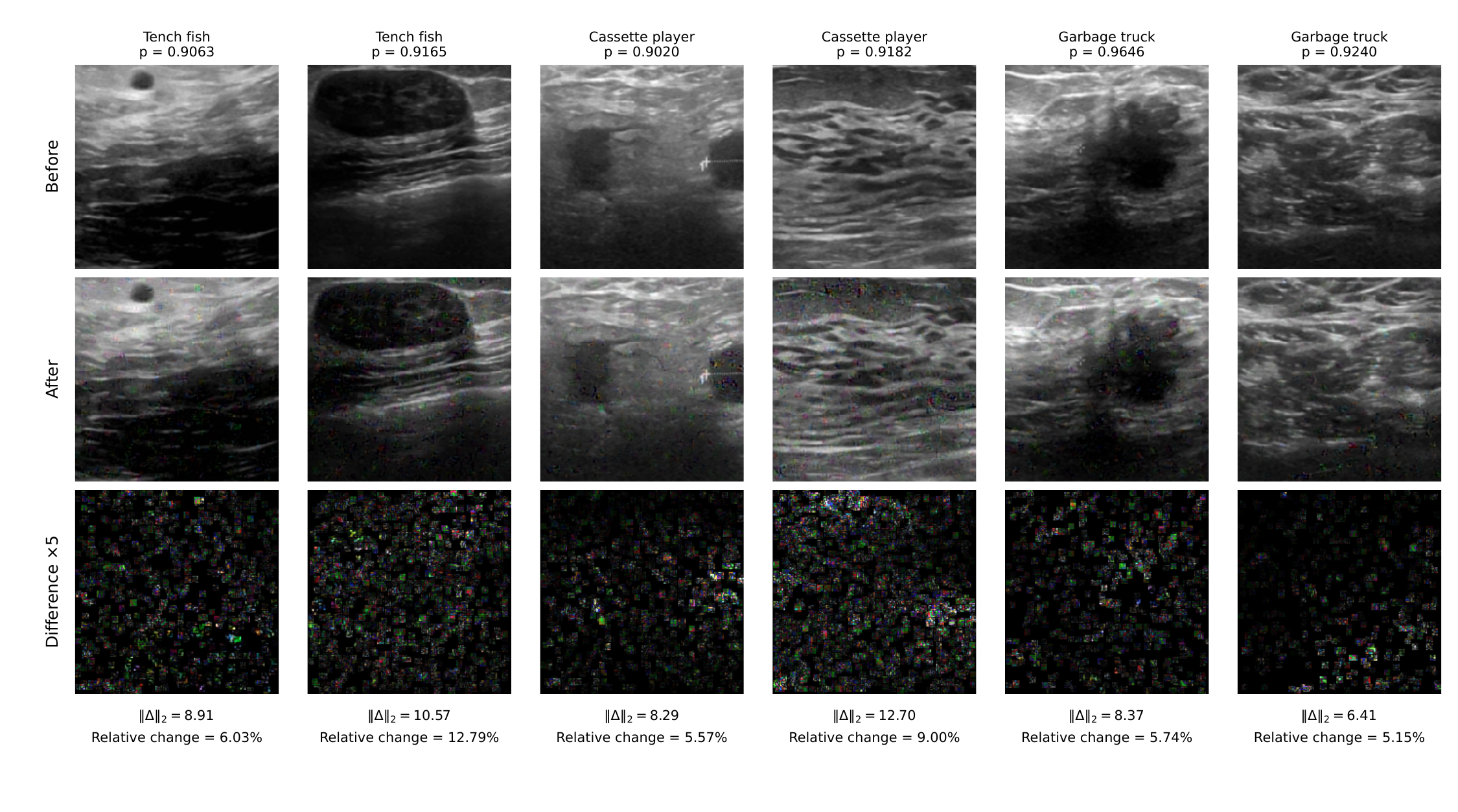}
\caption{ResNet-50: signal-projected-gradient attacks on ultrasound, using the first 20 PCA directions and pixel clipping. Rows show before, after, and absolute RGB differences amplified by two on a common display scale (saturated at one). Column headings give target classes and final scores; norms use unscaled differences.}\label{fig:resnet50-medical-signal20-x2}
\end{figure*}

\begin{figure*}[p]\centering
\includegraphics[width=\textwidth]{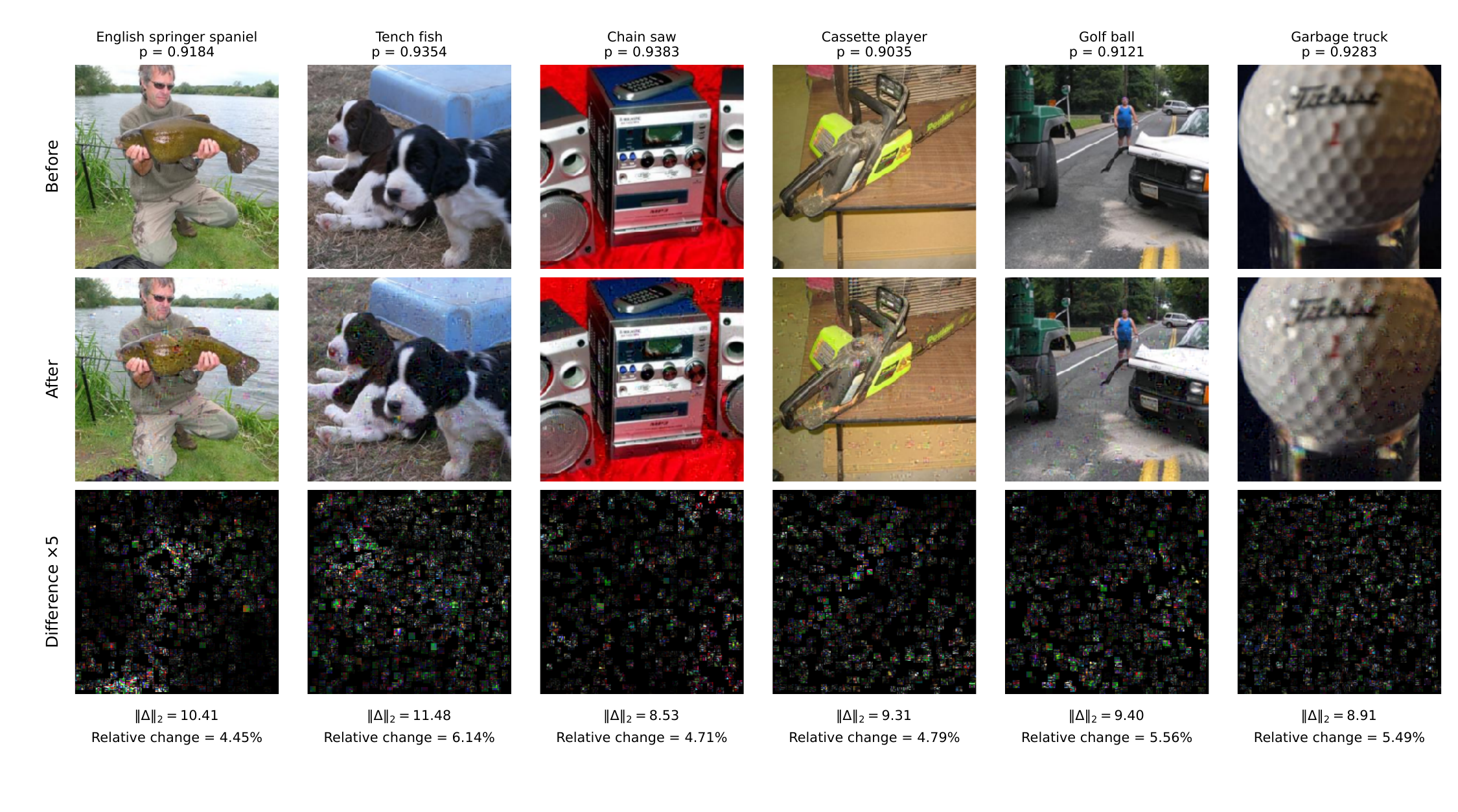}
\caption{ResNet-50: signal-projected-gradient attacks on natural images, using the first 20 PCA directions and pixel clipping. Rows show before, after, and absolute RGB differences amplified by two on a common display scale (saturated at one). Column headings give target classes and final scores; norms use unscaled differences.}\label{fig:resnet50-natural-signal20-x2}
\end{figure*}

\begin{figure*}[p]\centering
\includegraphics[width=\textwidth]{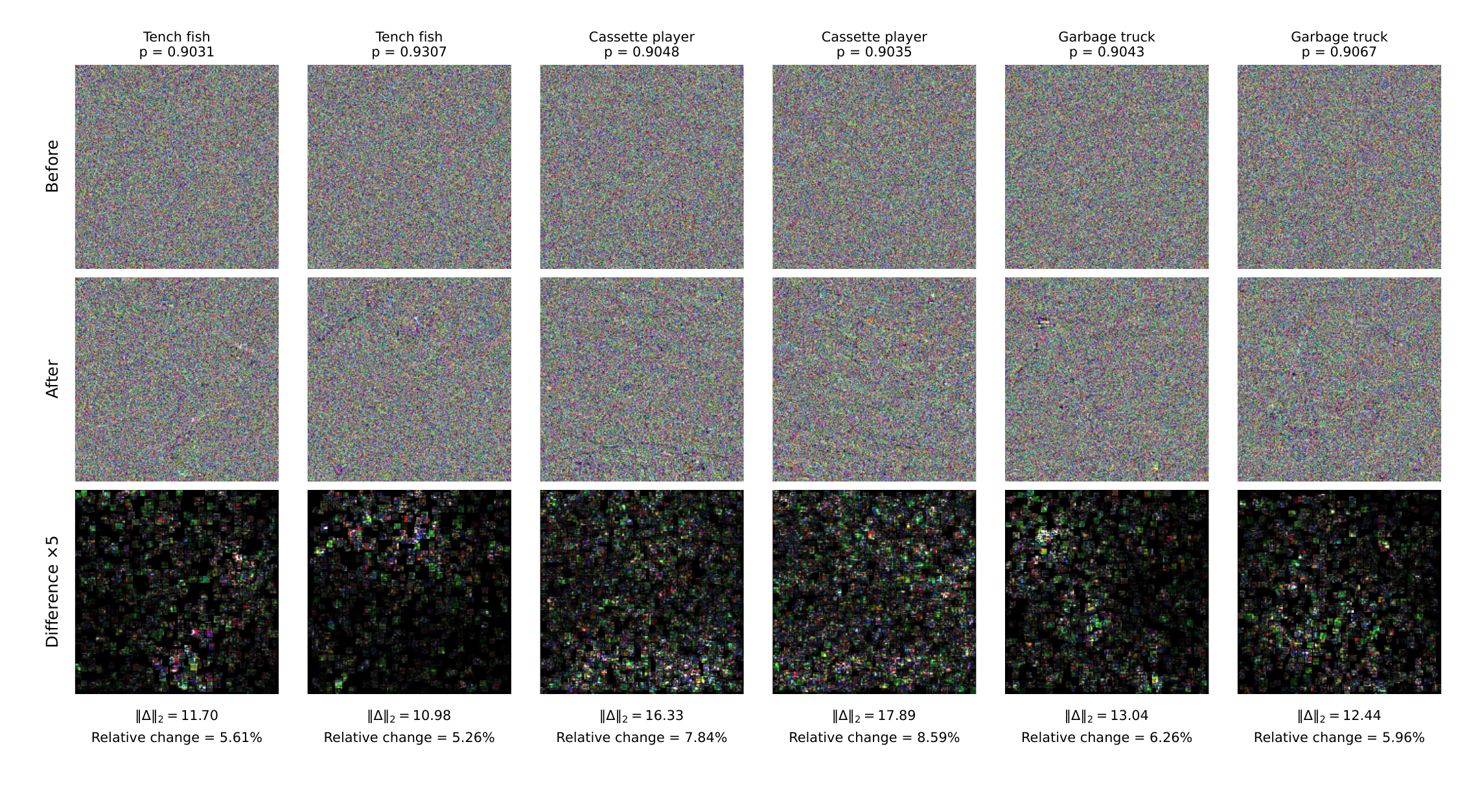}
\caption{ResNet-50: signal-projected-gradient attacks on Gaussian noise, using the first 20 PCA directions and pixel clipping. Rows show before, after, and absolute RGB differences amplified by two on a common display scale (saturated at one). Column headings give target classes and final scores; norms use unscaled differences.}\label{fig:resnet50-gaussian-signal20-x2}
\end{figure*}

\end{document}